\documentclass[twoside]{article}
\usepackage[preprint]{aistats2027}

\usepackage[round]{natbib}

\usepackage[utf8]{inputenc}
\usepackage[T1]{fontenc}
\usepackage{amsmath,amsthm,amssymb,amsfonts}
\usepackage{mathtools}
\usepackage{bm}
\usepackage{mathrsfs}
\usepackage{nicefrac}
\usepackage{microtype}
\microtypesetup{expansion=false}  %
\usepackage[dvipsnames]{xcolor}
\usepackage{graphicx}
\usepackage{subcaption}
\usepackage{booktabs}
\usepackage{tabularx}
\usepackage{multirow}
\usepackage{array}
\usepackage{enumitem}
\usepackage{algorithm}
\usepackage{algpseudocode}
\usepackage{url}
\usepackage{aliascnt}
\usepackage{hyperref}
\hypersetup{colorlinks=true,
  linkcolor={purple}, citecolor={violet}, urlcolor={NavyBlue},
  bookmarksnumbered=true, bookmarksopen=true, bookmarksopenlevel=1,
  pdftitle={On Regret Bounds of Quantum Bandit Algorithms}, pdfauthor={Jiarui Hu, Wenzhi Chen, Sourav Chakraborty, Lijun Chen}}
\usepackage[capitalize]{cleveref}
\makeatletter
\providecommand*{\theHALG@line}{}
\renewcommand*{\theHALG@line}{\thealgorithm.\arabic{ALG@line}}
\makeatother

\newcommand{\iu}{\mathrm{i}}
\newcommand{\Hard}{\mathcal{G}}
\newcommand{\Uenc}{U_{\mathrm{enc}}}
\newcommand{\tinc}{t_{\mathrm{inc}}}
\newcommand{\Ival}{I_{\mathrm{val}}}
\newcommand{\A}{\mathcal{A}}
\newcommand{\Pclass}{\mathcal{P}}
\newcommand{\ket}[1]{\lvert #1\rangle}
\newcommand{\proj}[1]{\lvert #1\rangle\!\langle #1\rvert}
\newcommand{\norm}[1]{\left\lVert #1\right\rVert}
\newcommand{\abs}[1]{\left\lvert #1\right\rvert}
\newcommand{\polydeg}{\operatorname{deg}}
\newcommand{\tr}{\operatorname{Tr}}
\newcommand{\Alg}{\mathsf{Alg}}
\newcommand{\Trunc}{\mathsf{Trunc}}
\newcommand{\QSLB}{\mathrm{QSLB}}

\newtheorem{theorem}{Theorem}[section]

\newaliascnt{lemma}{theorem}
\newtheorem{lemma}[lemma]{Lemma}
\aliascntresetthe{lemma}

\newaliascnt{proposition}{theorem}
\newtheorem{proposition}[proposition]{Proposition}
\aliascntresetthe{proposition}

\newaliascnt{corollary}{theorem}
\newtheorem{corollary}[corollary]{Corollary}
\aliascntresetthe{corollary}

\theoremstyle{definition}
\newaliascnt{definition}{theorem}
\newtheorem{definition}[definition]{Definition}
\aliascntresetthe{definition}

\newaliascnt{assumption}{theorem}
\newtheorem{assumption}[assumption]{Assumption}
\aliascntresetthe{assumption}

\theoremstyle{remark}
\newaliascnt{remark}{theorem}
\newtheorem{remark}[remark]{Remark}
\aliascntresetthe{remark}

\crefname{lemma}{Lemma}{Lemmas}
\Crefname{lemma}{Lemma}{Lemmas}
\crefname{proposition}{Proposition}{Propositions}
\Crefname{proposition}{Proposition}{Propositions}
\crefname{corollary}{Corollary}{Corollaries}
\Crefname{corollary}{Corollary}{Corollaries}
\crefname{definition}{Definition}{Definitions}
\Crefname{definition}{Definition}{Definitions}
\crefname{assumption}{Assumption}{Assumptions}
\Crefname{assumption}{Assumption}{Assumptions}
\crefname{remark}{Remark}{Remarks}
\Crefname{remark}{Remark}{Remarks}

\newcommand{\E}{\mathbb{E}}
\newcommand{\R}{\mathbb{R}}

\newcommand{\Var}{\operatorname{Var}}
\newcommand{\OO}{\mathcal{O}}

\newcommand{\QMCtwo}{\mathsf{QMC}_2}
\newcommand{\QMCKO}{\mathsf{QMC}_{\mathrm{KO}}}

\newcommand{\Tr}{\mathrm{Tr}}
\newcommand{\Prb}{\mathbb{P}}

\newcommand{\KO}{\mathrm{KO}}
\newcommand{\QUCB}{\mathrm{QUCB}}
\newcommand{\QLinUCB}{\mathrm{QLinUCB}}

\usepackage{tikz}
\usetikzlibrary{arrows.meta,positioning,calc,decorations.pathreplacing}
\definecolor{classicalblue}{RGB}{226,238,249}
\definecolor{quantumdark}{RGB}{108,63,181}
\definecolor{quantumlight}{RGB}{243,230,247}
\definecolor{oraclepink}{RGB}{249,232,240}
\definecolor{modelgray}{RGB}{247,247,247}
\definecolor{linegray}{RGB}{38,38,38}

\title{On Regret Bounds of Quantum Bandit Algorithms}

\begin{document}
\runningtitle{On Regret Bounds of Quantum Bandit Algorithms}
\runningauthor{Jiarui Hu, Wenzhi Chen, Sourav Chakraborty, Lijun Chen}

\twocolumn[

\aistatstitle{On Regret Bounds of Quantum Bandit Algorithms}

\aistatsauthor{ Jiarui Hu, Wenzhi Chen, Sourav Chakraborty, Lijun Chen }

\aistatsaddress{ Department of Computer Science, University of Colorado Boulder \\ \texttt{\{hubery.hu, wenzhi.chen, sourav.chakraborty, lijun.chen\}@colorado.edu} } ]

\begin{abstract}
\sloppy

We study arm-wise quantum bandit algorithms that query one classically selected arm at a time and may retain quantum memory between queries. For rewards with standard deviation at most a supplied bound $\sigma$ and means in $[0,1]$, we prove minimax lower bounds of $\Omega(n\sigma\log T)$ for the $n$-armed bandit and $\Omega(\sigma d\log T)$ for a linear bandit on the $d$ standard basis vectors. These bounds hold when $m\max(1,\sigma)\le T^{1-\alpha}$ for fixed $\alpha\in(0,1)$, with $m=n$ or $d$, respectively, and $m\ge2$. Using an improved quantum Monte Carlo mean estimator in the staged algorithms gives upper bounds of $O(n(\sigma+1)\log T)$ and $O((\sigma+1)d^2\log^{5/2}T)$. The latter holds for general compact action sets with fixed norm bounds and regularization. Both rates improve the direct Montanaro-based bounds by a factor of $\log^{3/2}T\log\log T$. For the multi-armed bandit under this horizon condition with $\sigma=\Omega(1)$, the bounds match up to constants, so the minimax regret of arm-wise algorithms is $\Theta(n\sigma\log T)$.

\end{abstract}

\section{Introduction}
\label{sec:intro}
The stochastic multi-armed bandit (MAB) problem is a classical model of sequential decision-making under uncertainty~\citep{Thompson1933,robbins1952some,LaiRobbins1985,AuerCesaBianchi2002,slivkins2019introduction}. Over $T$ rounds, a learner selects one of $n$ arms\footnote{We use the terms arm and action interchangeably.} in each round and observes a stochastic reward drawn from that arm's unknown distribution. The learner must therefore balance the exploration of arms whose mean rewards are uncertain against the exploitation of arms whose estimated means are high. Performance is measured by the regret, defined as the expected shortfall in cumulative reward relative to always playing the arm with the highest mean (see \Cref{sec:prelim}). Bandit algorithms have found applications in clinical trials~\citep{william}, dynamic spectrum access in wireless networks~\citep{cogradio}, news recommendation~\citep{Li_2010}, and the design of incentives for exploration on online platforms~\citep{fraz,chakraborty2024incentivized,chakraborty2025incentivized}. The basic model has also been extended to linear and contextual reward structures~\citep{dani2008stochastic,AbbasiYadkori2011,chu2011contextual}, Lipschitz rewards over metric spaces~\citep{Kleinberg-lipschitz}, including multi-agent versions~\citep{chakraborty2026multi,Rege2027decentralized}, and settings in which the set of available arms changes over time~\citep{chakrabarti2008mortal,kleinberg2010regret,fmab2026}, for example when the learner moves along the edges of a time-varying graph~\citep{rege2025bandit,chakraborty2026learning}.

Bandit algorithms repeatedly estimate mean rewards. Quantum Monte Carlo (QMC) can reduce the query cost of each estimate quadratically relative to classical sampling. For a random variable with standard deviation at most $\sigma$ and a target accuracy $\varepsilon\le\sigma$, achieving constant success probability in the worst case requires $\Theta(\sigma^2/\varepsilon^2)$ classical samples, whereas QMC estimators use $\widetilde O(\sigma/\varepsilon)$ queries to a quantum oracle that encodes the distribution~\citep{Montanaro2015}, and the estimator of \citet{KothariODonnell2023} attains $O(\sigma/\varepsilon)$. Building on this speedup, \citet{Wan2022} studied cumulative regret in quantum reward-oracle models of the MAB and the stochastic linear bandit (SLB), which we denote QMAB and QSLB, and obtained regret upper bounds that are polylogarithmic in $T$. Their algorithms proceed in stages: a classical learning rule selects an arm together with accuracy and confidence levels, a quantum mean-estimation subroutine queries that arm's reward oracle coherently, and the learning rule is updated once the resulting estimate has been measured (\Cref{sec:alg-classes}). Related uses of quantum estimation include sparse linear bandits~\citep{HuSparse2025,HuChenChen2027sparse}, non-stationary bandits~\citep{HuChakrabortyChen2027nonstationary}, Lipschitz bandits~\citep{Yi2025}, heavy-tailed bandits~\citep{Wu2023heavy}, bandits with knapsacks~\citep{Su2025}, non-linear bandit optimization~\citep{Siam2025}, and reinforcement learning~\citep{Zhong2024}.

\begingroup\clubpenalty=10000 These upper bounds alone do not tell us whether the logarithmic dependence on $T$ is necessary or an artifact of the union bounds over estimation stages, how the regret should scale with the supplied standard-deviation bound $\sigma$, and whether retaining unmeasured quantum workspace across stages can reduce the regret.\par\endgroup

We address these questions for the class of arm-wise algorithms (\Cref{def:armwise}), in which every oracle query is addressed to a single, classically selected arm. This class includes the staged algorithms of \citet{Wan2022}, and it also permits inverse and controlled oracle queries, intermediate measurements, adaptive control within a stage, and quantum workspace that remains unmeasured across stages. Over this class, we prove minimax lower bounds of $\Omega(n\sigma\log T)$ for QMAB (\Cref{thm:seq-lower}) and $\Omega(\sigma d\log T)$ for QSLB on the standard basis (\Cref{cor:qslb-lb}), whenever $n\max(1,\sigma)\le T^{1-\alpha}$ (respectively $d\max(1,\sigma)\le T^{1-\alpha}$) for a constant $\alpha\in(0,1)$, with $n\ge2$ (respectively $d\ge2$). We outline the proof in \Cref{sec:lower} and give the complete argument in \Cref{app:seq-lb}. The upper bounds require no new bandit strategy. Combining the staged controllers of \citet{Wan2022} with the estimator of \citet{KothariODonnell2023} yields regret $O(n(\sigma+1)\log T)$ for QMAB (\Cref{thm:qmab}) and $O((\sigma+1)d^2\log^{5/2}T)$ for QSLB (\Cref{thm:qslb}), which improves the bounded-variance guarantees of the same algorithms with the estimator of \citet{Montanaro2015} by a factor of $\log^{3/2}T\log\log T$ (\Cref{lem:qmc2-ko-replacement}). For QMAB under this horizon condition with $\sigma=\Omega(1)$, the lower and upper bounds therefore coincide up to constant factors,\footnote{Both conditions are needed. The dependence on $\sigma$ matches only for $\sigma=\Omega(1)$, where $\sigma+1=\Theta(\sigma)$. The horizon condition keeps the logarithm in the lower bound of order $\log T$; for example, at $n=T/\log^2T$ and $\sigma=1$ it has order $\log\log T$.} and the minimax regret of arm-wise algorithms is $\Theta(n\sigma\log T)$ in this regime. This answers the three questions for QMAB in the stated regime. The logarithmic factor is necessary even for algorithms that never form a mean estimate. The regret scales linearly with $\sigma$. Finally, since the lower bound holds even for algorithms that retain quantum workspace across stages while the matching upper bound is attained by a staged algorithm, retaining such workspace does not improve the minimax rate. \Cref{tab:summary} summarizes the bounds.

Classical regret lower bounds use a change-of-measure argument, which decomposes the divergence between the observation distributions of two instances into contributions from individual observations~\citep{LaiRobbins1985,Lattimore2020}. A quantum estimation stage makes many oracle queries before any measurement, so this decomposition does not reveal how much information a single query carries. We instead use the polynomial method of quantum query complexity~\citep{BealsEtAl2001,NayakWu1999} (\Cref{sec:seq-lb}). In the bandit setting, the total degree of an execution is uninformative, because regret is incurred only by queries to suboptimal arms and the optimal arm may be queried almost $T$ times at no cost. We therefore vary the reward distribution of a single arm along a continuous path of instances, starting from an instance in which that arm is suboptimal. Each execution is stopped immediately before it exceeds a threshold on the number of queries to this arm, fixed in advance from its expected query count at the start of the path, and is called complete if it reaches the horizon. This arm-specific threshold, which charges the polynomial degree to one suboptimal arm, is the key step in our argument. The completion probability is then a bounded trigonometric polynomial in the path parameter, of degree at most twice the threshold. Markov's inequality makes completion likely at the start of the path, and low regret makes it unlikely on a whole interval in which the varying arm is optimal. Smallness at an isolated point would force only the resolution cost of a single estimate; smallness on an interval forces the degree, and hence the query count, to grow by a further logarithmic factor, which is the cost of confidence. This propagation-of-smallness step parallels the high-confidence phase-estimation bounds of \citet{MandeDeWolf2026}.

\newcolumntype{Y}{>{\centering\arraybackslash}X}

\begin{table*}[t]
  \caption{Regret bounds for quantum bandits. The displayed arm-wise lower bounds hold for $m\max(1,\sigma)\le T^{1-\alpha}$ for fixed $\alpha\in(0,1)$, with $m=n$ for QMAB and $m=d$ for QSLB ($m\ge2$). In this regime the QMAB bounds match for $\sigma=\Omega(1)$. The linear upper bound assumes fixed norm bounds and regularization. For rewards in $[0,1]$, the QMAB lower bound uses $0<\sigma\le1/2$. The QSLB lower bound uses the standard basis and signed rewards. Bounded-value baselines are from \citet{Wan2022}; bounded-variance baselines use our stage budgets with the estimator of \citet{Montanaro2015} (\Cref{cor:qmc2-baselines}). Here $\widetilde O$ hides only $\log\log T$.}
  \label{tab:summary}
  \centering
  \small
  \renewcommand{\arraystretch}{1.15}
  \begin{tabularx}{\textwidth}{*{5}{Y}}
    \toprule
        Setting & Assumption & Baseline & Our Upper Bound & Our Lower Bound \\
    \midrule

    QMAB
      & Bounded value
      & $O(n\log T)$
      & \multirow{2}{*}{$O(n(\sigma+1)\log T)$}
      & \multirow{2}{*}{$\Omega(n\sigma\log T)$} \\

      & Bounded variance
      & $\widetilde O(n(\sigma+1)\log^{5/2}T)$
      & & \\

    \midrule

    QSLB
      & Bounded value
      & $O(d^2\log^{5/2}T)$
      & \multirow{2}{*}{$O((\sigma+1)d^2\log^{5/2}T)$}
      & -- \\

      & Bounded variance
      & $\widetilde O((\sigma+1)d^2\log^4 T)$
      & & $\Omega(\sigma d\log T)$ \\

    \bottomrule
  \end{tabularx}
\end{table*}

\section{Related Work}
\label{sec:related}

Our results connect classical regret theory for stochastic bandits, quantum algorithms for mean estimation, and quantum bandit algorithms. In the classical stochastic setting with bounded rewards, UCB-type algorithms achieve logarithmic problem-dependent regret of order $O\!\bigl(\sum_{i:\Delta_i>0}\Delta_i^{-1}\log T\bigr)$, where $\Delta_i$ denotes the suboptimality gap of arm $i$~\citep{AuerCesaBianchi2002}. This matches the Lai--Robbins lower bound at the level of logarithmic order~\citep{LaiRobbins1985}. KL-UCB-type algorithms sharpen this connection to asymptotically optimal constants~\citep{CappeGarivierMaillard2013}. In the linear setting, optimism-based algorithms achieve $\widetilde O(d\sqrt T)$ regret under standard norm and noise assumptions~\citep{AbbasiYadkori2011,dani2008stochastic}. Heavy-tailed rewards with finite variance can be handled using robust estimators such as truncated means and median-of-means~\citep{Bubeck2013,Lattimore2020}. For rewards in $[0,1]$, variance-aware algorithms such as UCB-V achieve gap-dependent regret of order $\sum_{i:\Delta_i>0}(\sigma_i^2/\Delta_i+1)\log T$, where $\sigma_i^2$ is the reward variance of arm $i$, using empirical-Bernstein confidence bounds~\citep{AudibertMunosSzepesvari2009}. The variance-dependent term of order $\sigma_i^2\log T/\Delta_i$ is the classical benchmark for the quantum per-arm cost of order $\sigma\log T$ studied here.

On the quantum-algorithmic side, the mean-estimation speedup underlying quantum bandit algorithms originates in amplitude amplification and amplitude estimation~\citep{BrassardHoyerMoscaTapp2002,Grover1996}. \citet{Montanaro2015} gave a quantum Monte Carlo mean estimator with query complexity $\widetilde O(\sigma/\varepsilon)$. \citet{Hamoudi2021Sub} developed a quantum sub-Gaussian mean estimator and proved nearly matching lower bounds for quantum mean estimation. \citet{KothariODonnell2023} removed the remaining polylogarithmic overhead at constant success probability, giving the optimal quantum mean estimator that we use in our upper bounds. Its $\sigma/\varepsilon$ rate is also the resolution scale against which the query cost in our lower bound can be compared.

Early quantum bandit work focused on pure exploration. \citet{Casale2020} introduced a quantum model for best-arm identification, and \citet{WangYouLiChilds2021} later gave nearly tight quantum query bounds for this problem. For cumulative regret, we prove lower bounds with explicit $\sigma$ dependence that hold for every finite adaptive arm-wise algorithm.
In concurrent work on bandits with rewards in $[0,1]$, \citet{liu2026quantummultiarmedbanditslinear,liu2026regretboundsquantumlinear} established the minimax regret rate $\Theta(n\log(1+T/n))$ for QMAB and a lower bound of $\Omega(d^{3/2}\log(1+T/d^{3/2}))$ for QSLB with general action sets.

Quantum hypothesis testing, quantum Fisher information, and Heisenberg-limited scaling~\citep{Braunstein1994,GiovannettiLloydMaccone2006,Hayashi2006,Helstrom1969} are standard tools for bounding what an estimator can reveal. Our lower bound uses the polynomial method instead. \citet{BealsEtAl2001} showed that after a bounded number of queries, the output probabilities depend on the oracle only through a polynomial of bounded degree, and \citet{NayakWu1999} applied this idea to approximate counting, median, and mean estimation, where the degree bound becomes a resolution cost. For high-confidence phase estimation, \citet{MandeDeWolf2026} obtain a logarithmic confidence factor by bounding a trigonometric polynomial outside a short interval. We work in the same trigonometric setting. In the bandit setting, the degree has to be charged to one designated arm instead of the whole execution. The truncation in \Cref{sec:seq-lb} does this. The analytic step itself uses only classical approximation theory~\citep{DeVoreLorentz1993,QueffelecZarouf2019}.

\section{Model and Preliminaries}
\label{sec:prelim}

In a stochastic bandit problem, a learner interacts with a set  $\mathcal{A}$ of actions over a horizon of $T$ rounds. At each round $s \in [T] := \{1, \dots, T\}$, the learner selects an action $x_s \in \mathcal{A}$ and observes a real-valued reward $y^{x_s}$ with mean $\mu(x_s)$. We consider two standard specializations of this framework: the multi-armed bandit (MAB)  and the stochastic linear bandit (SLB). In the MAB setting, the action set is discrete and finite, $\mathcal{A} = [n]= \{1, \dots, n\}$, with each arm $i \in [n]$ associated with an unknown mean reward $\mu(i)$. 
In the SLB setting, the learner selects actions from a nonempty compact set $\mathcal{A} \subseteq \mathbb{R}^d$, and the mean reward of an action $x$ is assumed to be a linear function of its features, defined by $\mu(x) = x^\top \theta^\star$ for some unknown parameter $\theta^\star \in \mathbb{R}^d$. To ensure the problem is well-posed, we impose standard regularity conditions on the magnitudes of the actions and the parameter vector, specifically $\|x\|_2 \le L$ for all $x \in \mathcal{A}$ and $\|\theta^\star\|_2 \le S$. In both settings, the learner's objective is to minimize the expected cumulative regret, which quantifies the performance loss relative to the optimal fixed action $x^\star \in \arg\max_{x \in \mathcal{A}} \mu(x)$ over $T$ rounds:
\begin{equation}
\mathbb{E}[R(T)] = \mathbb{E} \left[ \sum_{s=1}^T \bigl(\mu(x^\star) - \mu(x_s)\bigr) \right].
\end{equation}
Throughout this work, mean rewards are normalized so that $\mu(x)\in[0,1]$ for every $x\in\mathcal A$. The reward values themselves need not be bounded. We assume only a known bound on the variance, and the oracle model below encodes reward values with finite precision.
\begin{assumption}[Bounded variance]\label{ass:var}
The learner is given a bound $\sigma>0$ such that $\Var(y^x)\le\sigma^2$ for every admissible action $x\in\mathcal A$.
\end{assumption}
The exact variances need not be known. The upper bounds use the supplied $\sigma$ to set query budgets and, for QUCB, initial radii. The lower bounds hold even with this information. UCB-V uses a known reward range, which we do not assume.

A quantum system of $m$ qubits has state space $\mathbb C^{2^m}$, and a pure state is a unit vector $|\psi\rangle\in\mathbb C^{2^m}$. The state may be a superposition of computational-basis states $\{|z\rangle:z\in\{0,1\}^m\}$. Measuring in this basis returns $z$ with probability $|\langle z|\psi\rangle|^2$. Quantum computation proceeds through unitary operations and measurements.
See \citet{KitaevShenVyalyi2002} or \citet{NielsenChuang2010} for a thorough introduction to quantum computation. 

Each action $x$ is accessed through a unitary reward oracle $\OO_x$ satisfying
\begin{equation}\label{eq:oracle}
\OO_x\,|0\rangle|0^b\rangle
=
\sum_{\omega\in\Omega_x}\sqrt{P_x(\omega)}\,|\omega\rangle|y^x(\omega)\rangle,
\end{equation}
where $\Omega_x$ is a finite outcome space, $P_x$ is a distribution on $\Omega_x$, and the reward value $y^x(\omega)\in\R$ is encoded in $b$ bits. Measuring the value register after applying $\OO_x$ gives a classical reward sample, so measuring immediately after every call recovers the classical model, while the quantum model also allows coherent processing before the measurement. The learner may also apply the inverse oracle $\OO_x^\dagger$ and a controlled version of either unitary. We include controlled access because the phase-estimation step of the estimator in \Cref{sec:ko} uses it, and because allowing more operations only makes the lower bound stronger. Every primitive invocation is charged: a Grover iterate containing $\OO_x$ and $\OO_x^\dagger$ costs two queries, and a controlled power $Q^{2^\ell}$ of a circuit $Q$ built from these oracles is expanded into $2^\ell$ uses of $Q$, with each oracle occurrence charged separately. In particular, powered oracles and parallel batches are not available at unit cost. Each oracle query is tied to an action $x_s$ selected by the algorithm before the query and takes one bandit round, so the regret $R(T)$ above is charged query by query.

\subsection{Quantum Bandit Algorithms}
\label{sec:alg-classes}

We first describe the staged measurement model used by \citet{Wan2022}. The algorithm proceeds in stages, each of which queries one chosen action coherently, measures at the end of the stage to estimate that action's mean reward, and uses the estimate to choose the next action. No quantum information is preserved across stages.

Specifically, at stage $k$, given the transcript $\mathcal{H}_{k-1}$ of history, the algorithm chooses (i) an action $x_k\in\mathcal A$ and (ii) accuracy parameters $(\varepsilon_k,\delta_k)\in\mathbb R_{++}\times(0,1)$ specifying a target precision and failure probability. It then runs a quantum mean-estimation subroutine $\mathsf{Estimate}(\OO_{x_k},\varepsilon_k,\delta_k)$ that makes $N_k$ coherent queries to $\OO_{x_k}$, $\OO_{x_k}^{\dagger}$, or their controlled versions, performs measurements at the end of the stage, and returns an estimate $\hat\mu_k$ of the mean reward such that 
\begin{equation}\label{eq:est-correct}
\Pr\!\bigl(|\hat\mu_k-\mu(x_k)|\ge\varepsilon_k\bigr)\;\le\;\delta_k .
\end{equation}
Each of the $N_k$ oracle queries of stage $k$ takes one bandit round assigned to action $x_k$, so the stage incurs regret $N_k(\mu(x^\star)-\mu(x_k))$. The action selection at the next stage will depend on the update transcript $\mathcal{H}_k = \mathcal{H}_{k-1} \cup \{(x_k,\varepsilon_k,\delta_k,\hat\mu_k )\}$. 
Within a stage the arm is fixed, so intermediate measurements can be deferred by storing their outcomes coherently. Each query slot then needs at most one controlled forward and one controlled inverse call. We absorb this constant into the budget and pad unused slots with inactive controlled calls to that arm.
\Cref{fig:blueprint} in the appendix illustrates this paradigm. The algorithms of \citet{Wan2022} use QMC for $\mathsf{Estimate}$. Related algorithms also use QMC estimates~\citep{HuSparse2025,Su2025,Yi2025}.

For the lower bound we count individual primitive calls, using the following arm-wise model.
\begin{definition}[Arm-wise query model]\label{def:armwise}
At each query, the algorithm classically selects an arm $i\in[n]$ and invokes $\OO_i$, $\OO_i^\dagger$, or a controlled version of either. Each primitive invocation counts as one query assigned to arm $i$, including an invocation whose control register is in superposition.

For fixed known inputs $n$, $T$, and $\sigma$, the algorithm is a finite adaptive quantum circuit whose possible classical transcripts form a finite tree. It starts from a fixed finite-dimensional state, and every root-to-leaf execution contains exactly $T$ charged primitive calls. Between calls it may apply arbitrary instance-independent quantum channels and measurements with finitely many recorded outcomes. An outcome may determine the next operation, and registers and operations may differ between transcripts. Finite classical randomization is included in the same way. The algorithm may retain unmeasured quantum workspace coherently throughout the horizon. Every non-oracle operation and control rule is independent of the unknown instance. Oracle access is black box, and all compared instances share one finite oracle-register interface known to the algorithm.
\end{definition}

The lower bounds use a common interface with sufficient value bits as specified in \Cref{sec:finite-encoding}. This model contains the staged algorithms above, and it also permits transcript-dependent precisions, stopping rules, and measurements within an estimation routine. Arm selection remains classical: each query is addressed to one named arm before the call is made, so a select oracle $\sum_i\proj{i}\otimes\OO_i$ that addresses several arms in superposition is outside the model. The lower-bound proof expands every estimation stage into its primitive calls, and the stage's numerical estimate becomes part of the classical transcript that later choices may use.

\subsection{The Kothari--O'Donnell Estimator}
\label{sec:ko}

We use the estimator of \citet{KothariODonnell2023}, which attains the quantum rate $O(\sigma/\varepsilon)$ for $\varepsilon\le\sigma$ at constant success probability, without the polylogarithmic overhead of earlier QMC estimators.
\begin{theorem}[\citealp{KothariODonnell2023}, Theorem~1.1]\label{thm:ko}
For any integer $N\ge1$, given source code for a random variable $Y$ with mean $\mu$ and standard deviation $\sigma$, there is a computationally efficient quantum algorithm that uses $O(N)$ source-code calls and outputs an estimate $\widehat\mu$ satisfying $\Pr\{|\widehat\mu-\mu|>\sigma/N\}\le1/3$.
\end{theorem}

Median boosting gives the high-confidence form used below.
\begin{corollary}[Boosted Kothari--O'Donnell estimator]\label{cor:qmcko} For a random variable $Y$ with mean $\mu$ and standard deviation at most the supplied bound $\sigma$,
given $\varepsilon>0$ and $\delta\in(0,1)$ there is a quantum algorithm $\QMCKO(\OO,\varepsilon,\delta)$ returning an estimate $\hat\mu$ with $\Pr(|\hat\mu-\mu|\ge\varepsilon)\le\delta$ using at most
\begin{equation}\label{eq:qmcko-cost}
N_{\mathrm{KO}}(\varepsilon,\delta) \;\le\; C_{\mathrm{KO}}\,\max\Bigl\{1,\tfrac{\sigma}{\varepsilon}\Bigr\}\,\log\frac{e}{\delta}
\end{equation}
queries to $\OO$, $\OO^\dagger$, or their controlled versions, for some constant $C_{\mathrm{KO}}>0$.
\end{corollary}

The maximum with $1$ accounts for the case $\varepsilon>\sigma$, where asking for less accuracy does not bring the cost below a constant number of queries. \Cref{cor:qmcko} follows from \Cref{thm:ko} by taking $N=\lfloor\sigma/\varepsilon\rfloor+1$ and boosting the success probability to $1-\delta$ (\Cref{app:ko-proof}). Use $\OO_x$ in~\eqref{eq:oracle} to synthesize the joint label $(\omega,y^x(\omega))$. The separate value oracle simply copies its value bits by reversible XOR, with no extra reward query.

\section{Lower Bounds}
\label{sec:lower}
In this section, we state the lower bounds and sketch their proof. The complete proof is in \Cref{app:seq-lb}.

\subsection{Lower Bound for Multi-Armed Bandits}
\label{sec:seq-lb}

\begin{theorem}[QMAB lower bound]\label{thm:seq-lower}
There is a universal constant $c>0$ such that the following holds for every $n\ge2$, $T\ge1$, and $\sigma>0$. Let ${T_\sigma:=T/\max(1,\sigma)}$. For every $T$-query algorithm in the arm-wise query model of \Cref{def:armwise}, there is an $n$-armed instance satisfying \Cref{ass:var}, together with valid implementations of its reward oracles~\eqref{eq:oracle}, on which
\begin{equation*}
\E[R(T)]\;\ge\;c\,\sigma\min\Bigl\{T_\sigma,\;n\log\Bigl(e+\frac{T_\sigma}{n}\Bigr)\Bigr\},
\end{equation*}
where $e$ is Euler's number, which keeps the logarithm at least $1$. In particular, if $n\max(1,\sigma)\le T^{1-\alpha}$ for some $\alpha\in(0,1)$, then $\E[R(T)]\ge c_\alpha\,n\sigma\log T$.
\end{theorem}

On the hard instances the gap is of order $\min(1,\sigma)$. At a cost of order $\max(1,\sigma)$ queries per constant-confidence estimate at this scale, $T_\sigma$ is the effective horizon.

The proof counts primitive calls through the degree of a completion probability, which works even when an estimation stage makes many oracle calls before it measures.

For this proof sketch, write $\sigma$ for the construction scale, using the dyadic approximation in \Cref{sec:finite-encoding} if necessary. Set $\Delta:=\tfrac18\min(1,\sigma)$ and $v_\pm=\tfrac12\pm\sigma$. The fixed encoder $\Uenc$ maps $\ket{0}\ket{0^b}$ and $\ket{1}\ket{0^b}$ to $\ket{\omega_+}\ket{v_+}$ and $\ket{\omega_-}\ket{v_-}$, respectively, with distinct outcome labels $\omega_\pm$. Let $P_t$ be the distribution on $\{v_+,v_-\}$ with mean ${\mu(t)=\tfrac12+\sigma\sin(2t)}$; an explicit oracle ${\OO_t=\Uenc(R_y(2\phi_t)\otimes I)}$ prepares it, where
\[
R_y(2\phi)=
\begin{pmatrix}
\cos\phi&-\sin\phi\\
\sin\phi&\cos\phi
\end{pmatrix},
\qquad \phi_t=\frac{\pi}{4}-t.
\]
Writing $z=e^{\iu t}$ gives ${R_y(2\phi_t)=z^{-1}B_{-1}+zB_{+1}}$ for fixed matrices $B_{-1}$ and $B_{+1}$. Thus every entry of $\OO_t$ and $\OO_t^\dagger$ is a Laurent polynomial in $z$ with exponents $\pm1$, and a controlled version adds only an identity block, which does not depend on $z$. For an exact finite-bit encoding, \Cref{sec:finite-encoding} replaces $\sigma$ by a dyadic $\widehat\sigma\in(\sigma/2,\sigma]$, which changes only universal constants, and \Cref{sec:oracle-completion} gives the matrices explicitly.

Let $\kappa:=\arcsin(2\Delta/\sigma)=\Theta(\Delta/\sigma)$ and set $\tinc=\tfrac12\arcsin(\Delta/\sigma)$. For each ordered pair $(i,j)$ with $i\ne j$, let $\nu_{i\to j,t}$ denote the full $n$-arm instance on path $i\to j$ with $P_{\tinc}$ on arm $i$, $P_t$ on arm $j$, and $P_0$ on every other arm. At $t=0$, arm $i$ is uniquely optimal and every other arm has gap $\Delta$; denote this shared endpoint by $\nu_i$. Throughout $t\in[\kappa/2,\kappa]$, called the promotion interval, arm $j$ is uniquely optimal by at least $\Delta$. Relabeling the arms permutes the family. Only arm $j$ varies along a path, so the degree is charged to arm $j$, whose queries are costly at $\nu_i$. Write $N_a$ for the number of queries to arm $a$ in the original run. If both oracles varied, as in an interpolation between two instances with different optimal arms, the degree would be tied to $N_i+N_j$, and at $\nu_i$ the count $N_i$ may approach $T$ at no regret cost.

Set $m_{ij}:=\E_{\nu_i}[N_j]$ and $q_{ij}:=\lfloor8m_{ij}\rfloor$, and stop the algorithm immediately before its $(q_{ij}+1)$st query to arm $j$. Call the truncated run complete if it reaches the $T$-query horizon. Write $\Prb_t$ for probability under $\nu_{i\to j,t}$. Let $\mathscr H$ be the fixed set of full transcripts permitted by the algorithm's code, let $n_j(h)$ be the arm-$j$ count in transcript $h$, and let ${\mathscr H_{ij}^{\mathrm{comp}}:=\{h\in\mathscr H:n_j(h)\le q_{ij}\}}$ be the completed transcripts. Then
\[
F_{ij}(t):=\Prb_t\{N_j\le q_{ij}\}=\sum_{h\in\mathscr H_{ij}^{\mathrm{comp}}}\Prb_t\{h\}.
\]
The summation set $\mathscr H_{ij}^{\mathrm{comp}}$ is fixed before $t$ is varied. A transcript that is impossible at one parameter value remains in the sum with probability zero.

Let $R$ be the worst-case expected regret over all pairs and $t\in\{0\}\cup[\kappa/2,\kappa]$. Markov's inequality gives $F_{ij}(0)>7/8$. If $R\ge\Delta T/16$, the linear branch of the theorem already holds. Otherwise $q_{ij}<T/2$, and completion on the promotion interval entails regret greater than $\Delta T/2$. Hence $F_{ij}(t)\le\eta:=2R/(\Delta T)$ throughout that interval.

Every completed branch uses at most $q_{ij}$ calls to the only varying oracle. We track each transcript prefix with a subnormalized branch operator, which is updated linearly and never renormalized and whose trace is the probability of reaching that prefix (\Cref{lem:branch-semantics}). Because every allowed call to the varying oracle has the degree-one form above, each such call raises the Laurent degree of these operators' entries by at most two, while fixed operations and measurements do not raise it. Thus one coefficient vector represents the completion probability at the endpoint and on the whole interval:
\[
F_{ij}(t)=\sum_{k=-2q_{ij}}^{2q_{ij}}a_{ij,k}e^{\iu kt},
\qquad 0\le F_{ij}(t)\le1\quad(t\in\R).
\]
No coefficient depends on $t$: for the fixed algorithm, the coefficients are computed recursively from its code, the oracle path, the frozen cutoff, and the completion event before $t$ is substituted, and adaptivity only decides which fixed operations each transcript contains. The logarithm comes from the interval, not from the two endpoints alone. Two parameter values at distance $\Theta(\kappa)$ only force the resolution cost $\Theta(\sigma/\Delta)$, because a bounded trigonometric polynomial of low degree can dip at an isolated point. It cannot stay uniformly small on the whole promotion interval while being large at the endpoint, and this gives the factor $\log(1/\eta)$. Applying \Cref{lem:interval-suppression} with $w=\kappa$ and using $\polydeg(F_{ij})\le 2q_{ij}\le16m_{ij}$ gives
\[
m_{ij}
=\Omega\!\left(
\frac{\sigma}{\Delta}\log\frac{\Delta T}{2R}
\right)
\qquad(i\ne j).
\]
At the endpoint $\nu_i$, every arm $j\ne i$ has gap exactly $\Delta$, so $\E_{\nu_i}[R(T)]=\Delta\sum_{j\ne i}m_{ij}$. Consequently,
\[
R\ge\Delta\sum_{j\ne i}m_{ij}
=\Omega\!\left(
(n-1)\sigma\log\frac{\Delta T}{2R}
\right).
\]
The Lambert $W$ function solves this self-consistency relation and yields the stated finite-horizon bound. The argument uses only arm-query counts and whether the truncated run reaches the horizon, never the estimates themselves, so the bound needs no assumption on the mean estimator.

For completeness, the same construction also covers bounded rewards in the appropriate variance range.
\begin{remark}[Bounded rewards]\label{rem:bounded-lb}
For $\sigma\le1/2$ the hard family lies in $[0,1]$, and $\sigma=1/2$ gives rewards on $\{0,1\}$. Thus, in the same large-horizon regime, \Cref{thm:seq-lower} yields $\Omega(n\log T)$ for bounded rewards and matches the $O(n\log T)$ bound of \citet[Corollary~1]{Wan2022}. For $\sigma>1/2$ the values $1/2\pm\sigma$ leave $[0,1]$, where the variance cannot exceed $1/4$. \Cref{ass:var} constrains means and variances rather than reward values, so the larger-variance instances remain admissible.
\end{remark}

\subsection{Lower Bound for Stochastic Linear Bandits}
\label{sec:qslb-lb}

The bound transfers to SLB by reduction. Centering the rewards at $1/2$ and embedding the arms as the standard basis $\{e_1,\ldots,e_d\}$ preserves the oracle transcript and every regret value exactly, and keeps the parameter norm bounded independently of $d$. The centered means lie in $\{0,\Delta\}\cup[2\Delta,4\Delta]\subseteq[0,1/2]$, although the rewards are signed. This gives the following QSLB bound.
\begin{corollary}[QSLB lower bound]\label{cor:qslb-lb}
Let $d\ge2$, $T\ge1$, and $\sigma>0$, and set $\mathcal A_0=\{e_1,\ldots,e_d\}$. For every $T$-query algorithm on $\mathcal A_0$ in the model of \Cref{def:armwise}, with actions in place of arms, there is a parameter $\theta$ with $\|\theta\|_2\le1$ and a specified reward-oracle implementation satisfying \Cref{ass:var} such that, with $T_\sigma=T/\max(1,\sigma)$ as in \Cref{thm:seq-lower},
\[
\E_\theta[R(T)]=\Omega\Bigl(\sigma\min\Bigl\{T_\sigma,\;d\log\Bigl(e+\frac{T_\sigma}{d}\Bigr)\Bigr\}\Bigr).
\]
In particular, this is $\Omega_\alpha(\sigma d\log T)$ whenever $d\max(1,\sigma)\le T^{1-\alpha}$ for a fixed $\alpha\in(0,1)$.
\end{corollary}

Here $\E_\theta$ denotes expectation under the specified reward-oracle implementation paired with $\theta$. Since the action set is part of the problem instance, the corollary lower-bounds every QSLB class that contains this action set, parameter family, and oracle implementation. It does not give the same bound for a learner promised a larger fixed action set, such as the nonnegative part of the unit ball, where additional actions may reveal linear combinations that the basis does not.

\section{Upper Bounds}
\label{sec:upper}

In this section, we derive upper bounds for two staged algorithms of the kind described in \Cref{sec:alg-classes}. As in \citet{Wan2022}, a UCB-type (respectively LinUCB-type) controller maintains confidence information, chooses an optimistic arm or action, and requests a mean estimate from a quantum subroutine through the corresponding reward oracle (\Cref{fig:blueprint}). Because each oracle query is charged as one bandit round, the estimator enters the regret proof only through its guarantee~\eqref{eq:est-correct} and its query cost, which determines how many rounds each estimate consumes.

\subsection{Estimator Replacement}
\label{sec:substitution}
We first isolate the estimator-level replacement. Under bounded variance, \citet{Wan2022} instantiate the mean-estimation interface with the QMC estimator of \citet{Montanaro2015}, denoted $\QMCtwo$. We replace this subroutine with the Kothari--O'Donnell estimator $\QMCKO$, which gives the same type of $(\varepsilon,\delta)$ guarantee under bounded variance without the precision-dependent polylogarithmic overhead in the query bound.

\Cref{lem:qmc2-ko-replacement} makes the comparison precise. Write $u=\sigma/\varepsilon$ and let ${g(u):=\log^{3/2}(e+u)\log\log(e^e+u)}$ be the overhead factor of $\QMCtwo$. Sufficient query budgets for the two estimators are
\[
B_{\KO}=\Theta\bigl(\max\{1,u\}\log(e/\delta)\bigr),\quad B_2=\Theta\bigl(g(u)\,B_{\KO}\bigr).
\] On any common list of requests for which each KO call fits within the horizon, $u=O(T)$ and $\sum B_2\le O(g(cT))\sum B_{\KO}$ for a universal constant $c$. The lemma compares prescribed budgets, and each algorithm is then analyzed on its own good event. The bounds below use the KO cost directly, and because $\QMCKO$ needs only bounded variance, they hold under \Cref{ass:var}.

\subsection{Upper Bound for Multi-Armed Bandits}
\label{sec:qmab-upper}
Let $\mathrm{QUCB}_{\mathrm{KO}}(\delta)$ denote our adaptation of the QUCB controller of \citet{Wan2022}, using $\QMCKO$ at precision $\varepsilon_k$ and failure level $\delta$. Pseudocode is in~\Cref{alg:qucbko}.
\begin{theorem}[Improved QMAB regret]\label{thm:qmab}
Fix $\delta\in(0,1)$ and let $R(T)$ be the regret of $\mathrm{QUCB}_{\mathrm{KO}}(\delta)$, using the trivial fallback in \Cref{alg:qucbko} if its initialization does not fit within $T$. Let $C\ge\max\{1,C_{\mathrm{KO}}\}$ be the fixed input constant in \Cref{alg:qucbko}, and let ${\bar K:=\log_2\bigl(1+T/(nC\log(e/\delta))\bigr)}$, so that the algorithm makes at most $n\bar K$ estimator calls. Under~\Cref{ass:var}, with probability at least $1-n\bar K\delta$,
\[
R(T) \;\le\; 8(n-1)(C+1)(\sigma+1)\log\tfrac{e}{\delta}.
\]
Setting $\delta=1/(2T)$ and bounding regret by $T$ on the failure event gives $\E[R(T)]=O(n(\sigma+1)\log(eT))$. When $\sigma=\Omega(1)$ this simplifies to $O(n\sigma\log(eT))$, matching the lower bound of~\Cref{thm:seq-lower} up to constants in the large-horizon regime $n\max(1,\sigma)\le T^{1-\alpha}$ for $n\ge2$ and fixed $\alpha\in(0,1)$. For rewards in $[0,1]$, where one may take $\sigma=1/2$, it recovers the $O(n\log(eT))$ bound of \citet[Corollary~1]{Wan2022}.
\end{theorem}
The proof (\Cref{app:qmab-proof}) is the QUCB regret argument of \citet{Wan2022} with the $\QMCtwo$ cost replaced by the $\QMCKO$ cost via \Cref{lem:qmc2-ko-replacement}, plus the stage-index cancellation that is standard for UCB-style algorithms. The choice $\delta=1/(2T)$ suffices for the union bound. In the matching regime, \Cref{thm:seq-lower} rules out removing the logarithm by a sharper analysis.

The per-arm upper bound is independent of the gap. The matching result concerns worst-case regret and does not rule out sharper instance-dependent bounds. When $\sigma=o(1)$ the two displayed rates differ by a factor of order $1/\sigma$. We expect that the upper bound can be improved in this regime. The additive $+1$ accounts for arms selected only during initialization. Initialization uses the fixed radius $\sigma$ however easy the arm is to rule out, and the proof pays at most $(C+1)\log(e/\delta)$ for each such arm using $\Delta_i\le 1$. For a fixed positive gap, one sample per arm gives a pairwise error probability of $O(\sigma^2)$ by Chebyshev's inequality, which need not be $O(1/T)$. A similar additive term appears classically in the variance-aware bound $\sum_{i:\Delta_i>0}(\sigma_i^2/\Delta_i+1)\log T$ of UCB-V~\citep{AudibertMunosSzepesvari2009}, where it comes from the linear term in Bernstein's inequality. Reducing the initialization cost with an adaptive initial radius or a geometric confidence schedule is a natural next step on the upper-bound side.

\begin{figure*}[htbp]
    \centering
    \begin{subfigure}[t]{0.45\textwidth}
        \centering
        \includegraphics[width=\linewidth]{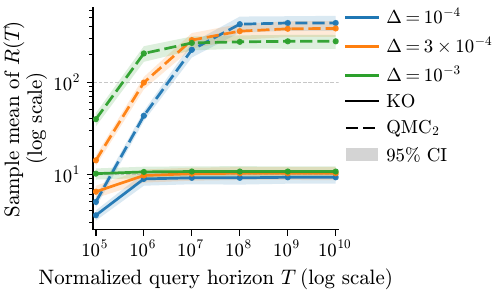}
        \caption{QMAB with two arms and gap $\Delta$.}
        \label{fig:regret-qmab}
    \end{subfigure}
    \hspace{0.03\textwidth}
    \begin{subfigure}[t]{0.45\textwidth}
        \centering
        \includegraphics[width=\linewidth]{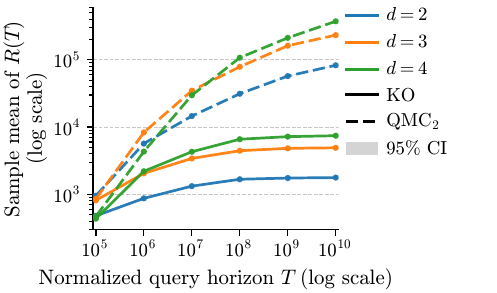}
        \caption{QSLB with $50$ actions in dimension $d$.}
        \label{fig:regret-qslb}
    \end{subfigure}
    \caption{Sample mean regret of QUCB and QLinUCB under KO and QMC$_2$
    query budgets ($\sigma=0.5$, $\delta=10^{-4}$; $100$ paired trials).
    Bands show pointwise $95\%$ bootstrap confidence intervals for the means.}
    \label{fig:regret}
\end{figure*}
\subsection{Upper Bound for Stochastic Linear Bandits}
\label{sec:qslb-upper}

Let $\mathrm{QLinUCB}_{\mathrm{KO}}(\delta)$ denote our adaptation of the QLinUCB controller of \citet{Wan2022} with $\QMCKO$. Let $\lambda>0$ be the regularization parameter, and write ${\iota:=\log(1+L^2T^2/(d\lambda))}$ and ${M:=\max\{1,\lceil d\iota/\log2\rceil\}}$, which bounds the number of completed estimation stages (\Cref{app:qslb-proof}).
\begin{theorem}[Improved QSLB regret]\label{thm:qslb}
Fix $\delta\in(0,1)$ and let $R(T)$ be the regret of $\mathrm{QLinUCB}_{\mathrm{KO}}(\delta)$, with $L$, $S$, $\lambda$ held constant. Under~\Cref{ass:var}, with probability at least $1-\delta$,
\[
R(T)\;=\;O\Bigl((\sigma+1)\,d^2\,\iota^{3/2}\log\frac{eM}{\delta}\Bigr).
\]
Setting $\delta=1/(2T)$ gives $\E[R(T)]=O((\sigma+1) d^2\log^{5/2}(eT))$.
\end{theorem}

The full proof is in \Cref{app:qslb-proof}. Our QSLB upper bound scales as $d^2$ while the standard-basis lower bound (\Cref{cor:qslb-lb}) scales as $d$. The two bounds also differ in their dependence on $T$. Classically, optimistic algorithms can be asymptotically suboptimal on finite action sets~\citep{LattimoreSzepesvari2017}.

\section{Numerical Experiments}
\label{sec:exper}

We study how the query-budget replacement in \Cref{lem:qmc2-ko-replacement} affects QUCB and QLinUCB. Each algorithm is run with two query budgets, labeled KO and QMC$_2$: the budget associated with the KO estimator $\QMCKO$ and the budget associated with the QMC$_2$ estimator $\QMCtwo$. The KO budgets use the stage formulas of \Cref{alg:qucbko,alg:qlinucbko} with normalized coefficient $c_{\mathrm{KO}}=1$, and the QMC$_2$ budgets multiply these unrounded budgets by the overhead factor $g(u)$ of \Cref{sec:substitution}, with leading constant $c_2=1$. The horizon $T$ is therefore measured in normalized query units. The QUCB/QLinUCB runs use a shared synthetic output model: each completed call returns the mean of the selected action plus a uniform error of magnitude at most the requested accuracy. Within each problem, the two versions have the same initialization, confidence rule, update rule, and prescribed outputs on matched logical calls. The query budget determines how far each version progresses within a given horizon. We use $\sigma=0.5$, $\delta=10^{-4}$, and $100$ paired trials per configuration. \Cref{app:exp-details} specifies the protocol.
The experiment code and data are available at
\href{https://github.com/jiaruihub/quantum-bandit-regret-bounds}{\resizebox{0.97\linewidth}{!}{\textsf{https://github.com/jiaruihub/quantum-bandit-regret-bounds}}}.

\Cref{fig:regret} shows the sample mean cumulative regret at $T\in\{10^5,10^6,\ldots,10^{10}\}$. For QMAB (\Cref{fig:regret-qmab}), the arm means are $0.5-\Delta$ and $0.5$, with $\Delta\in\{10^{-4},3\times10^{-4},10^{-3}\}$. For QSLB (\Cref{fig:regret-qslb}), $d\in\{2,3,4\}$ and every instance has $50$ unit actions with the same $49$ suboptimality gaps between $10^{-4}$ and $10^{-2}$, so the dimension sweep keeps the number of actions and the ordered gap spectrum fixed.

The KO budget gives lower sample mean regret at every displayed configuration. At $T=10^{10}$, the ratios of the QMC$_2$ and KO sample means range from $26.1$ to $47.7$ for QMAB and from $46.8$ to $50.2$ for QSLB. The QMAB curves flatten as the arms are resolved, while the QSLB curves continue to increase over the displayed horizons. Because the two versions differ only in their per-call budgets, this comparison depends on the leading coefficients, which are set equal here. Ignoring integer rounding, a call at precision $u=\sigma/\varepsilon$ has $B_2/B_{\mathrm{KO}}=(c_2/c_{\mathrm{KO}})\,g(u)$, and $g(u)$ lies between about $1.3$ and $254$ over completed calls at $T=10^{10}$. The KO budget is smaller only when $c_{\mathrm{KO}}/c_2<g(u)$. This per-call comparison alone does not imply a regret ordering. These results describe the budget mechanism under the prescribed output model and normalization. They do not estimate asymptotic regret exponents or the finite-query performance of an executed quantum estimator.

\section{Conclusion}
\label{sec:conclusion}

We have studied the regret of quantum bandit algorithms in the arm-wise model (\Cref{def:armwise}), which query one classically selected arm at a time. For QMAB, we determined the minimax regret of this class as $\Theta(n\sigma\log T)$ when $\sigma=\Omega(1)$ and $n\max(1,\sigma)\le T^{1-\alpha}$ for $n\ge2$ and fixed $\alpha\in(0,1)$. The lower bound comes from the polynomial-degree argument, and the matching upper bound follows by running the known staged algorithm with a sharper mean estimator. Since the lower bound allows unmeasured quantum workspace to be kept across stages, keeping it does not improve the QMAB minimax rate in this regime. The same estimator substitution improves a direct bounded-variance $\QMCtwo$ baseline, and the QSLB reduction gives $\Omega(\sigma d\log T)$ on the standard basis for $d\ge2$ and $d\max(1,\sigma)\le T^{1-\alpha}$. Our analysis leaves a gap for $\sigma=o(1)$ and a gap in the $d$ and $T$ dependence of our QSLB bounds (\Cref{sec:qslb-upper}). It also leaves open how the achievable regret changes if an oracle accepts a superposition of arm labels.

\par\smallskip
\noindent{\footnotesize This preprint is licensed under \href{https://creativecommons.org/licenses/by/4.0/}{CC BY 4.0}.}

\pdfbookmark[1]{References}{references}

\clearpage
\appendix
\thispagestyle{empty}
\onecolumn
\crefalias{section}{appendix}\crefalias{subsection}{subappendix}\crefalias{subsubsection}{subsubappendix}

\makeatletter\def\cl@section{\@elt{subsection}}\makeatother
\setcounter{theorem}{0}
\renewcommand{\thetheorem}{S\arabic{theorem}}
\def\theHtheorem{S\arabic{theorem}}
\let\thelemma\thetheorem             \let\theHlemma\theHtheorem
\let\theproposition\thetheorem       \let\theHproposition\theHtheorem
\let\thecorollary\thetheorem         \let\theHcorollary\theHtheorem
\let\thedefinition\thetheorem        \let\theHdefinition\theHtheorem
\let\theassumption\thetheorem        \let\theHassumption\theHtheorem
\let\theremark\thetheorem            \let\theHremark\theHtheorem
\setcounter{figure}{0}    \renewcommand{\thefigure}{S\arabic{figure}}       \def\theHfigure{S\arabic{figure}}
\setcounter{table}{0}     \renewcommand{\thetable}{S\arabic{table}}         \def\theHtable{S\arabic{table}}
\setcounter{algorithm}{0} \renewcommand{\thealgorithm}{S\arabic{algorithm}} \def\theHalgorithm{S\arabic{algorithm}}
\setcounter{equation}{0}  \renewcommand{\theequation}{S\arabic{equation}}   \def\theHequation{S\arabic{equation}}

\pdfbookmark[0]{Supplementary Materials}{supplementary-materials}
\aistatstitle{On Regret Bounds of Quantum Bandit Algorithms: \\
Supplementary Materials}

\section*{Appendix}

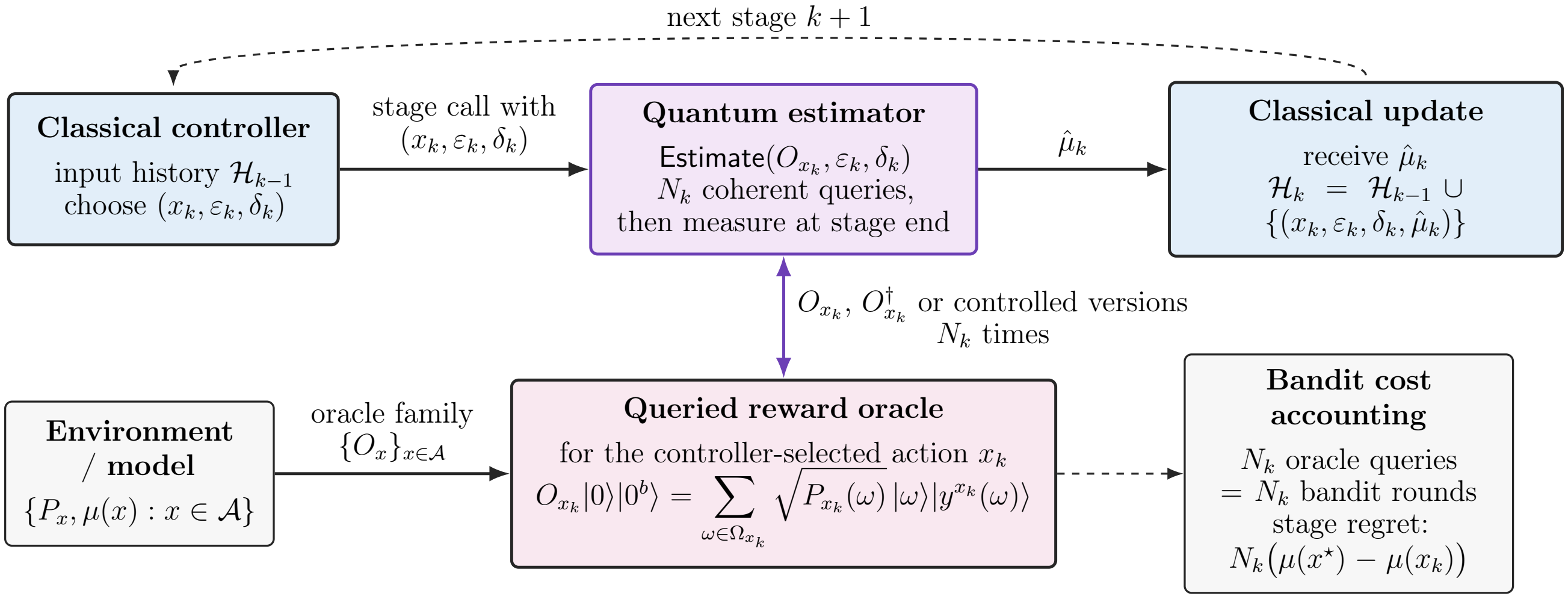
\begin{figure}[!ht]
\centering
\resizebox{\linewidth}{!}{%
\begin{tikzpicture}[
  font=\large,
  >=Latex,
  block/.style={draw=linegray, rounded corners=2.8pt, very thick, align=center, inner sep=7pt},
  qblock/.style={draw=quantumdark, rounded corners=2.8pt, very thick, align=center, inner sep=7pt},
  small/.style={draw=linegray, rounded corners=2.8pt, thick, align=center, inner sep=6pt},
  arr/.style={->, very thick, draw=linegray},
  qarr/.style={<->, very thick, draw=quantumdark},
  darr/.style={->, thick, dashed, draw=linegray},
  lab/.style={font=\small, align=center, fill=white, inner sep=1.8pt},
  biglab/.style={font=\large, align=center, fill=white, inner sep=2pt},
  toplab/.style={font=\large, align=center, fill=white, inner sep=2pt, text height=1.5ex, text depth=.25ex}
]

\node[block, fill=classicalblue, text width=4.20cm, minimum height=2.15cm] (controller) at (0,0)
{\textbf{Classical controller}\\[4pt]
input history $\mathcal H_{k-1}$\\[-1pt]
choose $(x_k,\varepsilon_k,\delta_k)$};

\node[qblock, fill=quantumlight, text width=5.00cm, minimum height=2.40cm, right=3.55cm of controller] (estimator)
{\textbf{Quantum estimator}\\[4pt]
$\mathsf{Estimate}(O_{x_k},\varepsilon_k,\delta_k)$\\[-1pt]
$N_k$ coherent queries,\\[-1pt]
then measure at stage end};

\node[block, fill=classicalblue, text width=5.10cm, minimum height=2.15cm, right=2.70cm of estimator] (update)
{\textbf{Classical update}\\[4pt]
receive $\hat\mu_k$\\[-1pt]
$\mathcal H_k=\mathcal H_{k-1}\cup\{(x_k,\varepsilon_k,\delta_k,\hat\mu_k)\}$};

\draw[arr] (controller.east) --
  node[toplab, above, yshift=5pt] {stage call with\\[-1pt] $(x_k,\varepsilon_k,\delta_k)$}
  (estimator.west);

\draw[arr] (estimator.east) --
  node[toplab, above, yshift=4pt] {$\hat\mu_k$}
  (update.west);

\draw[darr]
  ($(update.north)+(0,0.08)$)
  .. controls +(0,0.78) and +(0,0.78) ..
  node[biglab, above, yshift=1pt] {next stage $k+1$}
  ($(controller.north)+(0,0.08)$);

\node[block, fill=oraclepink, text width=7.25cm, minimum height=2.65cm, below=1.75cm of estimator] (oracle)
{\textbf{Queried reward oracle}\\[4pt]
for the controller-selected action $x_k$\\[-1pt]
$O_{x_k}\ket{0}\ket{0^b}=\displaystyle\sum_{\omega\in\Omega_{x_k}}\sqrt{P_{x_k}(\omega)}\,\ket{\omega}\ket{y^{x_k}(\omega)}$};

\draw[qarr] (estimator.south) --
  node[biglab, right, xshift=3pt] {$O_{x_k}$, $O_{x_k}^{\dagger}$ or controlled versions\\[-1pt] $N_k$ times}
  (oracle.north);

\node[small, fill=modelgray, text width=3.40cm, minimum height=2.05cm, left=3.35cm of oracle] (env)
{\textbf{Environment / model}\\[4pt]
$\{P_x,\mu(x):x\in\mathcal A\}$};

\draw[arr] (env.east) --
  node[toplab, above, yshift=4pt] {oracle family\\[-1pt] $\{O_x\}_{x\in\mathcal A}$}
  (oracle.west);

\node[small, fill=modelgray, text width=4.25cm, minimum height=2.05cm, right=1.80cm of oracle] (cost)
{\textbf{Bandit cost accounting}\\[4pt]
$N_k$ oracle queries\\[-1pt]
$=N_k$ bandit rounds\\[-1pt]
stage regret: $N_k\bigl(\mu(x^\star)-\mu(x_k)\bigr)$};

\draw[darr] (oracle.east) -- (cost.west);

\end{tikzpicture}}
\caption{The staged classical--quantum paradigm. A classical controller picks an arm and an accuracy, a quantum subroutine makes $N_k$ coherent calls to that arm's reward oracle and measures at the end of the stage, and the controller updates from the measured estimate. Each oracle call is one bandit round, so a stage of $N_k$ calls costs $N_k(\mu(x^\star)-\mu(x_k))$ in regret. The upper bounds of \cref{sec:upper} are algorithms of this shape. The lower bound does not need this structure: \cref{thm:qmab-main} also holds for algorithms that adapt within a stage or defer measurement until the horizon.}
\label{fig:blueprint}
\end{figure}

\noindent The appendices contain the proofs omitted from the main text. \Cref{app:ko-proof} proves the boosted Kothari--O'Donnell bound of \Cref{cor:qmcko}. \Cref{app:seq-lb} gives the complete lower-bound proof, and \cref{app:lower-bound-verification} collects optional circuit-level checks for it. \Cref{app:qmc2-ko-replacement} proves the estimator-replacement lemma, \cref{app:qmab-proof,app:qslb-proof} give the upper-bound algorithms and their analyses, and \cref{app:exp-details} describes the experiments. \Cref{fig:blueprint} shows the staged algorithm model, which the upper bounds instantiate and the lower bound generalizes.

Numbers with an \textsf{S} prefix, such as \Cref{thm:qmab-main} or \Cref{fig:blueprint}, refer to these appendices, and plain numbers, such as \Cref{thm:seq-lower}, refer to the main text.

\appendix

\section{Proof of the Kothari--O'Donnell Corollary}
\label{app:ko-proof}

\begin{proof}
Let $\operatorname{stddev}(Y)\le\sigma$. Fix target accuracy $\varepsilon>0$ and failure probability $\delta\in(0,1)$. Set $N=\lfloor\sigma/\varepsilon\rfloor+1$ in~\Cref{thm:ko}. Then $\operatorname{stddev}(Y)/N\le\sigma/N<\varepsilon$, and since $1\le N\le 2\max\{1,\sigma/\varepsilon\}$, one run uses $O(\max\{1,\sigma/\varepsilon\})$ queries; the hidden constant is absorbed into $C_{\mathrm{KO}}$ below. Because $\sigma/N<\varepsilon$, one run outputs an estimate $\hat\mu$ with $\Pr\{|\hat\mu-\mu|\ge\varepsilon\}\le\Pr\{|\hat\mu-\mu|>\sigma/N\}\le 1/3$.

To reduce the failure probability, run $M=\lceil 18\log(1/\delta)\rceil$ independent trials and output their median $\bar\mu$. The median can be at distance $\varepsilon$ or more from $\mu$ only if at least $M/2$ individual runs are. The number of such runs is dominated by a $\mathrm{Bin}(M,1/3)$ random variable, so Hoeffding's inequality gives
\[
  \Pr\!\left\{\mathrm{Bin}(M,1/3)\ge M/2\right\}
  \;\le\;
  \exp\!\left(-2M\left(\tfrac12-\tfrac13\right)^2\right)
  \;=\; e^{-M/18}
  \;\le\; \delta .
\]
Since $M\le 18\log(1/\delta)+1\le18\log(e/\delta)$, the total query cost is $M\cdot O(\max\{1,\sigma/\varepsilon\})=O(\max\{1,\sigma/\varepsilon\}\log(e/\delta))$, which is absorbed into $C_{\mathrm{KO}}$ in~\eqref{eq:qmcko-cost}. Both floors are needed: the maximum with $1$ and the bound $\log(e/\delta)\ge1$ keep the stated cost at one query or more when $\varepsilon>\sigma$ or when $\delta$ is close to $1$.
\end{proof}

\section{Proof of the QMAB and QSLB Lower Bounds}
\label{app:seq-lb}

This appendix proves \cref{thm:qmab-main,thm:qslb-main}, following the sketch in \Cref{sec:seq-lb} and keeping its notation: $\Delta=\tfrac18\min\{1,\sigma\}$ is the gap; $\nu_i$ is the instance at $t=0$ shared by all paths $i\to j$, in which arm $i$ is uniquely optimal and every other arm has gap $\Delta$; $m_{ij}=\E_{\nu_i}[N_j]$ is the expected number of primitive queries to arm $j$ under $\nu_i$; and $R$ is the worst-case expected regret over the hard family. The table at the end of the next subsection lists all symbols. The argument has five steps.
\begin{enumerate}
    \item \Cref{sec:reward-family,sec:oracle-completion} construct a two-point reward family $P_t$ and explicit oracles whose entries are Laurent polynomials of degree at most one in $z=e^{\iu t}$.
    \item \Cref{sec:hard-family} places these oracles on ordered-pair paths $i\to j$, along which only arm $j$ varies, so that query costs are charged to an arm that is suboptimal at the shared endpoint.
    \item \Cref{sec:truncation} stops each execution before its $(q_{ij}+1)$st call to arm $j$, with the cutoff $q_{ij}=\lfloor8m_{ij}\rfloor$ frozen at the endpoint. After setting aside the linear regime $R\ge\Delta T/16$, it shows that the completion probability $F_{ij}$ is large at $t=0$ and small on the promotion interval $[\kappa/2,\kappa]$.
    \item \Cref{sec:polynomial-representation} proves that $F_{ij}$ is a bounded trigonometric polynomial of degree at most $2q_{ij}$, with one coefficient vector for all real $t$. \Cref{sec:propagation,sec:per-arm-bound} show that such a polynomial can be large at $0$ and small on the whole interval only if its degree is large, which gives the per-pair bound $m_{ij}=\Omega((\sigma/\Delta)\log(\Delta T/2R))$.
    \item \Cref{sec:summation,sec:Lambert-solution} add these costs at the shared endpoint and solve the resulting implicit inequality for $R$, and \cref{sec:qslb-reduction} transfers the bound to linear bandits.
\end{enumerate}
The argument uses only arm-query counts and whether the truncated run reaches the horizon, never the estimates themselves, so the bound needs no assumption on the mean estimator. \Cref{app:lower-bound-verification} collects optional circuit-level checks.

\subsection{Model, Problem Class, and Main Statements}

\subsubsection{Arm-wise quantum multi-armed bandits}

Fix integers $n\ge2$ and $T\ge1$, and a variance parameter $\sigma>0$.  An $n$-armed instance consists of reward distributions $(P_1,\ldots,P_n)$ with means
\[
    \mu_i:=\E_{Y\sim P_i}[Y]\in[0,1]
\]
and variances
\[
    \Var_{Y\sim P_i}(Y)\le\sigma^2.
\]
The reward values themselves need not be supported in $[0,1]$; only their means and variances are constrained.  This is the bounded-variance setting used by the lower bound.

For each arm $i$, the bandit instance supplies a unitary reward oracle $O_i$ whose action on a designated zero input prepares an amplitude encoding of $P_i$.  The all-zero action does not uniquely determine the remaining columns of the unitary.  Accordingly, an oracle instance includes both the reward distributions and a valid unitary completion of each reward-state preparation map.

For fixed known inputs such as $n$, $T$, and $\sigma$, the algorithm and every instance under comparison use a common finite oracle-register interface known to the algorithm.  The lower bound needs only the common two-outcome and value-register interface constructed in \cref{sec:oracle-completion}; the minimax supremum may be restricted to that compatible subclass.

We consider algorithms satisfying the following arm-wise query convention.
\begin{definition}[Arm-wise query model]
\label{def:arm-wise-model}
At each query, the algorithm classically selects an arm $i\in[n]$ and invokes one of
\[
    O_i,\qquad O_i^\dagger,
\]
or a controlled version of either unitary.  Controlled access is allowed as additional algorithmic power; an algorithm using only $O_i$ and $O_i^\dagger$ is a special case.  Each primitive invocation counts as one query assigned to arm $i$, including an invocation whose control register is in superposition.

The algorithm is a finite adaptive quantum circuit.  For fixed known inputs $n$, $T$, and $\sigma$, its possible classical transcripts form a finite tree.  It starts from a fixed finite-dimensional state, and every root-to-leaf execution contains exactly $T$ charged primitive calls.  Between calls it may apply arbitrary instance-independent quantum channels and measurements.  Each measurement has finitely many recorded outcomes, its outcome maps together form a trace-preserving operation, and the observed outcome may determine the next operation.  Finite classical randomization is included in the same way.  Registers and operations may differ between transcripts, and the algorithm may retain unmeasured quantum workspace coherently throughout the horizon.  Every non-oracle operation and every control rule is independent of the unknown instance.

Arm selection is classical: a query is addressed to one named arm before it is made.  A coherent select oracle of the form $\sum_i\proj{i}\otimes O_i$, which queries several arm addresses in superposition, is not part of this model.  Oracle access is black-box execution access; the algorithm is not given a readable description from which an unknown oracle parameter can be extracted without a query.
\end{definition}

The finiteness condition is the standard circuit-model convention.  It constrains only one execution tree for fixed inputs; circuit size may grow with $T$, the requested precision, or the confidence level.

The word ``primitive'' fixes the accounting convention used throughout the proof.  If a circuit applies a Grover iterate containing $O_i$ and $O_i^\dagger$, both occurrences are charged.  If phase estimation applies a controlled power $Q^{2^\ell}$, that power is expanded into $2^\ell$ uses of $Q$, and every reward-oracle occurrence inside those uses is charged separately.  Neither powered oracles nor parallel batches are available at unit cost.  There is no expected-active-query convention: a controlled occurrence is charged once even if its control is coherently inactive on part of the state.  The horizon counts reward-oracle calls, not completed estimates or stages.  The exactly-$T$ convention is substantive because regret is charged only on selected queries; an at-most-$T$ model with unspent queries free would admit a zero-query procedure with zero query regret.

Ordinary oracle-based quantum mean estimation fits this convention.  From its classical transcript, a bandit algorithm may choose an arm, an accuracy, and a confidence level and then run any finite estimation circuit on that arm.  This includes standard and iterative amplitude estimation, phase estimation, median boosting, retained work registers, and transcript-dependent stopping within the fixed $T$-query horizon.  The proof expands each estimation stage into its individual oracle calls.  The estimator's numerical output is simply another part of the transcript; the unknown path parameter introduced below enters only through the reward oracle.

The following table records how the common components of a mean-estimation routine are represented in the proof.  The explicit compatibility of the hard oracle with the synthesizer-plus-value interface is verified in \cref{sec:qme-interface}.
\begin{center}
\small
\begin{tabular}{@{}>{\raggedright\arraybackslash}p{0.23\linewidth}>{\raggedright\arraybackslash}p{0.31\linewidth}>{\raggedright\arraybackslash}p{0.39\linewidth}@{}}
\toprule
Mean-estimation component & Query accounting & Role in the polynomial proof \\
\midrule
State preparation and its inverse & One charge for each $O_i$ or $O_i^\dagger$ occurrence & Each varying-arm call increases the Laurent degree of every density-matrix entry by at most two. \\
\addlinespace[0.35em]
Controlled state preparation & One charge for each controlled occurrence & The control adds a constant block and does not change the degree rule. \\
\addlinespace[0.35em]
Grover reflection & Charge the preparation and inverse inside the reflection & Fixed reflections and $t$-independent, reward-value-controlled phase gates preserve degree. \\
\addlinespace[0.35em]
Controlled powers in phase estimation & Expand the power and charge every underlying call & The degree grows with the actual base-query count, including all repetitions. \\
\addlinespace[0.35em]
Measurement, boosting, and adaptive precision & No oracle charge for the fixed processing itself & Transcript-dependent but parameter-independent operations preserve branchwise degree. \\
\bottomrule
\end{tabular}
\end{center}

Let $I_s\in[n]$ denote the arm to which the $s$th query of an algorithm $\Alg$ is assigned.  For an instance with optimal mean
\[
    \mu^\star:=\max_{i\in[n]}\mu_i,
\]
its query regret is
\begin{equation}
    R_T(\Alg)
    :=
    \sum_{s=1}^{T}\bigl(\mu^\star-\mu_{I_s}\bigr).
    \label{eq:qmab-regret}
\end{equation}
After fixing an algorithm, we suppress $\Alg$ and write simply $R_T$.
For each arm $j$, define its total charged-query count
\begin{equation}
    N_j:=\sum_{s=1}^{T}\mathbf{1}\{I_s=j\}.
    \label{eq:Nj-def}
\end{equation}
Pathwise,
\begin{equation}
    \sum_{j=1}^{n}N_j=T.
    \label{eq:query-count-sum}
\end{equation}

Let $\Pclass_{n,\sigma}$ denote the resulting class of admissible $n$-armed reward-oracle instances.

The main lower bound is the following.
\begin{theorem}[QMAB lower bound]
\label{thm:qmab-main}
There is a universal constant $c>0$ such that, for every $n\ge2$, $T\ge1$, and $\sigma>0$, with $T_\sigma:=T/\max\{1,\sigma\}$,
\begin{equation}
    \inf_{\Alg}
    \sup_{\nu\in\Pclass_{n,\sigma}}
    \E_{\nu}[R_T(\Alg)]
    \ge
    c\,\sigma\min\left\{
        T_\sigma,\;
        n\log\left(e+\frac{T_\sigma}{n}\right)
    \right\}.
    \label{eq:qmab-main-bound}
\end{equation}
\end{theorem}

\Cref{thm:qmab-main} is \Cref{thm:seq-lower}, stated through the minimax value; the pointwise form is derived after \eqref{eq:R-final-hard-family}. The construction uses reward values $\frac12\pm\sigma$, which leave $[0,1]$ once $\sigma>\frac12$; \cref{sec:finite-encoding} explains why these instances are admissible and why rewards in $[0,1]$ cannot exhibit this dependence for arbitrarily large $\sigma$.

The exact bound has the following simpler form when the horizon dominates the number of arms and the variance scale.
\begin{corollary}[Logarithmic regime]
\label{cor:qmab-log-regime}
Fix $\alpha\in(0,1)$.  If
\begin{equation}
    n\max\{1,\sigma\}\le T^{1-\alpha},
    \label{eq:large-horizon-condition}
\end{equation}
then, for every $T\ge2$,
\begin{equation}
    \inf_{\Alg}
    \sup_{\nu\in\Pclass_{n,\sigma}}
    \E_{\nu}[R_T(\Alg)]
    =\Omega_{\alpha}(n\sigma\log T).
    \label{eq:qmab-log-bound}
\end{equation}
\end{corollary}

\Cref{cor:qmab-log-regime} is the large-horizon clause of
\Cref{thm:seq-lower}.

\subsubsection{Quantum stochastic linear bandits}

For the reduction, consider the normalized $d$-dimensional stochastic linear bandit class in which
\begin{equation}
    \A\subseteq\{x\in\R^d:\norm{x}_2\le1\},
    \qquad
    \norm{\theta^\star}_2\le1,
    \label{eq:qslb-normalization}
\end{equation}
and the reward associated with action $x$ has mean
\begin{equation}
    \E[Y_x]=x^\top\theta^\star
    \label{eq:qslb-linear-mean}
\end{equation}
and variance at most $\sigma^2$.  A query is assigned to one classically selected action and invokes that action's reward oracle, inverse, or controlled version.  Algorithms obey the same finite adaptive circuit model and primitive-call accounting convention as in \cref{def:arm-wise-model}, with actions replacing arms.

The cumulative query regret of an algorithm $\Alg$ is
\begin{equation}
    R_T^{\QSLB}(\Alg)
    :=
    \sum_{s=1}^{T}
    \left(
        \max_{x\in\A}x^\top\theta^\star
        -x_s^\top\theta^\star
    \right).
    \label{eq:qslb-regret}
\end{equation}
As above, the algorithm argument is suppressed once it has been fixed.

The reduction proved in \cref{sec:qslb-reduction} yields the following statement.
\begin{theorem}[QSLB lower bound through a standard-basis subclass]
\label{thm:qslb-main}
There is a universal constant $c>0$ such that the following holds for every $d\ge2$, $T\ge1$, and $\sigma>0$.  There exist a finite action set $\A_0\subseteq\{x\in\R^d:\norm{x}_2\le1\}$ and, on that action set, an admissible parameter-oracle family $\mathcal G^{\mathrm{lin}}_{d,\sigma}$ such that every $T$-query algorithm $\Alg_{\mathrm{lin}}$ on $\A_0$ satisfies
\begin{equation}
    \sup_{\theta\in\mathcal G^{\mathrm{lin}}_{d,\sigma}}
    \E_{\theta}[R_T^{\QSLB}(\Alg_{\mathrm{lin}})]
    \ge
    c\,\sigma\min\left\{
        T_\sigma,\;
        d\log\left(e+\frac{T_\sigma}{d}\right)
    \right\},
    \label{eq:qslb-main-bound}
\end{equation}
where $T_\sigma=T/\max\{1,\sigma\}$ as in \cref{thm:qmab-main}. Moreover, for every fixed $\alpha\in(0,1)$, if
\begin{equation}
    d\max\{1,\sigma\}\le T^{1-\alpha},
\end{equation}
then the lower bound becomes $\Omega_{\alpha}(d\sigma\log T)$ for every $T\ge2$.
\end{theorem}

\Cref{cor:qslb-lb} is \Cref{thm:qslb-main} with $\A_0=\{e_1,\ldots,e_d\}$. Here $\E_\theta$ is expectation under the reward-oracle implementation paired with $\theta$. Because the action set is part of the problem instance, the result applies to every QSLB class containing $\A_0$, $\mathcal G^{\mathrm{lin}}_{d,\sigma}$, and those oracle implementations. It does not by itself give the same bound for a learner promised a larger fixed action set, such as the nonnegative part of the Euclidean unit ball, whose extra actions may reveal additional linear measurements.

For reference, the following table lists the main symbols in the order in which they appear.

\begin{center}
\small
\begin{tabular}{@{}>{\raggedright\arraybackslash}p{0.31\linewidth}
                  >{\raggedright\arraybackslash}p{0.63\linewidth}@{}}
\toprule
Symbol & Meaning \\
\midrule
$i,j$ & fixed-arm and varying-arm indices on $\nu_{i\to j,t}$; $a$ is a generic third arm \\
$\Pclass_{n,\sigma}$ & admissible instances: $n$ arms, per-arm variance at most $\sigma^2$ \\
$T_\sigma=T/\max\{1,\sigma\}$ & the horizon divided by $\max\{1,\sigma\}=\sigma/(8\Delta)$, the resolution cost up to a constant \\
$\Delta=\tfrac18\min\{1,\sigma\}$ & the baseline-to-fixed-arm gap and the minimum advantage of arm $j$ on the interval \\
$t\in\R$ & the real parameter indexing an oracle path; $\phi_t$ is its rotation angle \\
$\tinc$ & the parameter assigned to the fixed arm $i$ \\
$\kappa=\arcsin(2\Delta/\sigma)$ & right endpoint of the promotion interval $[\kappa/2,\kappa]$ \\
$P_t$, $O_t$ & the reward distribution at $t$ and its complete unitary implementation \\
$\iu$ & the imaginary unit $\sqrt{-1}$; $k$ indexes Fourier coefficients \\
$\Hard$ & the hard family; $\nu_i$ and $\nu_{i\to j,t}$ are its members \\
$h$ & a transcript prefix, equivalently a node of the classical control tree; $\mathscr H$ is the set of full transcripts \\
$N_j$, $n_j(h)$ & random total arm-$j$ query count; the deterministic count recorded by $h$ \\
$m_{ij}=\E_{\nu_i}[N_j]$ & expected arm-$j$ queries at the endpoint instance \\
$q_{ij}=\lfloor 8m_{ij}\rfloor$ & the arm-$j$ timeout budget on the path $i\to j$ \\
$\Trunc_{ij}$ & the truncated experiment that stops before call $q_{ij}+1$ to arm $j$ \\
$F_{ij}(t)$ & probability that $\Trunc_{ij}$ reaches the $T$-query horizon \\
$D$, $w$, $\zeta$ & degree bound, interval scale, and smallness level in the analytic lemma \\
$R_T$, $R$ & cumulative regret; worst-case expected regret over $\Hard$ \\
$\eta=2R/(\Delta T)$ & the level converting a regret bound into smallness of $F_{ij}$ \\
$\Lambda=c_1(n-1)\sigma$ & coefficient of the implicit inequality $R\ge\Lambda\log(R_{\mathrm{lin}}/R)$ \\
$R_{\mathrm{lin}}=\Delta T/2$ & the linear-regret scale that inequality is measured against \\
$\theta$ & the QSLB parameter vector, used only in \cref{sec:qslb-reduction} \\
\bottomrule
\end{tabular}
\end{center}

We write the instance as a subscript on the expectation, as in $\E_{\nu_i}[R_T]$.

\subsection{A Continuous Two-Point Reward Family}
\label{sec:reward-family}

The reward family is designed to satisfy three requirements at once.  First, the scale $\Delta$ creates regret gaps of order $\min(1,\sigma)$.  Second, an angular width $\kappa=\Theta(\Delta/\sigma)$ turns a polynomial degree lower bound into the quantum resolution cost $\Theta(\sigma/\Delta)$.  Third, rotation by the unknown angle makes every oracle entry a Laurent polynomial of degree at most one in $e^{\iu t}$.  The calculations below verify each property exactly.

\subsubsection{Choice of the gap and angular scale}

Set
\begin{equation}
    \Delta:=\frac18\min\{1,\sigma\},
    \qquad
    \kappa:=\arcsin\left(\frac{2\Delta}{\sigma}\right).
    \label{eq:Delta-kappa-def}
\end{equation}
Since $\min\{1,\sigma\}\le\sigma$, the arcsine argument satisfies $2\Delta/\sigma\le1/4$, so $\kappa$ is well defined and
\begin{equation}
    0<\kappa\le\arcsin(1/4)<\frac{\pi}{12}<1.
    \label{eq:kappa-small}
\end{equation}
To compare $\kappa$ with $\Delta/\sigma$, write $\arcsin x=\int_0^x(1-u^2)^{-1/2}\,du$. For $0\le u\le x\le1/4$ the integrand lies between $1$ and $(1-x^2)^{-1/2}\le(15/16)^{-1/2}=4/\sqrt{15}$, so
\[
    x\le\arcsin x\le\frac{4}{\sqrt{15}}\,x
    \qquad(0\le x\le1/4).
\]
With $x=2\Delta/\sigma$ this gives
\begin{equation}
    \frac{2\Delta}{\sigma}\le\kappa\le\frac{8}{\sqrt{15}}\frac{\Delta}{\sigma},
    \qquad\text{so}\qquad
    \kappa=\Theta\left(\frac{\Delta}{\sigma}\right).
    \label{eq:kappa-two-sided}
\end{equation}
The explicit inequalities, not only the asymptotic form, are used later.

\subsubsection{Reward distributions, mean, and variance}

Define the two reward values and the angle
\begin{equation}
    v_\pm:=\frac12\pm\sigma,
    \qquad
    \phi_t:=\frac{\pi}{4}-t
    \quad(t\in\R),
    \label{eq:reward-values}
\end{equation}
and the two-point distribution
\begin{equation}
    P_t(v_+):=\cos^2\phi_t,
    \qquad
    P_t(v_-):=\sin^2\phi_t,
    \label{eq:Pt-def}
\end{equation}
which is a probability distribution for every real $t$. Let $Y_t\sim P_t$. Since $Y_t-\frac12$ equals $\sigma$ with probability $\cos^2\phi_t$ and $-\sigma$ with probability $\sin^2\phi_t$, and $2\phi_t=\pi/2-2t$,
\begin{equation}
    \mu(t):=\E[Y_t]
    =\frac12+\sigma\bigl(\cos^2\phi_t-\sin^2\phi_t\bigr)
    =\frac12+\sigma\cos(2\phi_t)
    =\frac12+\sigma\sin(2t).
    \label{eq:mean-final}
\end{equation}
Because $(Y_t-\frac12)^2=\sigma^2$ almost surely,
\begin{equation}
    \Var(Y_t)
    =\E\Bigl[\bigl(Y_t-\tfrac12\bigr)^2\Bigr]-\bigl(\E[Y_t]-\tfrac12\bigr)^2
    =\sigma^2-\sigma^2\sin^2(2t)
    =\sigma^2\cos^2(2t)
    \le\sigma^2,
    \label{eq:variance-final}
\end{equation}
so every distribution in the family satisfies the variance constraint.

\subsubsection{Special parameter values and mean gaps}

Define
\begin{equation}
    \tinc:=\frac12\arcsin\left(\frac{\Delta}{\sigma}\right),
    \label{eq:tinc-def}
\end{equation}
which is well defined because $\Delta/\sigma\in(0,1/8]$. Then $\sin(2\tinc)=\Delta/\sigma$, so
\begin{equation}
    \mu(0)=\frac12,
    \qquad
    \mu(\tinc)=\frac12+\Delta.
    \label{eq:mu-tinc}
\end{equation}
For $t\in[\kappa/2,\kappa]$, \eqref{eq:kappa-small} gives $0\le2t\le2\kappa<\pi/6$, where the sine is increasing. Hence, using $\sin\kappa=2\Delta/\sigma$,
\begin{equation}
    \mu(t)\ge\mu(\kappa/2)=\frac12+\sigma\sin\kappa=\frac12+2\Delta
    \label{eq:promoted-mean-lower}
\end{equation}
and
\begin{equation}
    \mu(t)\le\mu(\kappa)=\frac12+2\sigma\sin\kappa\cos\kappa=\frac12+4\Delta\cos\kappa\le\frac12+4\Delta\le1,
    \label{eq:promoted-mean-upper}
\end{equation}
where the last step uses $\Delta\le1/8$. Consequently, every hard-family mean lies in $[0,1]$. The three parameter ranges have distinct roles: $P_0$ has the baseline mean $1/2$, $P_{\tinc}$ gives the fixed arm mean $1/2+\Delta$, and every $P_t$ with $t\in[\kappa/2,\kappa]$ gives arm $j$ mean at least $1/2+2\Delta$.

\subsubsection{Reward support and finite precision}
\label{sec:finite-encoding}

Two features of the support $\{v_-,v_+\}$ delimit the problem class and the encoding convention.

The reward values leave $[0,1]$ once $\sigma>1/2$. A random variable supported in $[0,1]$ has variance at most $1/4$, so no bounded-value family can witness growth with $\sigma$ beyond a constant scale. The class $\Pclass_{n,\sigma}$ constrains only means and variances, and every member of the hard family satisfies both constraints by \eqref{eq:variance-final} and \eqref{eq:promoted-mean-upper}. The large-$\sigma$ branch of \eqref{eq:qmab-main-bound} is therefore a statement about bounded variance, not about bounded rewards. For $\sigma\le1/2$ the values lie in $[0,1]$, and the family is also a bounded-reward family.

The values can also be represented exactly in the finite-bit oracle model. For the fixed known parameter $\sigma>0$, choose
\[
    \widehat\sigma:=2^{\lfloor\log_2\sigma\rfloor},
    \qquad
    \sigma/2<\widehat\sigma\le\sigma.
\]
A finite signed fixed-point register with sufficiently many integer and fractional bits represents $1/2\pm\widehat\sigma$ and $\pm\widehat\sigma$ exactly, and the same register is used by every compared instance. Construct the hard family with $\widehat\sigma$: set $\Delta=\frac18\min\{1,\widehat\sigma\}$ and compute $\kappa$ and $\tinc$ from $\widehat\sigma$. The learner still receives $\sigma$. Since $T_{\widehat\sigma}\ge T_\sigma$ and $\widehat\sigma>\sigma/2$, the lower bound loses at most a factor of two. We write $\sigma$ for the construction scale below. A problem with one fixed coarse value grid independent of $\sigma$ is a different oracle class.

\subsection{Explicit Reward-Oracle Completion}
\label{sec:oracle-completion}

This construction has two jobs.  A reward distribution determines the oracle only on its designated zero input, whereas an algorithm may query arbitrary input states and may use the inverse.  We must therefore specify every column of the unitary.  At the same time, the completion must expose the analytic fact used later: one varying oracle call contributes at most one phase unit to amplitudes and at most two to density-matrix probabilities.

Let the outcome register be two-dimensional with orthonormal basis $\ket{\omega_+}$ and $\ket{\omega_-}$.  Let the value register contain orthogonal encodings $\ket{v_+}$ and $\ket{v_-}$ of the two reward values in \eqref{eq:reward-values}.  Choose a fixed relabeling unitary $J$ with
\begin{equation}
    J\ket{0}=\ket{\omega_+},
    \qquad
    J\ket{1}=\ket{\omega_-},
    \label{eq:J-outcome-labels}
\end{equation}
and a fixed reversible value-loading unitary $V$ acting on computational-basis value strings by
\begin{equation}
    V\ket{\omega_s}\ket{y}
    =
    \ket{\omega_s}\ket{y\oplus\operatorname{enc}(v_s)}
    \qquad(s\in\{+,-\}),
    \label{eq:V-value-loader}
\end{equation}
where $\Ival$ is the identity on the $b_{\mathrm{val}}$-qubit value register, $\operatorname{enc}(v_s)$ is the chosen $b_{\mathrm{val}}$-bit encoding, $\ket{v_s}:=\ket{\operatorname{enc}(v_s)}$, and $\oplus$ denotes bitwise XOR on $b_{\mathrm{val}}$-bit strings.  Thus $V\ket{\omega_s}\ket{0_{b_{\mathrm{val}}}}=\ket{\omega_s}\ket{v_s}$.  Both $J$ and $V$ are unitaries.  Set
\begin{equation}
    \Uenc:=V(J\otimes \Ival).
    \label{eq:Uenc-factorization}
\end{equation}
Then $\Uenc$ is fixed and satisfies
\begin{align}
    \Uenc\ket{0}\ket{0_{b_{\mathrm{val}}}}
    &=
    \ket{\omega_+}\ket{v_+},
    \label{eq:Uenc-first-column}
    \\
    \Uenc\ket{1}\ket{0_{b_{\mathrm{val}}}}
    &=
    \ket{\omega_-}\ket{v_-}.
    \label{eq:Uenc-second-column}
\end{align}
The subscript ``enc'' records that this is the fixed encoding stage that labels an outcome and loads its value.  The explicit factorization in \eqref{eq:Uenc-factorization} will also connect the combined reward oracle to the standard source-code interface for quantum mean estimation.

Using the convention
\begin{equation}
    R_y(2\varphi)
    =
    \begin{pmatrix}
        \cos\varphi & -\sin\varphi\\
        \sin\varphi & \cos\varphi
    \end{pmatrix},
    \label{eq:Ry-convention}
\end{equation}
define
\begin{equation}
    O_t
    :=
    \Uenc\bigl(R_y(2\phi_t)\otimes \Ival\bigr).
    \label{eq:Ot-def}
\end{equation}
Then
\begin{align}
    O_t\ket{0}\ket{0_{b_{\mathrm{val}}}}
    &=
    \Uenc\left(
        \cos\phi_t\ket{0}
        +
        \sin\phi_t\ket{1}
    \right)\ket{0_{b_{\mathrm{val}}}}
    =
    \cos\phi_t \Uenc\ket{0}\ket{0_{b_{\mathrm{val}}}}
    +
    \sin\phi_t \Uenc\ket{1}\ket{0_{b_{\mathrm{val}}}}
    \notag\\
    &=
    \cos\phi_t\ket{\omega_+}\ket{v_+}
    +
    \sin\phi_t\ket{\omega_-}\ket{v_-}.
    \label{eq:Ot-state-preparation}
\end{align}
Measuring the outcome and value registers in this state produces $v_+$ with probability $\cos^2\phi_t$ and $v_-$ with probability $\sin^2\phi_t$.  At every angle used in the hard family, both amplitudes are nonnegative, so \eqref{eq:Ot-state-preparation} has the usual positive-square-root reward-oracle form. At other real angles the amplitudes may change sign, but $O_t$ is still unitary, which is all that the global bound \eqref{eq:event-global-bound} needs.

\subsubsection{Compatibility with the quantum mean-estimation interface}
\label{sec:qme-interface}

The operational source-code model of quantum mean estimation separates a probability synthesizer from a value oracle and grants controlled execution of those circuits and their inverses~\citep{KothariODonnell2023}.  Here ``source code'' is used in this query-complexity sense; it is not a readable classical string that discloses the unknown $t$.  In the present construction, define
\begin{equation}
    S_t:=J R_y(2\phi_t).
    \label{eq:St-synthesizer}
\end{equation}
Then $S_t\ket{0}=\cos\phi_t\ket{\omega_+}+\sin\phi_t\ket{\omega_-}$ synthesizes the two-outcome distribution, while the value loader $V$ in \eqref{eq:V-value-loader} is independent of $t$.  Equations \eqref{eq:Ot-def} and \eqref{eq:Uenc-factorization} give the exact identity
\begin{equation}
    O_t=V(S_t\otimes \Ival).
    \label{eq:combined-separated-interface}
\end{equation}
Consequently, a separated-interface call to $S_t$ can be implemented from one call to $O_t$ followed by the fixed gate $V^\dagger$, and a combined-interface call to $O_t$ can be implemented from one call to $S_t$ followed by $V$.  The same equivalence holds for inverses and controlled calls, with only fixed gates added.  The varying part of the hard oracle is therefore an ordinary state-synthesis oracle, not an artificial encoding unavailable to mean estimation.

This factorization also explains why the fixed-support design matters.  The two numerical values $v_+$ and $v_-$ do not change with $t$.  Therefore the value oracle, comparisons with thresholds, reversible arithmetic on the value register, and reward-value-controlled phase rotations are all fixed operations.  Only the probability synthesizer varies.  A Grover reflection about the synthesized state uses one $S_t$ and one $S_t^\dagger$ call together with fixed reflections, and a phase-estimation power repeats such a circuit.

After expansion into primitive calls, the model includes standard amplitude-estimation routines and, separately, the Kothari--O'Donnell mean estimator as finite adaptive subroutines.  The latter is not simply standard amplitude estimation: its central primitive applies phase estimation to a Grover iterate carrying a value-dependent complex phase, described in \cref{app:ko-implementation}, and then uses adaptive classical reductions.  In both cases, every dependence on $t$ enters through an occurrence of $S_t$, $S_t^\dagger$, or a controlled version, and \eqref{eq:combined-separated-interface} implements each such occurrence using exactly one charged call to $O_t$, $O_t^\dagger$, or its controlled version.  \Cref{app:ko-implementation} gives the oracle-level Kothari--O'Donnell implementation and exact call accounting, concluding in \cref{prop:ko-compatibility}.

\subsubsection{Entry-by-entry Laurent expansion of every allowed query}
\label{sec:oracle-laurent-expansion}

The degree claim is elementary, but we display every coefficient because this is where the query-to-degree principle of the polynomial method~\citep{BealsEtAl2001} meets the continuous oracle parameter: the unknown enters every allowed query only through $z=e^{\iu t}$, with exponents in $\{-1,0,1\}$, where the exponent-$0$ term occurs only in controlled calls. Put
\begin{equation}
    z:=e^{\iu t}.
    \label{eq:z-def}
\end{equation}
A Laurent polynomial in $z$ is a finite Fourier series $\sum_k a_k z^k=\sum_k a_k e^{\iu kt}$; its degree is the largest $\abs{k}$ with a nonzero coefficient.  Euler's identities give
\begin{equation}
    \cos t=\frac{z+z^{-1}}{2},
    \qquad
    \sin t=\frac{z-z^{-1}}{2\iu}.
    \label{eq:sin-cos-Laurent}
\end{equation}
Because $\phi_t=\pi/4-t$,
\begin{align}
    \cos\phi_t
    &=
    \frac{\cos t+\sin t}{\sqrt2}
    =
    \frac{(1+\iu)z^{-1}+(1-\iu)z}{2\sqrt2},
    \label{eq:cos-phi-Laurent}
    \\
    \sin\phi_t
    &=
    \frac{\cos t-\sin t}{\sqrt2}
    =
    \frac{(1-\iu)z^{-1}+(1+\iu)z}{2\sqrt2}.
    \label{eq:sin-phi-Laurent}
\end{align}
Substituting these two scalar formulas into the matrix in \eqref{eq:Ry-convention} gives the explicit identity
\begin{equation}
    R_y(2\phi_t)
    =
    z^{-1}B_{-1}+zB_{+1},
    \label{eq:Ry-explicit-Laurent}
\end{equation}
where the two coefficient matrices are fixed:
\begin{equation}
    B_{-1}
    :=
    \frac{1}{2\sqrt2}
    \begin{pmatrix}
        1+\iu & -(1-\iu)\\
        1-\iu & 1+\iu
    \end{pmatrix},
    \qquad
    B_{+1}
    :=
    \frac{1}{2\sqrt2}
    \begin{pmatrix}
        1-\iu & -(1+\iu)\\
        1+\iu & 1-\iu
    \end{pmatrix}.
    \label{eq:Bpm-explicit}
\end{equation}
Thus the whole varying rotation, not only each of its entries, is a linear combination of two fixed matrices with scalar coefficients $z^{-1}$ and $z$.

Multiplication by the fixed encoding gate $\Uenc$ changes only the coefficient matrices.  With
\begin{equation}
    L^{(O)}_{-1}:=\Uenc(B_{-1}\otimes \Ival),
    \qquad
    L^{(O)}_{+1}:=\Uenc(B_{+1}\otimes \Ival),
    \label{eq:oracle-coefficient-matrices}
\end{equation}
the complete reward oracle has the same two-term Laurent expansion
\begin{equation}
    O_t=z^{-1}L^{(O)}_{-1}+zL^{(O)}_{+1}.
    \label{eq:Ot-explicit-Laurent}
\end{equation}
For real $t$, complex conjugation sends $z$ to $z^{-1}$, so taking the inverse gives
\begin{equation}
    O_t^\dagger
    =
    z^{-1}\bigl(L^{(O)}_{+1}\bigr)^\dagger
    +z\bigl(L^{(O)}_{-1}\bigr)^\dagger.
    \label{eq:Otdag-explicit-Laurent}
\end{equation}
The inverse therefore has exactly the same exponent set $\{-1,1\}$.

Controlled access introduces only a parameter-independent block.  Indeed,
\begin{align}
    \operatorname{ctrl}(O_t)
    &:=
    \proj{0}\otimes I_{\mathrm{tar}}+\proj{1}\otimes O_t
    \notag\\
    &=
    K^{\mathrm{ctrl}}_0+z^{-1}K^{\mathrm{ctrl}}_{-1}+zK^{\mathrm{ctrl}}_{+1},
    \label{eq:controlled-Ot}
\end{align}
where
\begin{equation}
    K^{\mathrm{ctrl}}_0:=\proj{0}\otimes I_{\mathrm{tar}},
    \qquad
    K^{\mathrm{ctrl}}_{-1}:=\proj{1}\otimes L^{(O)}_{-1},
    \qquad
    K^{\mathrm{ctrl}}_{+1}:=\proj{1}\otimes L^{(O)}_{+1}.
\end{equation}
Here $I_{\mathrm{tar}}$ is the identity on the complete target space of $O_t$.  The controlled inverse is equally explicit:
\begin{equation}
    \operatorname{ctrl}(O_t^\dagger)
    =
    \proj{0}\otimes I_{\mathrm{tar}}
    +z^{-1}\!\left(\proj{1}\otimes\bigl(L^{(O)}_{+1}\bigr)^\dagger\right)
    +z\!\left(\proj{1}\otimes\bigl(L^{(O)}_{-1}\bigr)^\dagger\right).
    \label{eq:controlled-Otdag-explicit}
\end{equation}
Consequently, every allowed varying-arm primitive has a common representation
\begin{equation}
    Q_t=\sum_{r=-1}^{1}z^r L_r,
    \label{eq:generic-query-Laurent}
\end{equation}
for fixed coefficient matrices $L_{-1},L_0,L_{+1}$; for an ordinary call, $L_0=0$. The transcript determines which call is made, and therefore which fixed triple of matrices appears.

Finally, \eqref{eq:Ot-def} defines a unitary for every real $t$, even though only a small set of angles will be used as bandit instances.  Running the same fixed truncated experiment at every real $t$ therefore produces a genuine probability in $[0,1]$.  This global physical extension supplies the global boundedness required by the later propagation lemma.

\subsection{A Permutation-Symmetric Hard Family}
\label{sec:hard-family}

The paths are indexed by ordered pairs $(i,j)$ with $i\ne j$.  We write $i\to j$ only
to denote the continuous path $t\mapsto\nu_{i\to j,t}$: arm $i$ remains fixed while
only arm $j$ varies.  The ordering matters for query accounting.  A direct comparison
between endpoint instances with optimal arms $i$ and $j$ would vary both oracles, so its
polynomial degree would be controlled by $N_i+N_j$.  At the endpoint $\nu_i$, the count
$N_i$ may be nearly $T$ without incurring regret.  Keeping arm $i$ fixed makes the degree
depend only on $N_j$, which is costly at that endpoint.  Including every ordered pair makes
the construction invariant under relabeling, without assuming that the algorithm itself
is symmetric.

Fix an arbitrary $T$-query algorithm $\Alg$ in the arm-wise model.  For each ordered pair $(i,j)$ with $i\ne j$ and each real $t$, define the oracle path $\nu_{i\to j,t}$ by
\begin{equation}
    \begin{array}{c|c|c}
        \text{arm} & \text{reward distribution} & \text{mean}\\
        \hline
        i & P_{\tinc} & \frac12+\Delta\\
        j & P_t & \frac12+\sigma\sin(2t)\\
        a\notin\{i,j\} & P_0 & \frac12.
    \end{array}
    \label{eq:ordered-pair-oracle-path}
\end{equation}
Every arm uses the explicit completion from \cref{sec:oracle-completion}.  Formula \eqref{eq:ordered-pair-oracle-path} defines the collection of arm oracles for every real $t$.  We use it as an admissible bandit instance only for $t\in\{0\}\cup[\kappa/2,\kappa]$; the extension to all real $t$ is used to obtain a global polynomial bound.

At $t=0$, the path does not depend on $j$.  Write this shared endpoint instance as
\begin{equation}
    \nu_i:=\nu_{i\to j,0}.
    \label{eq:shared-endpoint-instance}
\end{equation}
Arm $i$ is uniquely optimal in $\nu_i$, and every other arm has gap exactly $\Delta$.  Consequently, under $\nu_i$,
\begin{equation}
    R_T
    =
    \Delta\sum_{j\ne i}N_j
    =
    \Delta(T-N_i)
    \qquad\text{pathwise}.
    \label{eq:endpoint-regret-identity}
\end{equation}
For fixed $i$, all $n-1$ paths indexed by $(i,j)$ with $j\ne i$ share this exact endpoint, so their costs $m_{ij}$ add in one regret identity (\cref{sec:summation}).

Now take $t\in[\kappa/2,\kappa]$, which we call the promotion interval.  By \eqref{eq:promoted-mean-lower}, arm $j$ has mean at least $1/2+2\Delta$ there, so it is uniquely optimal.  Its gap over arm $i$ is at least $\Delta$, and its gap over every $a\notin\{i,j\}$ is at least $2\Delta$.  Thus, under $\nu_{i\to j,t}$,
\begin{equation}
    R_T
    \ge
    \Delta(T-N_j)
    \qquad\text{pathwise}.
    \label{eq:promoted-regret-lower-bound}
\end{equation}

Define
\begin{equation}
    \Hard
    :=
    \left\{
        \nu_{i\to j,t}:
        i,j\in[n],\ i\ne j,\
        t\in\{0\}\cup[\kappa/2,\kappa]
    \right\}.
    \label{eq:hard-family-def}
\end{equation}
All means lie in $[0,1]$, all variances are at most $\sigma^2$, and all oracle completions are valid.  Hence
\begin{equation}
    \Hard\subseteq\Pclass_{n,\sigma}.
    \label{eq:hard-family-subset}
\end{equation}
Moreover, for every permutation $\pi$ of $[n]$, relabeling the arms sends $\nu_i$ to $\nu_{\pi(i)}$ and $\nu_{i\to j,t}$ to $\nu_{\pi(i)\to\pi(j),t}$.  Hence $\Hard$ is invariant under every permutation of the arm labels; no arm label is distinguished.

For the fixed algorithm $\Alg$, let
\begin{equation}
    R
    :=
    \sup_{\nu\in\Hard}
    \E_{\nu}[R_T(\Alg)].
    \label{eq:R-hard-family}
\end{equation}
The proof below lower-bounds this $R$.

\subsection{An Arm-Specific Timeout and a Single Completion Event}
\label{sec:truncation}

Running the original algorithm for all $T$ calls would make the probability of an event a trigonometric polynomial in $t$ whose degree is bounded only by twice the largest arm-$j$ count on any branch. That count can be as large as $T$, so the degree, up to $2T$, is not controlled by the regret, which constrains only the expected arm-$j$ count. Truncation turns this smaller expected count of the costly arm $j$ into a deterministic query cap on every branch and supplies one parameter-independent event whose probability can be compared across the path.

First dispose of the regime in which the desired linear lower bound already holds.  If
\begin{equation}
    R\ge\frac{\Delta T}{16},
    \label{eq:linear-branch}
\end{equation}
then
\begin{equation}
    R
    \ge
    \frac{T}{128}\min\{1,\sigma\}.
    \label{eq:linear-branch-final}
\end{equation}
For the remainder of the polynomial argument, assume
\begin{equation}
    R<\frac{\Delta T}{16}
    \label{eq:low-regret-branch}
\end{equation}
and set
\begin{equation}
    \eta:=\frac{2R}{\Delta T}.
    \label{eq:eta-def}
\end{equation}
Then $0\le\eta<1/8$; positivity is established before the logarithm is taken in \cref{sec:per-arm-bound}.  This scalar split handles the linear term in the theorem: since $T\min\{1,\sigma\}=\sigma T_\sigma$, \eqref{eq:linear-branch-final} reads $R\ge\sigma T_\sigma/128$.  In the low-regret regime, the endpoint and the full promotion interval are compared using the single truncated experiment defined below.

Fix an arbitrary ordered pair $i\ne j$ and define
\begin{equation}
    m_{ij}:=\E_{\nu_i}[N_j],
    \qquad
    q_{ij}:=\lfloor8m_{ij}\rfloor.
    \label{eq:mij-qij-def}
\end{equation}
The cutoff $q_{ij}$ is frozen using the number $m_{ij}$ under the fixed endpoint $\nu_i$ before the path parameter $t$ is varied.  The truncated process is only a proof witness, not a policy whose regret is evaluated, so its cutoff may depend on $\Alg$ and $\nu_i$.  Recomputing the cutoff as a function of $t$ would create different experiments and would invalidate the single-polynomial argument.  The floor gives
\begin{equation}
    q_{ij}\le8m_{ij},
    \qquad
    q_{ij}+1>8m_{ij}.
    \label{eq:qij-floor-properties}
\end{equation}
From \eqref{eq:endpoint-regret-identity} and \eqref{eq:R-hard-family},
\begin{equation}
    \Delta m_{ij}
    \le
    \E_{\nu_i}[R_T]
    \le R.
    \label{eq:mij-regret-upper}
\end{equation}
Consequently, using the low-regret assumption \eqref{eq:low-regret-branch} in the last step,
\begin{equation}
    q_{ij}
    \le8m_{ij}
    \le\frac{8R}{\Delta}
    <\frac{T}{2}.
    \label{eq:qij-less-half-T}
\end{equation}

Construct an auxiliary truncated experiment $\Trunc_{ij}$ by simulating $\Alg$ with the arm oracles on the path \eqref{eq:ordered-pair-oracle-path}.  Maintain a counter for queries charged to arm $j$.  If the simulation is about to issue query $q_{ij}+1$ to that arm, halt before the query and record ``timeout.''  If the simulation issues all $T$ queries without a timeout, let it carry out any non-query operations that the code applies after the last call, such as a final measurement, and record ``complete'' at the resulting terminal leaf.  This rule is fixed before $t$ is varied.  It uses the same stopping condition and the same terminal event at every real $t$.

At $\nu_i$, querying arm $j$ more than eight times its expected count is rare, so completion is likely.  After $j$ is promoted, the inequality $q_{ij}<T/2$ means that completion certifies that more than half the horizon was spent away from the optimal arm.  Completion then implies regret larger than $\Delta T/2$ and must be unlikely when worst-case regret is small.

Define
\begin{equation}
    F_{ij}(t)
    :=
    \Prb_{\nu_{i\to j,t}}
    \{\Trunc_{ij}\text{ records complete}\}.
    \label{eq:Fij-def}
\end{equation}
Both bounds below reason about the untruncated run, through $m_{ij}=\E_{\nu_i}[N_j]$ at the endpoint and through the pathwise inequality \eqref{eq:promoted-regret-lower-bound} on the interval, so we first record the identity that connects the truncated experiment to the original process.

\begin{lemma}[Fixed completion-transcript representation]
\label{lem:fixed-completion-transcripts}
Fix $i\ne j$ and freeze $q_{ij}$.  Unfold the code of the original algorithm through its $T$ primitive calls and any non-query operations that follow the last call, recording every finite-outcome measurement result and every internal finite-outcome classical random choice.  Let
\begin{equation}
    \mathscr H
    :=
    \{\text{full transcripts permitted by the algorithm's code}\}.
\end{equation}
By \cref{def:arm-wise-model}, this is a finite set determined by the code of $\Alg$ alone, before $t$ is varied.  For any transcript or prefix $h$, let $n_j(h)$ be the deterministic number of arm-$j$ primitive calls recorded so far by $h$; for a full transcript this is its total arm-$j$ count.  Define the subset
\begin{equation}
    \mathscr H_{ij}^{\mathrm{comp}}
    :=
    \{h\in\mathscr H:n_j(h)\le q_{ij}\},
    \label{eq:fixed-completion-transcript-set}
\end{equation}
which depends on the ordered pair only through the label $j$ and the cutoff $q_{ij}$; arm $i$ enters only through the already fixed value of $q_{ij}$.  If
\begin{equation}
    p_{ij,h}(t)
    :=
    \Prb_{\nu_{i\to j,t}}
    \{\text{the full transcript equals }h\},
    \label{eq:transcript-weight-def}
\end{equation}
then, for every real $t$,
\begin{equation}
    F_{ij}(t)
    =
    \sum_{h\in\mathscr H_{ij}^{\mathrm{comp}}}p_{ij,h}(t)
    =
    \Prb_{\nu_{i\to j,t}}\{N_j\le q_{ij}\}.
    \label{eq:fixed-completion-transcript-sum}
\end{equation}
Both the transcript universe and the summation set are independent of $t$.
\end{lemma}

\begin{proof}
The truncated experiment is the original algorithm run with an additional classical counter.  Both experiments start from the same state and, until the counter halts the run, apply the same gate, query, or instrument at every prefix; the counter reads only the recorded transcript and acts on no register.  The probability of reaching a prefix depends only on the operations applied up to that prefix, so the two experiments assign the same probability to every prefix at which the counter has not halted.

Take a full transcript $h$ with $n_j(h)\le q_{ij}$.  No prefix of $h$ triggers the counter, so the truncated experiment executes all of $h$, including the non-query operations after the last call, and records complete at the terminal leaf $h$ with probability $p_{ij,h}(t)$.  Conversely, if $n_j(h)\ge q_{ij}+1$, there is a unique earliest prefix at which the next operation would be the $(q_{ij}+1)$st arm-$j$ call.  The truncated experiment halts immediately before that call and records timeout, so $h$ cannot contribute to completion.  Thus the complete leaves of $\Trunc_{ij}$ are exactly the full transcripts in \eqref{eq:fixed-completion-transcript-set}, each with its original probability.  Summing over them gives the first equality in \eqref{eq:fixed-completion-transcript-sum}, and the second equality holds because $N_j\le q_{ij}$ is the event that the full transcript lies in $\mathscr H_{ij}^{\mathrm{comp}}$.

The set $\mathscr H$ is determined by the code rather than by which transcripts have positive probability at a particular $t$.  A transcript reachable at one parameter value but impossible at another remains in $\mathscr H$ and has probability zero at the latter value.  In the branch-operator construction of \cref{sec:polynomial-representation}, such a transcript is represented by the zero operator (\cref{lem:branch-semantics}).
\end{proof}

We abbreviate the conclusion as
\begin{equation}
    F_{ij}(t)
    =
    \Prb_{\nu_{i\to j,t}}\{N_j\le q_{ij}\}
    \qquad(t\in\R),
    \label{eq:Fij-count-event}
\end{equation}
which is the only probabilistic quantity used in the analytic argument.

At $t=0$, the bandit instance is $\nu_i$.  Reading \eqref{eq:Fij-count-event} there and using that $N_j$ is integer valued, Markov's inequality and \eqref{eq:qij-floor-properties} imply
\begin{align}
    1-F_{ij}(0)
    &=
    \Prb_{\nu_i}\{N_j\ge q_{ij}+1\}
    \le
    \frac{m_{ij}}{q_{ij}+1}
    <
    \frac18.
    \label{eq:Fij-zero-large-proof}
\end{align}
The last step uses $q_{ij}+1>8m_{ij}$. No division by $m_{ij}$ occurs, so the bound also covers $m_{ij}=0$. Therefore
\begin{equation}
    F_{ij}(0)>\frac78.
    \label{eq:Fij-zero-large}
\end{equation}

For $t\in[\kappa/2,\kappa]$, completion implies $N_j\le q_{ij}<T/2$.  On that event, \eqref{eq:promoted-regret-lower-bound} gives $R_T>\Delta T/2$.  Another application of Markov's inequality yields
\begin{align}
    F_{ij}(t)
    &\le
    \Prb_{\nu_{i\to j,t}}
    \left\{R_T>\frac{\Delta T}{2}\right\}
    \le
    \frac{2\E_{\nu_{i\to j,t}}[R_T]}{\Delta T}
    \le
    \eta
    \label{eq:Fij-interval-small}
\end{align}
uniformly throughout the interval.  The last inequality is where the continuum is used: $\nu_{i\to j,t}\in\Hard$ for every $t\in[\kappa/2,\kappa]$ by \eqref{eq:hard-family-def}, so \eqref{eq:R-hard-family} bounds $\E_{\nu_{i\to j,t}}[R_T]$ by $R$ at every point of the interval, and $\eta=2R/(\Delta T)$.  A minimax lower bound may be proved on any subclass of the admissible instances, finite or infinite, and it is this pointwise guarantee across the whole interval that later supplies the uniform analytic constraint.  Combining \eqref{eq:Fij-zero-large} and \eqref{eq:Fij-interval-small},
\begin{equation}
    F_{ij}(0)>\frac78,
    \qquad
    F_{ij}(t)\le\eta
    \quad(t\in[\kappa/2,\kappa]).
    \label{eq:Fij-separation}
\end{equation}

\subsection{Adaptive Quantum Procedures and Trigonometric Polynomials}
\label{sec:polynomial-representation}

This subsection proves that the completion probability $F_{ij}$ of \cref{sec:truncation} is a bounded trigonometric polynomial whose degree is controlled by the arm-$j$ cutoff.  The argument has three steps.  \Cref{sec:branch-operators} represents each transcript prefix of a general adaptive procedure by a subnormalized branch operator and proves that its trace is the physical probability of reaching that prefix.  \Cref{sec:query-polynomial} shows that, when the parameter enters only through queries of degree one, the probability of every fixed terminal event is a trigonometric polynomial whose degree is at most twice the number of varying queries.  \Cref{sec:completion-polynomial} applies this result to $\Trunc_{ij}$.

\subsubsection{Branch operators and execution probabilities}
\label{sec:branch-operators}

We use the standard term \emph{instrument} for the collection of completely positive maps associated with the outcomes of a quantum measurement.  The instrument is complete when the sum of those maps is trace preserving.

Consider a quantum procedure whose unfolded classical control tree is finite.  A node $h$ of this tree is a complete controller record: it contains every recorded measurement outcome, every internal random choice, and any classical controller state that the code uses to select later operations, so it may be finer than the estimate reported at the end of a stage.  The next operation at $h$ is therefore a fixed function of $h$.  Classical memory that the code does not record in this way is held in a register of the quantum state and acted on by fixed instruments.  Building the tree on complete records matters: given only a coarser record, the law of an unrecorded random seed, and hence of the next operation, could depend on $t$.

The procedure starts at the root $\varnothing$ in a normalized density operator $\rho_0$.  At a non-query node it applies a complete finite-outcome instrument $\{\Phi_{h,a}\}_a$.  The recorded outcome $a$ is classical feedback and labels the child $ha$, while any Kraus index $\gamma$ that is not recorded is summed inside the outcome map:
\begin{equation}
    \Phi_{h,a}(X)=\sum_{\gamma}M_{h,a,\gamma}XM_{h,a,\gamma}^\dagger,
    \qquad
    \sum_a\Phi_{h,a}\ \text{trace preserving}.
    \label{eq:recorded-outcome-map}
\end{equation}
A fixed channel is the case of a single outcome.  At a query node the procedure applies the selected primitive oracle call, a unitary $Q_{h,t}$, and $h^+$ denotes the unique successor.  On the full syntactic tree, including nodes that have probability zero at some values of $t$, define the subnormalized branch operators recursively by
\begin{equation}
    \tilde\rho_\varnothing(t)=\rho_0,
    \qquad
    \tilde\rho_{ha}(t)=\Phi_{h,a}\bigl(\tilde\rho_h(t)\bigr),
    \qquad
    \tilde\rho_{h^+}(t)=Q_{h,t}\tilde\rho_h(t)Q_{h,t}^\dagger.
    \label{eq:branch-recursion}
\end{equation}
This is an algebraic definition, and no branch operator is divided by a probability.  Completely positive maps and unitary conjugation preserve positivity, so every $\tilde\rho_h(t)$ is positive semidefinite.

\begin{lemma}[Branch operators give execution probabilities]
\label{lem:branch-semantics}
Fix a real $t$ and execute the procedure with the queries $Q_{h,t}$.  For every node $h$, let $p_h(t)$ be the probability that the execution reaches $h$, and, when $p_h(t)>0$, let $\rho^{\mathrm{cond}}_h(t)$ be the normalized state of all registers conditional on reaching $h$.  Then
\begin{equation}
    p_h(t)=\tr\tilde\rho_h(t),
    \qquad
    \rho^{\mathrm{cond}}_h(t)=\frac{\tilde\rho_h(t)}{p_h(t)}
    \quad\text{whenever }p_h(t)>0.
    \label{eq:branch-semantics}
\end{equation}
Consequently, the probability that the execution ends in a fixed set $\mathscr L_E$ of leaves is $\sum_{h\in\mathscr L_E}\tr\tilde\rho_h(t)$.
\end{lemma}

\begin{proof}
We prove the two identities together by induction from the root, because the Born rule at a node needs the conditional state there.  The execution starts at the root with probability one, in the state $\rho_0=\tilde\rho_\varnothing(t)$.  Suppose both identities hold at a node $h$ with $p_h(t)>0$.  If $h$ is an instrument node, the Born rule gives outcome $a$ with conditional probability $\tr\Phi_{h,a}(\rho^{\mathrm{cond}}_h(t))$, so the chain rule and linearity give
\begin{equation}
    p_{ha}(t)
    =
    p_h(t)\tr\Phi_{h,a}\!\left(\frac{\tilde\rho_h(t)}{p_h(t)}\right)
    =
    \tr\Phi_{h,a}\bigl(\tilde\rho_h(t)\bigr)
    =
    \tr\tilde\rho_{ha}(t).
    \label{eq:born-chain-rule}
\end{equation}
When $p_{ha}(t)>0$, the post-measurement state is $\Phi_{h,a}(\rho^{\mathrm{cond}}_h(t))/\tr\Phi_{h,a}(\rho^{\mathrm{cond}}_h(t))=\tilde\rho_{ha}(t)/p_{ha}(t)$.  If $h$ is a query node, its successor is reached whenever $h$ is, the state becomes $Q_{h,t}\rho^{\mathrm{cond}}_h(t)Q_{h,t}^\dagger=\tilde\rho_{h^+}(t)/p_h(t)$, and unitarity gives $p_{h^+}(t)=p_h(t)=\tr\tilde\rho_{h^+}(t)$.

Now suppose $p_h(t)=0$.  Every successor of $h$ is then reached with probability zero.  By the induction hypothesis, $\tr\tilde\rho_h(t)=p_h(t)=0$; a positive semidefinite operator with trace zero is the zero operator, and by linearity every successor branch operator is zero as well.  Both sides of the probability identity vanish, and no conditional state is defined on this null event.  Finally, every execution ends at exactly one leaf, so the probability of ending in $\mathscr L_E$ is the sum of the leaf probabilities.
\end{proof}

The same recursion conserves total mass.  At an instrument node, completeness gives
\begin{equation}
    \sum_a\tr\Phi_{h,a}(X)=\tr X,
    \label{eq:instrument-trace-conservation}
\end{equation}
and a query preserves the trace because $Q_{h,t}$ is unitary.  Structural induction on the finite tree, using \eqref{eq:instrument-trace-conservation} at instrument nodes, therefore gives, for every node $h$,
\begin{equation}
    \tr\tilde\rho_h(t)
    =
    \sum_{h'\text{ a leaf below }h}\tr\tilde\rho_{h'}(t).
    \label{eq:subtree-trace-identity}
\end{equation}
Completeness of every instrument is essential here: an unfolding that retained only the outcomes reachable at one particular parameter value would omit leaves, and \eqref{eq:subtree-trace-identity} would fail.  At the root, \eqref{eq:subtree-trace-identity} shows that the traces of all terminal branch operators sum to $\tr\rho_0=1$, although an individual terminal branch operator generally has trace less than one.  Together with positivity, this is the algebraic counterpart of \cref{lem:branch-semantics}: the terminal traces form a probability distribution on the leaves.

The fixed objects in \eqref{eq:branch-recursion} are the maps attached to each node, not their outcome probabilities.  At a node $h$ the instrument $\{\Phi_{h,a}\}_a$ is the same for every $t$, while its outcome probabilities $\tr\Phi_{h,a}(\tilde\rho_h(t))/p_h(t)$, for $p_h(t)>0$, may vary with $t$ because the incoming state does.  This is the case, for example, when the next arm is chosen by measuring retained quantum registers.  A fresh classical draw that selects the next operation $a$ from a distribution $\pi_h$ fixed by the code at $h$ is the special case $\Phi_{h,a}(X)=\pi_h(a)X$, or $\pi_h(a)\Psi_{h,a}(X)$ when the draw is combined with a fixed channel $\Psi_{h,a}$; a deterministic choice is the point mass.  In the first case, \eqref{eq:branch-recursion} and \cref{lem:branch-semantics} give
\begin{equation}
    \tilde\rho_{ha}(t)=\pi_h(a)\tilde\rho_h(t),
    \qquad
    \tr\tilde\rho_{ha}(t)=p_h(t)\pi_h(a).
    \label{eq:policy-special-case}
\end{equation}
A query that follows the selected operation preserves this weight.  The selection factor is thus already part of the instrument and enters each branch operator once; its effect on the coefficient operators is recorded in \cref{app:coefficient-recursion}.

Unmeasured quantum workspace retained between stages is part of $\tilde\rho_h(t)$.  If a new stage instead discards its registers and starts in a fixed normalized state $\tau_h$, the single-outcome map $X\mapsto(\tr X)\,\tau_h$ sends $\tilde\rho_h(t)$ to $(\tr\tilde\rho_h(t))\,\tau_h=p_h(t)\,\tau_h$: the new stage's state is normalized, and the probability of reaching $h$ enters as a scalar factor.  Such a reset is one of the channels the model permits, not an assumption on the algorithm.

\subsubsection{The adaptive query polynomial}
\label{sec:query-polynomial}

The proof of \cref{lem:branch-semantics} multiplies conditional probabilities along a path, and on positive-probability prefixes these products are exactly the joint probabilities.  The individual conditional factors, however, may be rational functions of $e^{\iu t}$ and are undefined on null prefixes, so they do not display the Fourier degree of the joint probability.  The recursion \eqref{eq:branch-recursion} tracks the joint probabilities linearly and without division, and the next lemma reads their degree off it.  The lemma is the adaptive trigonometric analogue of the standard query-polynomial representation, with the oracle parameterized continuously rather than by a Boolean string.  As in the Boolean case, the degree bound comes from the algebraic form of each query rather than from unitarity alone, so hypothesis (v) states the degree-one expansion explicitly.

\begin{lemma}[Adaptive query polynomial]
\label{lem:adaptive-polynomial}
Let a quantum procedure depend on a real parameter $t$ only through its variable queries, such as calls to $O_t$, $O_t^\dagger$, or controlled versions of these unitaries.  Assume:
\begin{enumerate}[label=(\roman*)]
    \item the unfolded classical control tree is finite, and at every instrument or randomization node its children include all outcomes of a complete finite-outcome instrument;
    \item the initial state is a fixed density operator independent of $t$, in particular of trace one;
    \item every branch uses at most $q$ variable queries;
    \item all other channels, instrument maps, randomization probabilities, and control rules are independent of $t$;
    \item the variable query selected at a node $h$ is unitary for every real $t$ and has a fixed degree-one expansion
    \[
        Q_{h,t}=\sum_{r=-1}^{1}e^{\iu rt}L_{h,r},
    \]
    whose coefficient matrices $L_{h,-1},L_{h,0},L_{h,+1}$ do not depend on $t$.
\end{enumerate}
Then the probability of any fixed, parameter-independent subset of terminal leaves is a real trigonometric polynomial in $t$ of degree at most $2q$, and it lies in $[0,1]$ for every real $t$.
\end{lemma}

\begin{proof}
Set $z=e^{\iu t}$, so that $z$ ranges over the unit circle and $\bar z=z^{-1}$ throughout; every Laurent expression below is an identity in real $t$, not in a free complex variable.  The degree of a matrix whose entries are Laurent polynomials in $z$ is the largest $\abs{k}$ for which some entry has a nonzero coefficient of $z^k$.  We follow the recursion \eqref{eq:branch-recursion} from the root.

By hypothesis (ii), the root branch operator $\tilde\rho_\varnothing(t)=\rho_0$ does not depend on $t$, so it has degree zero.

At a node whose operation does not depend on $t$, the code at $h$ fixes the map applied there, by hypothesis (iv): an outcome map $\Phi_{h,a}$ of \eqref{eq:recorded-outcome-map}, or conjugation by a fixed unitary for a call to an oracle that does not vary with $t$.  Each entry of the child's branch operator is therefore a fixed linear combination of entries of $\tilde\rho_h(t)$, and the degree does not increase.  This covers measurements, classical random choices, fixed channels such as stage resets, and fixed-oracle calls.  Since the map is selected by the complete record $h$, the statement holds branch by branch under arbitrary classical adaptation: $t$ changes how likely $h$ is, not which map is applied there.

At a variable-query node, hypothesis (v) gives, with the node index suppressed,
\begin{equation}
    Q_t=\sum_{r=-1}^{1}z^rL_r,
    \label{eq:Qt-coefficient-expansion}
\end{equation}
and therefore, since $\bar z=z^{-1}$,
\begin{equation}
    Q_t X Q_t^\dagger
    =
    \sum_{\ell=-2}^{2}z^\ell\mathcal Q_\ell(X),
    \qquad
    \mathcal Q_\ell(X)
    :=
    \sum_{\substack{r,s\in\{-1,0,+1\}\\r-s=\ell}}
    L_r X L_s^\dagger.
    \label{eq:query-superoperator-expansion}
\end{equation}
The maps $\mathcal Q_\ell$ are independent of $t$.  Applying \eqref{eq:query-superoperator-expansion} to $X=\tilde\rho_h(t)$ shifts every exponent by some $\ell\in\{-2,\ldots,2\}$, so one variable query raises the degree by at most two; \cref{app:coefficient-recursion} writes out the resulting coefficient convolution.

By induction along each root-to-leaf path, a node reached after $r$ variable queries has a branch operator of degree at most $2r$, and all retained work registers are part of this operator.  Since $r\le q$ on every branch by hypothesis (iii), the Fourier coefficients of every terminal branch may be padded by zeros over the common exponent window $\{-2q,\ldots,2q\}$.  This padding concerns only the exponent index; branch operators of different dimensions are never added, because only the scalars $\tr\tilde\rho_h(t)$ are summed.  If $E$ is a terminal event represented by a fixed set of leaves $\mathscr L_E$, then \cref{lem:branch-semantics} gives
\begin{equation}
    \Prb_t(E)
    =
    \sum_{h\in\mathscr L_E}\tr\tilde\rho_h(t).
    \label{eq:event-probability-branch-sum}
\end{equation}
The trace and the finite sum preserve the degree bound.  Hence
\begin{equation}
    \Prb_t(E)
    =
    \sum_{k=-2q}^{2q}a_ke^{\iu kt}.
    \label{eq:event-Laurent-form}
\end{equation}
The expression \eqref{eq:event-Laurent-form} takes real values at every real $t$, because every branch operator is positive semidefinite and hence has real trace.  To convert this into the coefficient statement, conjugate the identity $\Prb_t(E)=\sum_ka_ke^{\iu kt}$: this gives $\sum_k\overline{a_{-k}}e^{\iu kt}=\sum_ka_ke^{\iu kt}$ for every real $t$.  The functions $\{e^{\iu kt}\}_{\abs{k}\le2q}$ are linearly independent on $\R$, so
\begin{equation}
    a_{-k}=\overline{a_k}
    \qquad(\abs{k}\le2q),
    \label{eq:conjugate-symmetry}
\end{equation}
which is exactly the condition under which \eqref{eq:event-Laurent-form} is a real trigonometric polynomial of degree at most $2q$ in the sense used by \cref{lem:interval-suppression}.  \Cref{app:coefficient-recursion} rederives \eqref{eq:conjugate-symmetry} structurally, as a Hermiticity invariant carried by the coefficient operators defined there.

It remains to verify the global probability bound. Every variable query is unitary for every real $t$ by hypothesis (v), and the other operations do not depend on $t$, so the same procedure is a physical experiment at every real $t$. At every real $t$, \cref{lem:branch-semantics} identifies \eqref{eq:event-probability-branch-sum} with the probability of $E$; alternatively, its terms are nonnegative because every branch operator is positive semidefinite, and over all leaves they sum to one by \eqref{eq:subtree-trace-identity}. Consequently,
\begin{equation}
    0\le\Prb_t(E)\le1
    \qquad
    \text{for every real }t.
    \label{eq:event-global-bound}
\end{equation}
\end{proof}

An adaptive mean-estimation subroutine inside the arm-wise model requires no additional hypothesis for \cref{lem:adaptive-polynomial}. At a fixed complete record, the program fixes the selected arm, the accuracy and confidence values, the register sizes, the power schedule and feedback phases of phase estimation, the next measurement, the number of repetitions, and any stopping decision. These choices may differ between records, but each is a parameter-independent operation at its node, so they decide which fixed operations each branch contains and leave the per-call degree increase unchanged. The outcomes of intermediate measurements in an iterative implementation are children in the fixed tree, and median boosting only groups terminal leaves. Because a controlled power is expanded into individual calls, a timeout may fall in the middle of an estimation stage. Value processing is fixed because the reward values $v_\pm$ do not vary along the path (\cref{sec:qme-interface}), and \cref{app:ko-implementation} carries out the expansion for the Kothari--O'Donnell estimator.

\subsubsection{The completion polynomial}
\label{sec:completion-polynomial}

We now apply \cref{lem:adaptive-polynomial} to the truncated experiment $\Trunc_{ij}$ of \cref{sec:truncation} and its fixed terminal event ``complete.'' The algorithm $\Alg$, the ordered pair $(i,j)$, and the cutoff $q_{ij}$ are fixed before $t$ varies, so the control tree, its completion leaves, and every non-query operation are fixed as well. The five hypotheses hold as follows.
\begin{enumerate}[label=(\roman*)]
    \item Every procedure in the arm-wise model has a finite tree of complete instruments. Truncation halts before a query node, on a decision that depends only on the transcript prefix, so it prunes whole subtrees and never removes part of an instrument's outcome set.
    \item The initial state is the fixed initial state of $\Alg$.
    \item Every branch uses at most $q_{ij}$ calls to the arm-$j$ oracle or its allowed variants, a cap enforced by the truncation rule rather than assumed of $\Alg$; thus $q=q_{ij}$.
    \item Only the arm-$j$ oracle varies with $t$. Calls to the other arms are $t$-independent unitaries and count among the fixed operations.
    \item $O_t$, $O_t^\dagger$, and their controlled versions are unitary for every real $t$ and have the expansion \eqref{eq:generic-query-Laurent}, in which a controlled identity block is the exponent-zero term. Tensoring with the identity on the other registers present at the node keeps the coefficients independent of $t$.
\end{enumerate}
\Cref{lem:adaptive-polynomial} therefore gives fixed coefficients $a_{ij,k}\in\mathbb C$, independent of $t$, such that
\begin{equation}
    F_{ij}(t)
    =
    \sum_{k=-2q_{ij}}^{2q_{ij}}a_{ij,k}e^{\iu kt}
    \qquad(t\in\R),
    \label{eq:Fij-one-coefficient-vector}
\end{equation}
and
\begin{equation}
    \polydeg(F_{ij})\le2q_{ij},
    \qquad
    0\le F_{ij}(t)\le1
    \quad\text{for every real }t.
    \label{eq:Fij-degree-global}
\end{equation}

The algorithm $\Alg$ fixed in \cref{sec:hard-family} is suppressed from this notation.  Written out, for every algorithm $\Alg$ in the model there is a coefficient vector $(a^{\Alg}_{ij,k})_k$ with $F^{\Alg}_{ij}(t)=\sum_ka^{\Alg}_{ij,k}e^{\iu kt}$ for every real $t$.  The vector is determined recursively by the fixed program, including its initial state and instruments, together with the oracle path, the frozen cutoff, and the completion event.  Different algorithms generally have different vectors, and none needs to be evaluated numerically.  Because the vector is fixed before $t$ is evaluated, the same formula \eqref{eq:Fij-one-coefficient-vector} describes $F_{ij}$ at the endpoint $t=0$ and throughout the promotion interval.  The low-regret case \eqref{eq:low-regret-branch} is not a premise of this representation.  It enters elsewhere: it bounds $q_{ij}$ in \eqref{eq:qij-less-half-T}, which yields the interval half of \eqref{eq:Fij-separation} for the same function, and it keeps $\eta$ below $1/8$ for the analytic step.

Together, \eqref{eq:Fij-separation} and \eqref{eq:Fij-degree-global} are the inputs to the analytic lemma of \cref{sec:propagation}.  For each ordered pair, $F_{ij}$ is a real trigonometric polynomial of degree at most $2q_{ij}$ that is bounded by one on the whole real line, exceeds $7/8$ at $t=0$, and is at most $\eta$ throughout $[\kappa/2,\kappa]$, which is the interval $[w/2,w]$ with right endpoint $w=\kappa$.

\subsection{Propagation of Smallness for Trigonometric Polynomials}
\label{sec:propagation}

By propagation of smallness we mean a quantitative estimate showing that, for a globally bounded low-degree trigonometric polynomial, uniform smallness on $[w/2,w]$ restricts its value at the nearby point $t=0$.  We use the estimate in the converse form required by the lower bound: if the polynomial remains of constant order at the origin, then being uniformly small on the interval requires sufficiently large degree.  A related argument for high-confidence phase estimation controls a trigonometric polynomial outside a short interval~\citep{MandeDeWolf2026}.  The arm-specific timeout of \cref{sec:truncation} supplies the degree budget through the expected query cost at an endpoint instance.

Two isolated angles would force the resolution cost but not the confidence amplification, which is why the hypothesis is uniform smallness on an interval.  For example,
\begin{equation}
    f(t)=\cos^2\left(\frac{Dt}{2}\right)
    \label{eq:two-point-obstruction}
\end{equation}
is globally bounded in $[0,1]$, satisfies $f(0)=1$, and vanishes at $t=\pi/D$.  Thus a degree-$D$ polynomial can perfectly separate two points at distance $\Theta(1/D)$, independently of how small a target error $\zeta$ is.  Requiring smallness at every point of an interval rules out such a narrow notch and forces the additional $\log(1/\zeta)$ factor.

The proof has three analytic steps, all of them classical.  Bernstein's inequality bounds all derivatives of the trigonometric polynomial.  A Taylor polynomial of degree $O(Dw)$ then approximates it on the local $w$-scale.  Finally, Chebyshev extrapolation controls how much that algebraic polynomial can grow from $[w/2,w]$ back to the origin; both Bernstein's inequality and the extrapolation bound are textbook approximation theory~\citep{DeVoreLorentz1993}, and we reprove the extrapolation step only to pin down its constant.  A constant value at the origin then forces
\[
    1\lesssim \zeta\exp(O(Dw)),
\]
and hence $Dw=\Omega(\log(1/\zeta))$.  The calculation below supplies explicit constants and controls the Taylor error.

Bernstein's inequality for a degree-$D$ trigonometric polynomial $f$ states~\citep{DeVoreLorentz1993,QueffelecZarouf2019}
\begin{equation}
    \norm{f'}_\infty
    \le
    D\norm{f}_\infty.
    \label{eq:Bernstein-first}
\end{equation}
Iterating \eqref{eq:Bernstein-first}, noting that each derivative remains a trigonometric polynomial of degree at most $D$, gives
\begin{equation}
    \norm{f^{(r)}}_\infty
    \le
    D^r\norm{f}_\infty
    \qquad
    \text{for every integer }r\ge0.
    \label{eq:Bernstein-higher}
\end{equation}
We first prove the Chebyshev extrapolation property used below.

\begin{lemma}[Chebyshev extrapolation]
\label{lem:Chebyshev-extrapolation}
Let $m\ge1$, let $p$ be a real algebraic polynomial of degree at most $m$, and let
\begin{equation}
    M:=\sup_{x\in[-1,1]}\abs{p(x)}.
\end{equation}
Then for every real $y$ with $\abs{y}\ge1$,
\begin{equation}
    \abs{p(y)}
    \le
    M\abs{T_m(y)},
    \label{eq:Chebyshev-extrapolation}
\end{equation}
where $T_m$ is the degree-$m$ Chebyshev polynomial of the first kind.
\end{lemma}

\begin{proof}
If $M=0$, then $p$ vanishes on an interval, so it is identically zero and the claim is trivial. Otherwise replace $p$ by $p/M$, so that $\sup_{x\in[-1,1]}\abs{p(x)}=1$. For $\abs{y}=1$ the claim holds because $\abs{T_m(\pm1)}=1$.

Now let $y>1$ and suppose the claim fails there. Replacing $p$ by $-p$ if necessary, $p(y)>T_m(y)>0$. Set $c:=p(y)/T_m(y)>1$ and compare $p$ with $cT_m$ through $s:=p-cT_m$. The idea is that $cT_m$ swings between $\pm c$ on $[-1,1]$, further than $p$ can, so $s$ has signs opposite to those of $T_m$ at its extrema. Indeed, at the $m+1$ Chebyshev extrema $x_k:=\cos(k\pi/m)$, $k=0,\ldots,m$, we have $T_m(x_k)=(-1)^k$, so
\[
    s(x_k)=p(x_k)-c(-1)^k\;
    \begin{cases}
        \le 1-c<0, & k\text{ even},\\
        \ge c-1>0, & k\text{ odd}.
    \end{cases}
\]
Hence $s$ has a zero between each pair of consecutive extrema, which gives $m$ distinct zeros in $(-1,1)$, and $s(y)=0$ gives one more. A polynomial of degree at most $m$ with $m+1$ distinct real zeros vanishes identically, so $p=cT_m$. This is impossible, because $\sup_{[-1,1]}\abs{cT_m}=c>1$. Therefore \eqref{eq:Chebyshev-extrapolation} holds for $y>1$.

For $y<-1$, apply this case to $x\mapsto p(-x)$, whose supremum over $[-1,1]$ is again $1$ after normalization, at the point $-y>1$, and use $\abs{T_m(-y)}=\abs{T_m(y)}$.
\end{proof}

The following lemma states the converse form of propagation of smallness used in the bandit argument.

\begin{lemma}[Quantitative propagation of smallness]
\label{lem:interval-suppression}
There exists a universal constant $c_0>0$ such that the following holds.  Let
\begin{equation}
    f(t)
    =
    \sum_{k=-D}^{D}a_ke^{\iu kt}
    \label{eq:generic-trig-poly}
\end{equation}
be a real trigonometric polynomial satisfying
\begin{equation}
    \abs{f(t)}\le1
    \qquad
    \text{for every real }t.
    \label{eq:f-global-bound}
\end{equation}
Suppose that for some interval scale $w>0$ and smallness level $\zeta\in[0,1/8]$,
\begin{equation}
    f(0)\ge\frac34,
    \label{eq:f-origin-large}
\end{equation}
and
\begin{equation}
    \abs{f(t)}\le\zeta
    \qquad
    \text{for every }t\in[w/2,w].
    \label{eq:f-interval-small}
\end{equation}
Then $\zeta>0$ and
\begin{equation}
    Dw
    \ge
    c_0\log\frac1\zeta.
    \label{eq:interval-suppression-conclusion}
\end{equation}
\end{lemma}

\begin{proof}
If $\zeta=0$, then $f$ vanishes on the nonempty interval $[w/2,w]$. A trigonometric polynomial is real analytic, so $f$ would vanish identically, contradicting \eqref{eq:f-origin-large}. Hence $\zeta>0$.

Next we obtain a constant lower bound on $Dw$. By \eqref{eq:f-origin-large} and \eqref{eq:f-interval-small} with $\zeta\le1/8$, the values of $f$ at $0$ and at $w/2$ differ by at least $\frac34-\frac18=\frac58$. The mean-value theorem, Bernstein's inequality \eqref{eq:Bernstein-first}, and \eqref{eq:f-global-bound} then give
\begin{equation}
    \frac58
    \le\abs{f(0)-f(w/2)}
    \le\frac w2\,\norm{f'}_\infty
    \le\frac{Dw}{2},
    \qquad\text{so}\qquad
    Dw\ge\frac54.
    \label{eq:dw-constant-lower}
\end{equation}
This preliminary bound will later absorb additive constants.

We now approximate $f(wx)$ by a Taylor polynomial. Write $u:=Dw$, choose $m:=\lceil64u\rceil$, and define
\begin{equation}
    p_m(x)
    :=
    \sum_{r=0}^{m}
    \frac{f^{(r)}(0)}{r!}(wx)^r,
    \qquad x\in[0,1].
    \label{eq:pm-def}
\end{equation}
The factor $64$ makes the Taylor error below at most $(e/64)^{m+1}$; because $6e<64$, this error stays below $1/4$ even after multiplication by the growth factor $6^m$ that the extrapolation step introduces. Taylor's theorem with remainder, the higher-derivative bound \eqref{eq:Bernstein-higher} with \eqref{eq:f-global-bound}, and $(m+1)!\ge((m+1)/e)^{m+1}$ give, for every $x\in[0,1]$,
\begin{equation}
    \abs{f(wx)-p_m(x)}
    \le
    \frac{w^{m+1}}{(m+1)!}\norm{f^{(m+1)}}_\infty
    \le
    \frac{u^{m+1}}{(m+1)!}
    \le
    \left(\frac{eu}{m+1}\right)^{m+1}
    \le
    \left(\frac{e}{64}\right)^{m+1}
    =:\tau,
    \label{eq:tau-bound}
\end{equation}
where the last step uses $m\ge64u$. For $x\in[1/2,1]$ the point $wx$ lies in $[w/2,w]$, so \eqref{eq:f-interval-small} and \eqref{eq:tau-bound} give $\abs{p_m(x)}\le\zeta+\tau$.

We next extrapolate from $[1/2,1]$ to $x=0$. The polynomial $p_m$ is small on $[1/2,1]$ but must equal $f(0)\ge3/4$ at $x=0$, and Chebyshev extrapolation limits how fast a polynomial of degree $m$ can grow away from an interval on which it is small. The affine map $y=4x-3$ sends $[1/2,1]$ onto $[-1,1]$ and $x=0$ to $y=-3$. The polynomial $r_m(y):=p_m((y+3)/4)$ has degree at most $m$ and satisfies $\sup_{y\in[-1,1]}\abs{r_m(y)}\le\zeta+\tau$. Every positive-power term of \eqref{eq:pm-def} vanishes at $x=0$, so $p_m(0)=f(0)$, and \cref{lem:Chebyshev-extrapolation} at $y=-3$ gives
\begin{equation}
    \abs{f(0)}
    =\abs{r_m(-3)}
    \le T_m(3)(\zeta+\tau)
    \le 6^m(\zeta+\tau).
    \label{eq:pm-zero-sixm}
\end{equation}
Here $\abs{T_m(-3)}=T_m(3)$, and the explicit formula $T_m(x)=\frac12\bigl((x+\sqrt{x^2-1})^m+(x-\sqrt{x^2-1})^m\bigr)$ for $x\ge1$ gives $T_m(3)\le(3+\sqrt8)^m\le6^m$, because $0<3-\sqrt8<1$ and $3+\sqrt8<6$.

Finally, we control the Taylor error and solve for $Dw$. Since $6e<64$,
\[
    6^m\tau=\frac{e}{64}\left(\frac{6e}{64}\right)^m\le\frac{e}{64}<\frac14.
\]
With \eqref{eq:f-origin-large} and \eqref{eq:pm-zero-sixm}, this gives $\frac34<6^m\zeta+\frac14$, so $6^m\zeta>\frac12$, that is, $1/\zeta<2\cdot6^m$. Taking logarithms and using $m\le64Dw+1$,
\[
    \log\frac1\zeta
    <
    m\log6+\log2
    \le
    (64Dw+1)\log6+\log2
    =
    64(\log6)Dw+\log12.
\]
By \eqref{eq:dw-constant-lower}, $\log12\le\frac45(\log12)Dw$. Consequently, $\log(1/\zeta)\le C_0Dw$ for the universal constant
\begin{equation}
    C_0:=64\log6+\frac45\log12\;(\approx116.66).
    \label{eq:C0-def}
\end{equation}
Setting $c_0:=1/C_0$ proves \eqref{eq:interval-suppression-conclusion}.
\end{proof}

\subsection{Query Lower Bounds Along Each Ordered-Pair Path}
\label{sec:per-arm-bound}

We now apply \cref{lem:interval-suppression} to $F_{ij}$. First, $R>0$: if $R=0$, then \eqref{eq:Fij-interval-small} would make the trigonometric polynomial $F_{ij}$ vanish on a nonempty interval, hence identically, contradicting \eqref{eq:Fij-zero-large}. Therefore $0<\eta<1/8$.

For every ordered pair $i\ne j$, \eqref{eq:Fij-degree-global} and \eqref{eq:Fij-separation} give $\abs{F_{ij}}\le1$ on $\R$, $F_{ij}(0)>7/8$, and $\abs{F_{ij}}\le\eta$ on $[\kappa/2,\kappa]$. The lemma therefore applies with $f=F_{ij}$, $w=\kappa$, and $\zeta=\eta$; the origin condition $7/8$ is stronger than the required $3/4$. Together with $\polydeg(F_{ij})\le2q_{ij}$, it yields
\[
    2q_{ij}\kappa
    \ge
    \polydeg(F_{ij})\,\kappa
    \ge
    c_0\log\frac1\eta
    >0.
\]
In particular $q_{ij}\ge1$, as it must be: $q_{ij}=0$ would make $F_{ij}$ constant by \eqref{eq:Fij-degree-global}, contradicting \eqref{eq:Fij-separation}. Since $q_{ij}\le8m_{ij}$ by \eqref{eq:qij-floor-properties}, the left-hand side of the last display is at most $16m_{ij}\kappa$, which gives the first inequality below. The second uses $1/\kappa\ge(\sqrt{15}/8)(\sigma/\Delta)$ from \eqref{eq:kappa-two-sided} and $1/\eta=\Delta T/(2R)$ from \eqref{eq:eta-def}, with the universal constant $c_1:=c_0\sqrt{15}/128>0$:
\begin{equation}
    m_{ij}
    \ge
    \frac{c_0}{16\kappa}\log\frac1\eta
    \ge
    c_1\frac{\sigma}{\Delta}
    \log\left(\frac{\Delta T}{2R}\right)
    \qquad(i\ne j).
    \label{eq:ordered-pair-query-lower-bound}
\end{equation}
This inequality has the form
\begin{equation}
    \text{queries to the promoted arm}
    \ \gtrsim\
    \underbrace{\frac{\sigma}{\Delta}}_{\text{resolution cost}}
    \underbrace{\log\left(\frac{\Delta T}{2R}\right)}_{\text{confidence cost}}.
    \label{eq:resolution-confidence-interpretation}
\end{equation}
Equivalently, up to constants, a path whose arm-$j$ cost at $\nu_i$ is $m_{ij}$ cannot have worst-case regret smaller than an exponential function of $-\Delta m_{ij}/\sigma$, since \eqref{eq:ordered-pair-query-lower-bound} rearranges to $R\ge\frac{\Delta T}{2}\exp\bigl(-\Delta m_{ij}/(c_1\sigma)\bigr)$, so the logarithm measures the additional queries needed to make completion uniformly unlikely across the interval.

\subsection{Symmetric Summation and the Implicit Regret Inequality}
\label{sec:summation}

The factor $n$ comes from a single accounting instance, not from the polynomial lemma or from symmetrization. For fixed $i$, every $m_{ij}$ with $j\ne i$ is measured under the same instance $\nu_i$, where all $n-1$ of those arms are suboptimal, so these query costs add inside one regret identity instead of competing inside a maximum over instances. Averaging over $i$ below only presents the conclusion symmetrically: the per-pair bound \eqref{eq:ordered-pair-query-lower-bound} is the same for every ordered pair, so a maximum over $i$ would give the same order, and the algorithm itself need not treat the arm labels symmetrically.

For every $i$, the exact identity \eqref{eq:endpoint-regret-identity} gives $\E_{\nu_i}[R_T]=\Delta\sum_{j\ne i}m_{ij}$, and $R\ge\E_{\nu_i}[R_T]$ because $\nu_i\in\Hard$. Averaging these $n$ inequalities and applying \eqref{eq:ordered-pair-query-lower-bound} to all $n(n-1)$ ordered pairs gives
\begin{align}
    R
    &\ge
    \frac{\Delta}{n}
    \sum_{i=1}^{n}\sum_{j\ne i}m_{ij}
    \ge
    \frac{\Delta}{n}
    \sum_{i=1}^{n}\sum_{j\ne i}
    c_1\frac{\sigma}{\Delta}
    \log\left(\frac{\Delta T}{2R}\right)
    \notag\\
    &=
    c_1(n-1)\sigma
    \log\left(\frac{\Delta T}{2R}\right).
    \label{eq:implicit-regret-inequality}
\end{align}

\subsection{Solving the Implicit Inequality}
\label{sec:Lambert-solution}

The same worst-case regret $R$ appears both outside and inside the logarithm: asking for smaller regret makes completion rarer on the promotion interval, which forces more queries at the shared endpoint and therefore more regret. The Lambert $W$ function solves this self-consistency relation. At the level of orders, $W(x)$ is comparable to $\min\{x,\log(e+x)\}$ up to universal constants.

Define $\Lambda:=c_1(n-1)\sigma$ and $R_{\mathrm{lin}}:=\Delta T/2$. In the low-regret regime \eqref{eq:low-regret-branch}, $R<\Delta T/16=R_{\mathrm{lin}}/8<R_{\mathrm{lin}}$, so the logarithm in \eqref{eq:implicit-regret-inequality} is positive and that inequality reads
\begin{equation}
    R\ge \Lambda\log\frac{R_{\mathrm{lin}}}{R}.
    \label{eq:implicit-Lambda-Rlin}
\end{equation}

\subsubsection{The Lambert-function root}

Consider $g(r):=r-\Lambda\log(R_{\mathrm{lin}}/r)$ for $r>0$. Since $g'(r)=1+\Lambda/r>0$, the function $g$ is strictly increasing and has at most one positive zero. To find it, write $r=\Lambda\varrho$. The equation $g(r)=0$ becomes $\varrho=\log(R_{\mathrm{lin}}/(\Lambda\varrho))$, and exponentiating and multiplying by $\varrho$ gives
\[
    \varrho e^{\varrho}=\frac{R_{\mathrm{lin}}}{\Lambda}.
\]
The principal Lambert function $W$ is defined on $[0,\infty)$ by $W(x)e^{W(x)}=x$~\citep{Corless1996}, so $\varrho=W(R_{\mathrm{lin}}/\Lambda)$, and the unique positive zero of $g$ is $r_\star=\Lambda W(R_{\mathrm{lin}}/\Lambda)$. Inequality \eqref{eq:implicit-Lambda-Rlin} says $g(R)\ge0=g(r_\star)$, and $g$ is strictly increasing, so
\begin{equation}
    R\ge \Lambda W(R_{\mathrm{lin}}/\Lambda)
    \qquad\text{in the low-regret regime.}
    \label{eq:low-branch-Lambert-bound}
\end{equation}

\subsubsection{Combining with the linear regime}

In the linear regime \eqref{eq:linear-branch}, $R\ge\Delta T/16=R_{\mathrm{lin}}/8$. For every $x\ge0$, $W(x)=xe^{-W(x)}\le x$, so $\Lambda W(R_{\mathrm{lin}}/\Lambda)\le R_{\mathrm{lin}}$ and hence $R\ge\frac18\Lambda W(R_{\mathrm{lin}}/\Lambda)$ in this regime as well. Together with \eqref{eq:low-branch-Lambert-bound}, every value of $R$ satisfies
\begin{equation}
    R
    \ge
    \frac18 \Lambda W(R_{\mathrm{lin}}/\Lambda).
    \label{eq:all-branch-Lambert}
\end{equation}

\subsubsection{Removing the Lambert function from the statement}

We next prove a convenient elementary lower bound on $W$.

\begin{lemma}[Elementary lower bound for $W$]
\label{lem:W-lower}
There is a universal constant $c_W>0$ such that for every $x\ge0$,
\begin{equation}
    W(x)
    \ge
    c_W\min\{x,\log(e+x)\}.
    \label{eq:W-elementary-lower}
\end{equation}
\end{lemma}

\begin{proof}
First take $0\le x\le e$. Monotonicity gives $0\le W(x)\le W(e)=1$, so $W(x)=xe^{-W(x)}\ge x/e$.

Now take $x\ge e$, and let $\beta:=\frac12\log x$. The inequality $\log x\le2\sqrt x$ holds for all $x\ge1$, because $2\sqrt x-\log x$ has derivative $(\sqrt x-1)/x\ge0$ and value $2$ at $x=1$; hence $\beta e^\beta=\frac12(\log x)\sqrt x\le x$. Since $u\mapsto ue^u$ is increasing on $[0,\infty)$ and $W(x)e^{W(x)}=x$, it follows that $W(x)\ge\beta=\frac12\log x$. Finally, $\log(e+x)\le\log(2x)=\log2+\log x\le2\log x$ for $x\ge e$, because $\log x\ge1>\log2$, so $W(x)\ge\frac14\log(e+x)$. Combining the two ranges proves \eqref{eq:W-elementary-lower}, for example with $c_W=1/(4e)$.
\end{proof}

We now identify the scales of $\Lambda$ and $R_{\mathrm{lin}}$. Since $n\ge2$, we have $n/2\le n-1\le n$, so
\begin{equation}
    \Lambda=c_1(n-1)\sigma=\Theta(n\sigma),
    \qquad
    R_{\mathrm{lin}}=\frac{\Delta T}{2}=\frac{T}{16}\min\{1,\sigma\}=\Theta\bigl(T\min\{1,\sigma\}\bigr).
    \label{eq:Lambda-Rlin-scales}
\end{equation}
Because $\min\{1,\sigma\}/\sigma=1/\max\{1,\sigma\}$, as the cases $\sigma\le1$ and $\sigma\ge1$ show,
\begin{equation}
    \frac{R_{\mathrm{lin}}}{\Lambda}
    =
    \Theta\left(
        \frac{T}{n\max\{1,\sigma\}}
    \right).
    \label{eq:Rlin-over-Lambda-scale}
\end{equation}
Combining \eqref{eq:all-branch-Lambert} with \cref{lem:W-lower} gives
\[
    R
    \ge
    \frac{c_W}{8}\Lambda
    \min\left\{
        \frac{R_{\mathrm{lin}}}{\Lambda},
        \log\left(e+\frac{R_{\mathrm{lin}}}{\Lambda}\right)
    \right\}
    =
    \frac{c_W}{8}\min\left\{
        R_{\mathrm{lin}},
        \Lambda\log\left(e+\frac{R_{\mathrm{lin}}}{\Lambda}\right)
    \right\}.
\]
Recall that $T_\sigma=T/\max\{1,\sigma\}$. By \eqref{eq:Lambda-Rlin-scales},
$R_{\mathrm{lin}}=\sigma T_\sigma/16$ and $\Lambda\ge c_1 n\sigma/2$.
Since $c_1<1/16$, we have $R_{\mathrm{lin}}/\Lambda=T_\sigma/(16c_1(n-1))\ge T_\sigma/n$.
Thus, with $c=c_Wc_1/16$ at the construction scale, we obtain
\begin{equation}
    R
    \ge
    c\,\sigma\min\left\{
        T_\sigma,\;
        n\log\left(e+\frac{T_\sigma}{n}\right)
    \right\}.
    \label{eq:R-final-hard-family}
\end{equation}
Since $\Hard\subseteq\Pclass_{n,\sigma}$ by \eqref{eq:hard-family-subset}, this bound holds for the supremum over the full class. Its right-hand side is independent of $\Alg$, so taking the infimum over algorithms gives \eqref{eq:qmab-main-bound}. For the pointwise form, some member of $\Hard$ attains at least half the displayed lower bound. The dyadic approximation in \cref{sec:finite-encoding} costs at most another factor of two when returning to the supplied $\sigma$. Thus $c_Wc_1/64$ works in both statements, with $c_W=1/(4e)$ from \cref{lem:W-lower} and $c_1=\sqrt{15}/(128C_0)$ from \eqref{eq:ordered-pair-query-lower-bound}, where $C_0=64\log6+\tfrac45\log12$. This proves \cref{thm:qmab-main}.

\subsubsection{Derivation of the logarithmic regime}

Assume \eqref{eq:large-horizon-condition}, so that $T_\sigma/n=T/(n\max\{1,\sigma\})\ge T^\alpha$. Then the logarithm in \eqref{eq:R-final-hard-family} is at least $\log(T^\alpha)=\alpha\log T$. For the linear term,
\[
    \frac{T_\sigma}{n\log T}
    \ge
    \frac{T^\alpha}{\log T}
    \ge e\alpha
    \qquad(T>1),
\]
because, with $u=\log T>0$, the map $u\mapsto e^{\alpha u}/u$ is minimized at $u=1/\alpha$ with value $e\alpha$. Inside the minimum in \eqref{eq:R-final-hard-family}, the first term $T_\sigma$ is therefore at least $e\alpha\,n\log T$ and the second is at least $\alpha n\log T$, so $R\ge c\alpha\,n\sigma\log T$ with no largeness condition on $T$. This proves \cref{cor:qmab-log-regime}.

\subsection{Reduction from QMAB to QSLB}
\label{sec:qslb-reduction}

We embed the entire symmetric QMAB family into a normalized stochastic linear bandit with a finite standard-basis action set.  The reduction preserves the complete oracle transcript and regret exactly.

The common $1/2$ baseline has no effect on regret, but keeping it in standard-basis coordinates would put a nonzero common component in every coordinate and make the parameter norm grow like $\sqrt d$.  Subtracting that baseline leaves only the coordinates of arms $i$ and $j$ nonzero, so the parameter norm remains bounded independently of the dimension.  This is why centering is needed for the normalized QSLB embedding.

\subsubsection{Centered rewards}

For $Y_t\sim P_t$, define
\begin{equation}
    \widetilde Y_t:=Y_t-\frac12.
    \label{eq:centered-reward-def}
\end{equation}
Its values are $\sigma$ and $-\sigma$, its variance equals that of $Y_t$ and is at most $\sigma^2$, and its mean is
\begin{equation}
    \widetilde\mu(t)
    :=
    \E[\widetilde Y_t]
    =
    \sigma\sin(2t).
    \label{eq:centered-mean}
\end{equation}
In particular,
\begin{equation}
    \widetilde\mu(0)=0,
    \qquad
    \widetilde\mu(\tinc)=\Delta,
    \qquad
    2\Delta\le\widetilde\mu(t)\le4\Delta
    \quad(t\in[\kappa/2,\kappa]).
    \label{eq:centered-special-means}
\end{equation}
Let $K_{\mathrm{ctr}}$ be a fixed reversible transformation of the value register satisfying
\begin{equation}
    K_{\mathrm{ctr}}\ket{1/2+\sigma}=\ket{\sigma},
    \qquad
    K_{\mathrm{ctr}}\ket{1/2-\sigma}=\ket{-\sigma}
    \label{eq:centering-gate}
\end{equation}
on the two value labels, with an arbitrary unitary completion elsewhere.  Define the centered oracle by
\begin{equation}
    \widetilde O_t=(I_{\mathrm{out}}\otimes K_{\mathrm{ctr}})O_t,
    \qquad
    \widetilde O_t^\dagger=O_t^\dagger(I_{\mathrm{out}}\otimes K_{\mathrm{ctr}}^\dagger).
    \label{eq:centered-oracle-factorization}
\end{equation}
Controlled versions are obtained by adding the corresponding fixed controlled-$K_{\mathrm{ctr}}$ gate around one controlled reward-oracle call.  Thus one centered-oracle call and one original-oracle call have the same charged variable-query count and the same Laurent-degree contribution.  Subtracting the same constant from every arm also preserves every reward gap and hence every regret value.

\subsubsection{Standard-basis parameters}

Set $d=n$ and choose
\begin{equation}
    \A_0:=\{e_1,\ldots,e_d\}\subset\R^d.
    \label{eq:standard-basis-actions}
\end{equation}
For each $i$ and each ordered pair $i\ne j$, define
\begin{equation}
    \theta_i:=\Delta e_i,
    \qquad
    \theta_{i\to j,t}
    :=
    \Delta e_i+\widetilde\mu(t)e_j.
    \label{eq:symmetric-linear-parameters}
\end{equation}
The coordinate means of $\theta_i$ match the centered arm means of $\nu_i$, and those of $\theta_{i\to j,t}$ match the centered arm means of $\nu_{i\to j,t}$.  Define the parameter family appearing in \cref{thm:qslb-main} by
\begin{equation}
    \mathcal G^{\mathrm{lin}}_{d,\sigma}
    :=
    \left\{
        \theta_{i\to j,t}:
        i,j\in[d],\ i\ne j,\
        t\in\{0\}\cup[\kappa/2,\kappa]
    \right\},
    \label{eq:qslb-hard-family}
\end{equation}
paired with the centered oracle implementations described below.  Since $\widetilde\mu(0)=0$, the shorthand $\theta_i=\theta_{i\to j,0}$ is independent of $j$.

Each action has norm one.  The one-coordinate parameters satisfy
\begin{equation}
    \norm{\theta_i}_2=\Delta\le\frac18<1.
    \label{eq:endpoint-theta-norm}
\end{equation}
For $t\in[\kappa/2,\kappa]$, orthogonality of $e_i$ and $e_j$ and \eqref{eq:centered-special-means} give
\begin{align}
    \norm{\theta_{i\to j,t}}_2^2
    &=
    \Delta^2+\widetilde\mu(t)^2
    \le
    17\Delta^2,
    \\
    \norm{\theta_{i\to j,t}}_2
    &\le
    \sqrt{17}\,\Delta
    \le
    \frac{\sqrt{17}}8
    <1.
    \label{eq:promoted-theta-norm}
\end{align}
In addition, every basis-action mean belongs to $\{0,\Delta\}\cup[2\Delta,4\Delta]\subseteq[0,1/2]$, as required in \Cref{sec:prelim}. Thus all embedded parameters satisfy the normalization in \eqref{eq:qslb-normalization}.

\subsubsection{Oracle and regret preservation}

Throughout this subsection an instance means a parameter \emph{together with} its specified unitary completion, as in \cref{thm:qslb-main} above; the simulation below is faithful at the level of those unitaries, not merely at the level of the induced reward distributions.  Associate action $e_a$ with the centered oracle of arm $a$.  For the parameter $\theta_i$, use $\widetilde O_{\tinc}$ on action $e_i$ and $\widetilde O_0$ on every other action.  For $\theta_{i\to j,t}$, replace only the action-$e_j$ oracle by $\widetilde O_t$.  These action oracles have exactly the reward distributions specified by the corresponding linear means.

Let $\Alg_{\mathrm{lin}}$ be any QSLB algorithm on $\A_0$.  Simulate it with a QMAB algorithm $\Alg_{\mathrm{mab}}$ by replacing every classical selection of $e_a$ with arm $a$.  Implement a call to $\widetilde O_t$ by one call to $O_t$ followed by the fixed gate $I_{\mathrm{out}}\otimes K_{\mathrm{ctr}}$, and implement $\widetilde O_t^\dagger$ by $I_{\mathrm{out}}\otimes K_{\mathrm{ctr}}^\dagger$ followed by one call to $O_t^\dagger$; use the analogous controlled fixed gates for controlled calls.  Copy every other internal operation, measurement, random bit, and adaptive rule unchanged.  Each replacement uses exactly one charged arm-oracle call.  Since $\widetilde O_t$ is \emph{defined} as $(I_{\mathrm{out}}\otimes K_{\mathrm{ctr}})O_t$, each replacement is a gate-level identity rather than an approximation, so the two simulations pass through identical joint quantum-classical states and produce identical transcript distributions.

For every embedded parameter $\theta$ and selected action $e_a$,
\begin{equation}
    \max_{x\in\A_0}x^\top\theta-e_a^\top\theta
    =
    \max_{\ell\in[d]}e_\ell^\top\theta-e_a^\top\theta,
    \label{eq:qslb-gap-basis}
\end{equation}
which is exactly the corresponding centered QMAB gap.  Therefore regret equality holds pathwise under the coupled simulation:
\begin{equation}
    R_T^{\QSLB}(\Alg_{\mathrm{lin}})
    =
    R_T(\Alg_{\mathrm{mab}}).
    \label{eq:pathwise-regret-equality}
\end{equation}
The hard-family conclusion \eqref{eq:R-final-hard-family} is witnessed by $\Hard$ itself.  Under the coupling above, $\Hard$ maps exactly to $\mathcal G^{\mathrm{lin}}_{d,\sigma}$ when $n=d$.  Hence a QSLB algorithm whose supremum regret over $\mathcal G^{\mathrm{lin}}_{d,\sigma}$ were smaller than \eqref{eq:R-final-hard-family} would contradict that hard-family conclusion. With $n=d$, the logarithmic-regime clause of \cref{thm:qslb-main} follows from \eqref{eq:R-final-hard-family} exactly as in the derivation of \cref{cor:qmab-log-regime}. This proves \cref{thm:qslb-main}.

\section{Circuit-Level Verification for the Lower Bound}
\label{app:lower-bound-verification}

This appendix collects circuit-level checks for the proof in \cref{app:seq-lb}. It introduces no new hypothesis and is not needed to follow that proof. \Cref{app:coefficient-recursion} writes out the coefficient recursion behind \cref{lem:adaptive-polynomial} operator by operator, and \cref{app:ko-implementation} traces one concrete Kothari--O'Donnell execution down to individual $O_t$ and $O_t^\dagger$ calls to confirm that it is an allowed subroutine under ordinary primitive-query accounting.

\subsection{Explicit Coefficient Recursion for the Completion Polynomial}
\label{app:coefficient-recursion}

This subsection expands the density-operator induction in \cref{lem:adaptive-polynomial} for the completion event of \cref{lem:fixed-completion-transcripts}.  It makes explicit why zero-probability transcripts are harmless, why every complete transcript lies in one Fourier coefficient space, and why the same coefficient vector is used at the endpoint and on the promotion interval.

Fix the ordered pair $(i,j)$.  To reduce notation, we suppress these pair indices on branch and coefficient operators.  At a syntactic control-tree node $h$, let $\tilde\rho_h(t)$ be the corresponding subnormalized branch operator defined by \eqref{eq:branch-recursion}.  Here $n_j(h)$ is the number of arm-$j$ primitive calls recorded so far on the root-to-$h$ path.  We claim that
\begin{equation}
    \tilde\rho_h(t)
    =
    \sum_{k=-2n_j(h)}^{2n_j(h)}
    z^k\Gamma_{h,k},
    \qquad
    z=e^{\iu t},
    \label{eq:branch-coefficient-invariant}
\end{equation}
for coefficient operators $\Gamma_{h,k}$ that do not depend on $t$.  At the root, $\tilde\rho_\varnothing(t)=\rho_0$ is the normalized initial state, so only $\Gamma_{\varnothing,0}$ is nonzero and the claim holds before any query.

Write $ha$ for the child node reached after instrument outcome $a$, and write $h^+$ for the unique successor node after a query.  First consider a parameter-independent instrument outcome $a$ at node $h$.  Its outcome map \eqref{eq:recorded-outcome-map} is the completely positive update
\begin{equation}
    \Phi_{h,a}(X)
    =
    \sum_{\gamma}
    M_{h,a,\gamma}X M_{h,a,\gamma}^{\dagger},
    \label{eq:fixed-instrument-outcome}
\end{equation}
where all Kraus operators are fixed once $h$ and $a$ are fixed.  Substitution into \eqref{eq:branch-coefficient-invariant} gives
\begin{equation}
    \Gamma_{ha,k}
    =
    \Phi_{h,a}(\Gamma_{h,k}).
    \label{eq:fixed-map-coefficient-update}
\end{equation}
Thus a measurement, a classical random choice, or any fixed channel transforms each coefficient separately and does not enlarge the exponent range. The fresh classical draw of \eqref{eq:policy-special-case} is the case $\Phi_{h,a}(X)=\pi_h(a)X$, which rescales every coefficient by the same factor, $\Gamma_{ha,k}=\pi_h(a)\Gamma_{h,k}$. A selection made by measuring quantum registers uses its own fixed outcome map in the same way, although its outcome probability may depend on $t$.

Now suppose the next operation is a variable-arm query.  Depending on the query type selected at $h$, \eqref{eq:generic-query-Laurent} has the node-specific form
\begin{equation}
    Q_{h,t}
    =
    \sum_{r=-1}^{1}z^rL_{h,r},
    \label{eq:node-query-expansion}
\end{equation}
where the three coefficient matrices may depend on $h$ but not on $t$.  Define five fixed linear maps
\begin{equation}
    \mathcal Q_{h,\ell}(X)
    :=
    \sum_{\substack{r,s\in\{-1,0,+1\}\\r-s=\ell}}
    L_{h,r}XL_{h,s}^{\dagger},
    \qquad -2\le\ell\le2.
    \label{eq:node-query-superoperators}
\end{equation}
For example,
\begin{align}
    \mathcal Q_{h,-2}(X)
    &=
    L_{h,-1}XL_{h,+1}^{\dagger},
    \notag\\
    \mathcal Q_{h,-1}(X)
    &=
    L_{h,-1}XL_{h,0}^{\dagger}
    +
    L_{h,0}XL_{h,+1}^{\dagger},
    \notag\\
    \mathcal Q_{h,0}(X)
    &=
    \sum_{r=-1}^{1}L_{h,r}XL_{h,r}^{\dagger},
    \notag\\
    \mathcal Q_{h,1}(X)
    &=
    L_{h,0}XL_{h,-1}^{\dagger}
    +
    L_{h,+1}XL_{h,0}^{\dagger},
    \notag\\
    \mathcal Q_{h,2}(X)
    &=
    L_{h,+1}XL_{h,-1}^{\dagger}.
    \label{eq:five-query-coefficient-maps}
\end{align}
The query channel is therefore
\begin{equation}
    Q_{h,t}XQ_{h,t}^{\dagger}
    =
    \sum_{\ell=-2}^{2}z^\ell\mathcal Q_{h,\ell}(X).
    \label{eq:query-channel-five-terms}
\end{equation}
Combining \eqref{eq:branch-coefficient-invariant} and \eqref{eq:query-channel-five-terms}, the outgoing coefficients obey the convolution rule
\begin{equation}
    \Gamma_{h^+,m}
    =
    \sum_{\ell=-2}^{2}
    \mathcal Q_{h,\ell}
    \bigl(\Gamma_{h,m-\ell}\bigr),
    \label{eq:query-coefficient-convolution}
\end{equation}
with coefficients outside the incoming range interpreted as zero.  One primitive query therefore enlarges the exponent range by at most two.  Induction on the fixed control tree proves \eqref{eq:branch-coefficient-invariant}.

The same recursion carries a Hermiticity invariant, which is where the reality of $F_{ij}$ comes from.  We claim that
\begin{equation}
    \Gamma_{h,-k}=\Gamma_{h,k}^{\dagger}
    \qquad\text{for every node }h\text{ and every }k.
    \label{eq:coefficient-hermiticity}
\end{equation}
At the root only $\Gamma_{\varnothing,0}=\rho_0$ is nonzero, and it is Hermitian, so \eqref{eq:coefficient-hermiticity} holds there.  A fixed instrument outcome preserves it, because $\Phi_{h,a}(X)^{\dagger}=\Phi_{h,a}(X^{\dagger})$ for the completely positive map \eqref{eq:fixed-instrument-outcome}.  For a query, re-indexing $r'=s$ and $s'=r$ in \eqref{eq:node-query-superoperators} gives
\begin{equation}
    \mathcal Q_{h,\ell}(X)^{\dagger}
    =
    \mathcal Q_{h,-\ell}\bigl(X^{\dagger}\bigr),
    \label{eq:query-map-adjoint}
\end{equation}
and substituting \eqref{eq:query-map-adjoint} into \eqref{eq:query-coefficient-convolution} turns the invariant at $h$ into the invariant at $h^+$:
\[
    \Gamma_{h^+,-m}^{\dagger}
    =\sum_{\ell=-2}^{2}\mathcal Q_{h,-\ell}\bigl(\Gamma_{h,-m-\ell}^{\dagger}\bigr)
    =\sum_{\ell=-2}^{2}\mathcal Q_{h,-\ell}\bigl(\Gamma_{h,m+\ell}\bigr)
    =\Gamma_{h^+,m},
\]
where the middle equality is the invariant at $h$ and the last reindexes $\ell\mapsto-\ell$ in \eqref{eq:query-coefficient-convolution}. Taking traces in \eqref{eq:coefficient-hermiticity} gives $\tr\Gamma_{h,-k}=\overline{\tr\Gamma_{h,k}}$. These traces are the transcript coefficients $c_{ij,h,k}:=\tr\Gamma_{h,k}$ of \eqref{eq:transcript-probability-polynomial} below, so $c_{ij,h,-k}=\overline{c_{ij,h,k}}$, and hence $a_{ij,-k}=\overline{a_{ij,k}}$ for the summed coefficients defined below.  This is the conjugate symmetry \eqref{eq:conjugate-symmetry} derived in the proof of \cref{lem:adaptive-polynomial}, obtained here structurally from the recursion rather than from linear independence of the exponentials.

As explained before \cref{lem:adaptive-polynomial}, the recursion never renormalizes a branch operator, so every update is linear. By \cref{lem:branch-semantics}, $\tr\tilde\rho_h(t)$ is the probability of reaching the prefix $h$, which for a full transcript is $p_{ij,h}(t)$. A transcript unreachable at a particular $t$ has $\tilde\rho_h(t)=0$ there, while its symbolic expansion and fixed coefficients still exist.

For every $h\in\mathscr H_{ij}^{\mathrm{comp}}$, we have $n_j(h)\le q_{ij}$.  For notational uniformity, set $\Gamma_{h,k}:=0$ whenever $\abs{k}>2n_j(h)$.  Taking traces in \eqref{eq:branch-coefficient-invariant} then gives
\begin{equation}
    p_{ij,h}(t)
    =
    \sum_{k=-2q_{ij}}^{2q_{ij}}
    c_{ij,h,k}z^k,
    \qquad
    c_{ij,h,k}:=\tr\Gamma_{h,k}.
    \label{eq:transcript-probability-polynomial}
\end{equation}
Now sum the same fixed transcript set from \cref{lem:fixed-completion-transcripts}:
\begin{align}
    F_{ij}(t)
    &=
    \sum_{h\in\mathscr H_{ij}^{\mathrm{comp}}}
    p_{ij,h}(t)
    \notag\\
    &=
    \sum_{k=-2q_{ij}}^{2q_{ij}}
    \left(
        \sum_{h\in\mathscr H_{ij}^{\mathrm{comp}}}
        c_{ij,h,k}
    \right)z^k
    \notag\\
    &=
    \sum_{k=-2q_{ij}}^{2q_{ij}}
    a_{ij,k}e^{\iu kt},
    \qquad
    a_{ij,k}
    :=
    \sum_{h\in\mathscr H_{ij}^{\mathrm{comp}}}
    c_{ij,h,k}.
    \label{eq:fixed-coefficient-vector}
\end{align}
The coefficient vector $(a_{ij,-2q_{ij}},\ldots,a_{ij,2q_{ij}})$ is fixed once $\Alg$ with its initial state and instruments, the ordered pair $(i,j)$, the cutoff $q_{ij}$ and hence the completion set $\mathscr H_{ij}^{\mathrm{comp}}$, the scalars $\sigma$, $\Delta$, $\tinc$, $n$, $T$, and the oracle completions carried by the arms other than $j$ are fixed.  None of these depends on $t$, so this calculation recovers the coefficient vector of \eqref{eq:Fij-one-coefficient-vector}, the same at the endpoint and on the promotion interval.

\subsection{A Concrete Kothari--O'Donnell Execution on the Hard Family}
\label{app:ko-implementation}

This subsection verifies at the circuit level that every finite implementation of the Kothari--O'Donnell mean estimator is an allowed adaptive subroutine within the arm-wise query model used above.  The goal is not to reprove its accuracy theorem.  We import its eigenphase analysis, quantile reduction, arithmetic-precision bounds, and final accuracy guarantee from \cite{KothariODonnell2023}.  What we prove here is the fact needed by the lower bound: after the estimator is opened, it is a finite adaptive circuit whose only dependence on the hard-path parameter is through individually charged calls to $O_t$, $O_t^\dagger$, and their controlled versions.  After a subroutine stops, the outer bandit algorithm continues until its fixed $T$-query horizon.

\subsubsection{Matching the separated random-variable interface}

Kothari and O'Donnell represent a real random variable $y:\Omega\to\R$ by two circuits~\citep[Defs.~2.2, 2.5, and 2.10]{KothariODonnell2023}.  To avoid confusing their circuit symbols with our reward distribution $P_t$ and reward variable $Y_t$, write their probability synthesizer as $P^{\mathrm{KO}}$ and their value circuit as $Y^{\mathrm{KO}}$.  The synthesizer prepares
\begin{equation}
    P^{\mathrm{KO}}\ket{0}
    =
    \sum_{\omega\in\Omega}
    \sqrt{p(\omega)}
    \ket{\omega}\ket{\mathrm{garbage}_\omega},
    \label{eq:ko-general-synthesizer}
\end{equation}
and $Y^{\mathrm{KO}}$ reversibly computes $y(\omega)$.  Controlled execution of these circuits and their inverses is available, in the query-complexity sense of \cref{sec:qme-interface}.

For our two-point family,
\begin{equation}
    \Omega=\{\omega_+,\omega_-\},
    \qquad
    y(\omega_+)=v_+,
    \qquad
    y(\omega_-)=v_-,
\end{equation}
and no garbage register is needed.  The Kothari--O'Donnell circuits are $P^{\mathrm{KO}}=S_t$ and $Y^{\mathrm{KO}}=V$, where $V$ is the fixed loader from \eqref{eq:V-value-loader}.  The exact full-unitary identity \eqref{eq:combined-separated-interface} implies
\begin{equation}
    S_t\otimes \Ival=V^\dagger O_t,
    \qquad
    S_t^\dagger\otimes \Ival=O_t^\dagger V.
    \label{eq:ko-separated-from-combined}
\end{equation}
The same identities hold under an external control, so every ordinary or controlled occurrence of $S_t$ or $S_t^\dagger$ costs exactly one charged occurrence of $O_t$ or $O_t^\dagger$, respectively, and conversely. Each identity is an equality of complete unitaries, not merely agreement on the zero input, so it remains true on entangled inputs, under coherent control, and in reverse.

\subsubsection{The complex-phase Grover iterate}

The central Kothari--O'Donnell primitive is not the usual good-state/bad-state amplitude-estimation iterate.  Specialized to our family, define
\begin{align}
    \mathsf{REFL}_t
    &:=
    S_t\bigl(2\proj{0}-I_{\Omega}\bigr)S_t^\dagger,
    \label{eq:ko-reflection}
    \\
    \mathsf{ROT}_y\ket{\omega_s}
    &:=
    \exp\!\bigl(-2\iu\arctan(v_s)\bigr)\ket{\omega_s},
    \qquad s\in\{+,-\},
    \label{eq:ko-value-rotation}
    \\
    U_t^{\mathrm{KO}}
    &:=
    \mathsf{REFL}_t\mathsf{ROT}_y.
    \label{eq:ko-iterate}
\end{align}
These are the operators denoted $\mathrm{REFL}_p$, $\mathrm{ROT}_y$, and $U$ in \cite[Sec.~3.1]{KothariODonnell2023}.  The phase convention is chosen so that
\begin{equation}
    e^{-2\iu\arctan v_s}(1+\iu v_s)=1-\iu v_s.
    \label{eq:ko-phase-identity}
\end{equation}
The phase gate can be implemented by loading $v_s$, reversibly computing $-2\arctan(v_s)$, applying the phase, and uncomputing; on this two-point family it may be a fixed diagonal gate.  Either implementation is independent of $t$.

The mean enters the iterate through an exact identity.  Define the two real preparation amplitudes and their probabilities by
\begin{equation}
    \alpha_t(+):=\cos\phi_t,
    \qquad
    \alpha_t(-):=\sin\phi_t,
    \qquad
    p_t(s):=\alpha_t(s)^2=P_t(v_s),
    \label{eq:ko-pt-def}
\end{equation}
and write the synthesized state as
\begin{equation}
    \ket{\psi_t}
    :=
    S_t\ket{0}
    =
    \sum_{s\in\{+,-\}}
    \alpha_t(s)\ket{\omega_s}.
\end{equation}
Introduce the generally unnormalized vectors
\begin{equation}
    \ket{\chi_t^{\pm}}
    :=
    \sum_{s\in\{+,-\}}
    (1\pm\iu v_s)\alpha_t(s)\ket{\omega_s}.
\end{equation}
At the hard-family angles the amplitudes are nonnegative, so $\alpha_t(s)=\sqrt{p_t(s)}$, which is the Kothari--O'Donnell synthesizer convention. Signed amplitudes keep the identities below valid for every real $t$; outside the hard-family angles only the unitary extension $S_t$ is used, and no distributional promise is made there. Equation \eqref{eq:ko-phase-identity} gives the exact vector identity
\begin{equation}
    \mathsf{ROT}_y\ket{\chi_t^+}=\ket{\chi_t^-}.
\end{equation}
Moreover,
\begin{equation}
    \mathsf{REFL}_t
    =
    2\proj{\psi_t}-I_{\Omega}
\end{equation}
is the reflection about the prepared state $\ket{\psi_t}$; equivalently, on amplitude-weighted functions it reflects their values about their $P_t$-expectation: for every $f:\{+,-\}\to\mathbb C$,
\[
    \mathsf{REFL}_t\sum_{s\in\{+,-\}}f(s)\alpha_t(s)\ket{\omega_s}
    =\sum_{s\in\{+,-\}}\bigl(2\E_{P_t}[f]-f(s)\bigr)\alpha_t(s)\ket{\omega_s},
    \qquad
    \E_{P_t}[f]:=\sum_{s\in\{+,-\}}p_t(s)f(s),
\]
because the inner product of $\ket{\psi_t}$ with $\sum_sf(s)\alpha_t(s)\ket{\omega_s}$ equals $\E_{P_t}[f]$. Since $U_t^{\mathrm{KO}}\ket{\chi_t^+}=\mathsf{REFL}_t\ket{\chi_t^-}$, applying this with $f(s)=1-\iu v_s$, whose $P_t$-expectation is $1-\iu\mu(t)$, gives
\begin{equation}
    U_t^{\mathrm{KO}}\ket{\chi_t^+}
    =
    \ket{\chi_t^+}
    -
    2\iu\mu(t)\ket{\psi_t},
\end{equation}
or equivalently
\begin{equation}
    \frac{I_{\Omega}-U_t^{\mathrm{KO}}}{2}
    \ket{\chi_t^+}
    =
    \iu\mu(t)\ket{\psi_t}.
    \label{eq:ko-mean-identity}
\end{equation}
This is exactly the two-outcome specialization of \cite[Prop.~3.15]{KothariODonnell2023}.  The displayed identity concerns the original reward variable.  For a transcript-fixed shift and rescaling $g$, replacing $v_s$ in $\mathsf{ROT}_y$ by $g(v_s)$ gives the corresponding iterate for $g(Y_t)$, and the same calculation replaces $\mu(t)$ by $\E[g(Y_t)]$.  After placing this transformed variable in the small universal second-moment regime, \cite[Thm.~3.18]{KothariODonnell2023} shows that the spectral measure of the phase-estimation starting state $\ket{\psi_t}=S_t\ket{0}$, whose preparation is charged in the accounting below, is concentrated on eigenphases whose magnitudes lie between universal constant multiples of $2\abs{\E[g(Y_t)]}$.  Phase estimation estimates these phases. Alternatively, the Hadamard test in their Section~3.6 distinguishes the two promised ranges of the mean without estimating individual eigenphases.

\subsubsection{Exact primitive-call accounting for one phase-estimation run}

Preparing the phase-estimation starting state
\begin{equation}
    \ket{0}\longmapsto\ket{\psi_t}=S_t\ket{0}
\end{equation}
uses one synthesizer call and hence one charged call to $O_t$.  The starting state is not supplied for free.  One application of $\mathsf{REFL}_t$ contains one $S_t$ and one $S_t^\dagger$, so it contains exactly two charged reward-oracle calls.  The value rotation is fixed along the path.  Thus one $U_t^{\mathrm{KO}}$, or one controlled $U_t^{\mathrm{KO}}$, contains exactly two charged variable calls: one to $O_t$ and one to $O_t^\dagger$.  Under Kothari and O'Donnell's broader source-code accounting, the same iterate uses four code calls: $P^{\mathrm{KO}},(P^{\mathrm{KO}})^\dagger,Y^{\mathrm{KO}},(Y^{\mathrm{KO}})^\dagger$.  On our path, however, the two value-code calls are parameter-independent gates~\citep[Rem.~3.3]{KothariODonnell2023}.

Consider textbook $b_{\mathrm{PE}}$-bit phase estimation.  Its controlled powers are
\begin{equation}
    \operatorname{ctrl}\!\left(
        (U_t^{\mathrm{KO}})^{2^\ell}
    \right),
    \qquad
    \ell=0,\ldots,b_{\mathrm{PE}}-1.
\end{equation}
The $\ell$th power is implemented by $2^\ell$ repetitions of controlled $U_t^{\mathrm{KO}}$, so the number of iterate applications is
\begin{equation}
    N_{\mathrm{iter}}(b_{\mathrm{PE}})
    :=
    \sum_{\ell=0}^{b_{\mathrm{PE}}-1}2^\ell
    =
    2^{b_{\mathrm{PE}}}-1.
\end{equation}
Including starting-state preparation, this concrete phase-estimation execution contains exactly
\begin{equation}
    1+2N_{\mathrm{iter}}(b_{\mathrm{PE}})
    =
    1+2(2^{b_{\mathrm{PE}}}-1)
    =
    2^{b_{\mathrm{PE}}+1}-1
    \label{eq:ko-exact-qpe-count}
\end{equation}
charged occurrences of $O_t$, $O_t^\dagger$, or their controlled versions.  If one also counts the fixed value-code calls as Kothari--O'Donnell source-code uses, the corresponding count is $1+4N_{\mathrm{iter}}(b_{\mathrm{PE}})=4\cdot2^{b_{\mathrm{PE}}}-3$.  Ancilla preparation, the inverse Fourier transform, measurement, and classical decoding use no reward-oracle calls.  Any optional uncomputation or repetition contributes its actual additional occurrences.

\begin{center}
\small
\begin{tabular}{@{}>{\raggedright\arraybackslash}p{0.40\linewidth}
                  >{\raggedright\arraybackslash}p{0.22\linewidth}
                  >{\raggedright\arraybackslash}p{0.28\linewidth}@{}}
\toprule
Operation & Charged variable calls & Parameter-independent work \\
\midrule
Prepare $S_t\ket{0}$ & $1$ & ancilla setup \\
$\mathsf{REFL}_t=S_t(2\proj{0}-I_{\Omega})S_t^\dagger$ & $2$ & zero-state reflection \\
$\mathsf{ROT}_y$ & $0$ & value arithmetic and phase \\
Controlled $U_t^{\mathrm{KO}}$ & $2$ & controlled fixed gates \\
Controlled $(U_t^{\mathrm{KO}})^{2^\ell}$ & $2^{\ell+1}$ & control and workspace gates \\
One textbook $b_{\mathrm{PE}}$-bit run & $2^{b_{\mathrm{PE}}+1}-1$ & Fourier transform and measurement \\
\bottomrule
\end{tabular}
\end{center}

Resolving an eigenphase to precision $\xi$ takes $2^{b_{\mathrm{PE}}}=\Theta(1/\xi)$, hence $\Theta(1/\xi)$ charged variable calls.  More generally, phase estimation to precision $\xi$ and failure probability $\delta$ uses $O(\xi^{-1}\log(e/\delta))$ controlled applications of $U_t^{\mathrm{KO}}$~\citep[Rem.~3.5]{KothariODonnell2023}.

\subsubsection{Where the complete estimator adds adaptivity}

The full mean estimator in \cite{KothariODonnell2023} is not a single invocation of the phase-estimation circuit above.  Its central decision routine distinguishes a mean close to zero from one separated from zero under a bounded-second-moment promise.  The full estimator wraps this routine in classical and quantum reductions.  At a circuit level, the main operations are:
\begin{enumerate}
    \item center the variable using an observed initial value;
    \item estimate a quantile of the magnitude to choose a truncation threshold, then clip and rescale;
    \item estimate a second-moment scale using transformations such as $y\mapsto y^2$ and a Bernoulli reduction;
    \item refine an interval for the mean by calling the decision routine on shifted variables $y-c$;
    \item allocate confidence across the successive scales and, when desired, repeat the final estimator and take a median.
\end{enumerate}
Their paper supplies the correctness and total-cost analysis for these reductions.  For our purpose, fix any transcript before the next operation.  The observed center, positive scale $a$, clipping threshold $B_{\mathrm{clip}}$, candidate $c$, phase precision, repetition count, and stopping rule are then fixed classical data.  The maps
\begin{equation}
    \begin{aligned}
        y&\mapsto y-c,
        &
        y&\mapsto y/a\quad(a>0),
        \\
        y&\mapsto |y|,
        &
        y&\mapsto y^2,
        \\
        y&\mapsto
        \operatorname{clip}_{[-B_{\mathrm{clip}},B_{\mathrm{clip}}]}(y)
    \end{aligned}
\end{equation}
are implemented reversibly by computing the transformed value into ancillary registers while retaining the original value, applying the required controlled operation, and then uncomputing the ancillary registers.  A quantile predicate or ancillary Bernoulli rotation is likewise a fixed gate on that transcript.  The only parameter-dependent operation remains synthesis or inverse synthesis of the distribution through $S_t$, hence through one charged $O_t$ or $O_t^\dagger$ call.

Kothari and O'Donnell prove that for an integer $n_{\mathrm{KO}}\ge1$, their complete procedure uses $O(n_{\mathrm{KO}})$ source-code calls and, with constant success probability, has error at most $\operatorname{stddev}(y)/n_{\mathrm{KO}}$~\citep[Thm.~1.1]{KothariODonnell2023}.  Given a known bound $\overline\sigma\ge\operatorname{stddev}(y)$ and target accuracy $\varepsilon$, run the estimator with $n_{\mathrm{KO}}=n_{\varepsilon}$, where
\begin{equation}
    n_{\varepsilon}
    :=
    \left\lfloor\frac{\overline\sigma}{\varepsilon}\right\rfloor+1.
\end{equation}
Then $\overline\sigma/n_\varepsilon<\varepsilon$. For $0<\delta<1$, independent repetitions followed by a median reduce failure to $\delta$, giving the primitive-call bound
\begin{equation}
    O\!\left(
        \max\left\{1,\frac{\overline\sigma}{\varepsilon}\right\}
        \log\frac{e}{\delta}
    \right).
    \label{eq:ko-boosted-cost}
\end{equation}
The maximum with $1$ records the constant-query floor when $\varepsilon>\overline\sigma$.

\subsubsection{Why this implementation produces the same completion polynomial}

The explicit Laurent calculation in \cref{sec:oracle-laurent-expansion} applies to every synthesizer occurrence in this implementation: up to fixed gates, each primitive $S_t$, $S_t^\dagger$, or controlled occurrence has the expansion \eqref{eq:generic-query-Laurent}.
The value phase, centering and truncation arithmetic, phase-estimation decoding, quantile decisions, and median computation are parameter-independent once their incoming transcript is fixed.  They therefore act exactly as the fixed-map updates in \eqref{eq:fixed-map-coefficient-update} of \cref{app:coefficient-recursion}.

If the arm-specific timeout allows at most $q_{ij}$ varying-arm calls, every complete Kothari--O'Donnell transcript has a branch operator of degree at most $2q_{ij}$.  Some transcripts choose different precisions or stop at different points, but padding their coefficient lists with zeros places them in the same space.  Summing the fixed completion set gives the single expression
\begin{equation}
    F_{ij}(t)
    =
    \sum_{h\in\mathscr H_{ij}^{\mathrm{comp}}}
    \tr\tilde\rho_h(t)
    =
    \sum_{k=-2q_{ij}}^{2q_{ij}}
    a_{ij,k}e^{\iu kt}.
    \label{eq:ko-same-completion-polynomial}
\end{equation}
The coefficient vector and the completion event in \eqref{eq:ko-same-completion-polynomial} are fixed before evaluating either $t=0$ or $t\in[\kappa/2,\kappa]$.

\begin{proposition}[Kothari--O'Donnell compatibility]
\label{prop:ko-compatibility}
Fix a classically selected arm and any finite implementation of the Kothari--O'Donnell estimator, including phase-estimation calls, intermediate finite-outcome measurements, interval refinement, quantile reduction, confidence allocation, and median boosting.  Replace each synthesizer call using \eqref{eq:ko-separated-from-combined} and expand every powered iterate into repeated primitive calls.  The result is an allowed finite adaptive subroutine within an arm-wise $T$-query algorithm.  Each occurrence of the varying synthesizer or its inverse contributes exactly one charged reward-oracle call, while every value transformation attached to a fixed control-tree node is independent of $t$.  If a timeout limits every branch to $q$ varying-arm calls, the probability of any fixed terminal event is a real trigonometric polynomial of degree at most $2q$.
\end{proposition}

The proposition also covers implementations that retain unmeasured quantum registers between estimator stages.  Those registers are part of the branch operator in \cref{lem:adaptive-polynomial}.

\section{Statement and Proof of the Estimator-Replacement Lemma}
\label{app:qmc2-ko-replacement}

In \cref{alg:qucbko}, the accuracy requested for an arm is halved at each completed refinement of that arm. We use the following notion of a precision schedule.
\begin{definition}[Geometric precision schedule]\label{def:geometric}
A sequence of estimation calls $\{(\varepsilon_k,\delta_k)\}_{k\ge1}$ has a \emph{geometric precision schedule} if $\varepsilon_{k+1}\le\gamma\varepsilon_k$ for some fixed $\gamma\in(0,1)$ and $\sum_k\delta_k<\infty$. The second condition holds automatically over a finite horizon, where only finitely many calls are made.
\end{definition}

The next lemma compares the query budgets of the two estimators and records what the comparison means for a regret proof. Write
\[
g(u):=\log^{3/2}(e+u)\,\log\log(e^e+u),\qquad u\ge0,
\]
for the overhead factor of $\QMCtwo$. It is nondecreasing and satisfies $g\ge1$. We may take $C_2\ge C_{\KO}\ge1$ for these sufficient budgets. The two executions need not make the same requests.
\begin{lemma}[Estimator replacement]\label{lem:qmc2-ko-replacement}
There are universal constants $C_2,C_{\KO}>0$ for which the integer budgets
\[
B_2(\varepsilon,\delta):=\left\lceil C_2\max\!\left\{1,\frac{\sigma}{\varepsilon}\right\}g\!\left(\frac{\sigma}{\varepsilon}\right)\log\frac e\delta\right\rceil,
\qquad
B_{\KO}(\varepsilon,\delta):=\left\lceil C_{\KO}\max\!\left\{1,\frac{\sigma}{\varepsilon}\right\}\log\frac e\delta\right\rceil
\]
suffice for $\QMCtwo$ and $\QMCKO$, respectively. For any finite sequence of requests $(\varepsilon_k,\delta_k)$ in which every $\QMCKO$ call fits within a $T$-query horizon,
\[
\sum_k B_2(\varepsilon_k,\delta_k)
\le O\!\bigl(g(cT)\bigr)\sum_k B_{\KO}(\varepsilon_k,\delta_k)
\]
for a universal constant $c>0$, so the overhead is $O(\log^{3/2}(eT)\log\log(e^e+T))$. If a geometric per-arm $\QUCB$ schedule with $\delta_k=1/(2T)$ completes a call with $\sigma/\varepsilon_k=\Theta(T/\log(eT))$, the budget ratio at that call is $\Theta(\log^{3/2}(eT)\log\log(e^e+T))$. A deterministic regret inequality valid for every successful transcript and every admissible sequence of costs applies to each estimator with its own costs. The call count, horizon truncation and failure bound must be checked separately for each choice.
\end{lemma}

\begin{proof}
We begin with the last claim. Let $\mathsf{Alg}$ use an estimator $E$ and let $\mathsf{Alg}'$ use $E'$ in the same controller. For each of them, let $\mathcal E := \bigcap_k\{|\hat\mu_k-\mu(x_k)|\le \varepsilon_k\}$ be the event that every call along its own adaptive execution succeeds. Conditional on the history before each fresh call, its failure probability is at most the chosen $\delta_k$. Summing over reached calls and averaging gives $\Pr(\mathcal E^c)\le\E[\sum_{k\ \mathrm{called}}\delta_k]$. A deterministic regret argument that assumes only these inequalities therefore applies to each algorithm separately. The two executions may produce different estimates, actions, and requested accuracies, and no coupling between them is needed.

The KO budget is the median-boosted cost of~\Cref{cor:qmcko}. The $\QMCtwo$ budget is the cost of the bounded-variance mean estimator of \citet{Montanaro2015} boosted to confidence $1-\delta$, which is the per-call cost recorded in \citet[Lemma~1]{Wan2022}. For all $\varepsilon>0$, use internal accuracy $\varepsilon'=\min\{\varepsilon/2,\sigma\}$ before boosting. This ensures strict accuracy and lies in the range $\varepsilon'<4\sigma$. Since $\sigma/\varepsilon'=\max\{2u,1\}$ for $u=\sigma/\varepsilon$, both $\max\{1,u\}$ and $g(u)$ change by at most constant factors. We write both budgets with explicit ceilings, so that the comparison below is between two concrete numbers rather than between asymptotic expressions.

Set $u_k=\sigma/\varepsilon_k$, $a_k=\max\{1,u_k\}$, and $L_k=\log(e/\delta_k)\ge1$. Since $a_k,L_k,g(u_k)\ge1$, the ceilings change each budget by at most a constant factor, so there are universal constants $c_0,c_1>0$ such that
\[
B_2(\varepsilon_k,\delta_k)
\le c_0 a_k g(u_k)L_k
\le c_1 g(u_k)B_{\KO}(\varepsilon_k,\delta_k).
\]
If the KO call is completed, then $B_{\KO}(\varepsilon_k,\delta_k)\le T$, and the lower bound $B_{\KO}\ge C_{\KO}a_kL_k$ gives $u_k=O(T)$. Since $g$ is nondecreasing,
\begin{equation}\label{eq:total-ratio}
\sum_k B_2(\varepsilon_k,\delta_k)
\le c_1g(cT)\sum_k B_{\KO}(\varepsilon_k,\delta_k)
=O\!\left(\log^{3/2}(eT)\log\log(e^e+T)\right)
\sum_k B_{\KO}(\varepsilon_k,\delta_k).
\end{equation}
This comparison uses no geometric structure, so it applies both to the $\QUCB$ accuracy grid and to the generally nongeometric $\QLinUCB$ requests. Conversely, $B_2\ge C_2a_kg(u_k)L_k$ and $B_{\KO}\le(C_{\KO}+1)a_kL_k$, so $B_2/B_{\KO}=\Theta(g(u_k))$ for every request. At $\delta_k=1/(2T)$ and $u_k=\Theta(T/\log(eT))$, this is $\Theta(\log^{3/2}(eT)\log\log(e^e+T))$.
\end{proof}

For the two controllers below, the proofs check the horizon and failure bounds with the new costs. The estimator $\QMCKO$ requires only the bounded-variance assumption (\Cref{ass:var}).

The same comparison gives the bounded-variance $\QMCtwo$ baselines in \cref{tab:summary}.
\begin{corollary}[Bounded-variance $\QMCtwo$ baselines]
\label{cor:qmc2-baselines}
Instantiate \cref{alg:qucbko} and \cref{alg:qlinucbko} with $\QMCtwo$ in place of $\QMCKO$, keeping every accuracy and confidence parameter unchanged.  Then, with the same choices of $\delta$ as in \cref{thm:qmab,thm:qslb},
\[
    \E[R(T)]=\widetilde O\!\left(n(\sigma+1)\log^{5/2}T\right)
    \qquad\text{and}\qquad
    \E[R(T)]=\widetilde O\!\left((\sigma+1)d^2\log^{4}T\right),
\]
where $\widetilde O$ suppresses one factor of $\log\log T$.
\end{corollary}

\begin{proof}
Analyze each instantiation on its own all-success event. The UCB selection inequalities and the LinUCB confidence-ellipsoid argument use only $|\hat\mu_k-\mu(x_k)|\le\varepsilon_k$, so they hold trajectory by trajectory for either estimator. For $\QMCtwo$, multiply each unrounded stage budget, including initialization, by $g(u_k)$ before taking the ceiling, choosing the fixed constants large enough for \cref{lem:qmc2-ko-replacement}. In particular, retain the factor $(\sigma+1)/\varepsilon_k$ in \cref{alg:qlinucbko}. Since $g\ge1$, the same upper bounds on the numbers of completed calls apply. If $u_k\le T$, the charged length is at most $O(g(T))$ times the corresponding KO budget. If $u_k>T$, the stage cannot fit and the tail costs at most $T<u_k$, already bounded by the corresponding KO budget. The initialization fallback costs at most the enlarged initialization budget, with $g(1)=O(1)$. Repeating the deterministic calculations of \cref{app:qmab-proof,app:qslb-proof} with this larger stage cost therefore multiplies their good-event bounds by the same factor, and their union bounds control the failure events as before. Applying the factor to $O(n(\sigma+1)\log T)$ and $O((\sigma+1)d^2\log^{5/2}T)$ gives the two baselines.
\end{proof}

\citet{Wan2022} also state bounded-variance bounds for $\QMCtwo$, of order $n\sigma\log^{5/2}T\log\log T$ for QMAB and $\sigma d^2\log^{4}(\sigma LT)\log\log(\sigma LT)$ for QSLB (Theorems~2 and~4 of their full version). \Cref{cor:qmc2-baselines} proves bounds of the same order (for fixed positive $\sigma,L$) for \cref{alg:qucbko,alg:qlinucbko} run with $\QMCtwo$, using stage budgets sufficient for \cref{lem:qmc2-ko-replacement}. These bounds carry $\sigma+1$ in place of $\sigma$, because the per-arm initialization and the enlarged linear stage budgets matter when $\sigma$ is small. They are the bounded-variance rows of \cref{tab:summary} and the baselines against which our improvement is measured.

\section{Algorithm and Proof of the QMAB Upper Bound}
\label{app:qmab-proof}

\begin{algorithm}[ht]
\caption{$\mathrm{QUCB}_{\mathrm{KO}}(\delta)$}
\label{alg:qucbko}
\begin{algorithmic}[1]
\Statex \textbf{Parameters:} failure probability $\delta$; fixed constant $C\ge\max\{1,C_{\mathrm{KO}}\}$
\State $N_0\gets \lceil C\log(e/\delta)\rceil$
\If{$nN_0>T$}
  \State Assign all $T$ queries to an arbitrary arm and halt
\EndIf
\For{$i=1,\ldots,n$}
  \State $r_i\gets \sigma$
  \State $N_i\gets N_0$
  \State Use $N_i$ queries to arm $i$ to run one call
  $\QMCKO(\OO_i,r_i,\delta)$ and obtain $\hat\mu(i)$
\EndFor
\For{each stage $s=1,2,\ldots$ while queries remain}
  \State $i_s\gets \arg\max_i\{\hat\mu(i)+r_i\}$
  \State $r_{i_s}\gets r_{i_s}/2$
  \State $N_{i_s}\gets \lceil C\sigma\log(e/\delta)/r_{i_s}\rceil$
  \Statex \hspace{\algorithmicindent}\algorithmicif\ $N_{i_s}$ exceeds the remaining budget, assign all remaining queries to arm $i_s$ and halt
  \State Use $N_{i_s}$ queries to arm $i_s$ to run one call
  $\QMCKO(\OO_{i_s},r_{i_s},\delta)$ and update $\hat\mu(i_s)$
\EndFor
\end{algorithmic}
\end{algorithm}

\Cref{alg:qucbko} uses the QUCB controller of \citet{Wan2022} with $\QMCKO$, a fallback if initialization does not fit, and an explicit rule for the remaining queries.

Throughout \cref{app:qmab-proof,app:qslb-proof} the index $s$ counts \emph{stages}, not rounds; one stage of $N_s$ queries occupies $N_s$ bandit rounds.

Since \Cref{def:arm-wise-model} charges exactly $T$ calls, the residual queries left after the last complete stage are assigned to the action currently selected by the optimistic rule. The proof below includes this tail explicitly. The same padding adds less than one stage to \cref{alg:qlinucbko}, which its big-$O$ bound absorbs.

\begin{proof}[Proof of~\Cref{thm:qmab}]
For $n=1$ the regret is zero. If $nN_0>T$ and $n\ge2$, the fallback has $R(T)\le T<nN_0\le n(C+1)\log(e/\delta)$, within the stated bound since $n\le2(n-1)$. Assume henceforth that initialization fits.

For each arm $i$, let $K_i$ be the number of post-initialization calls on arm $i$. For $k=0,\ldots,K_i$, including initialization at $k=0$, the radius is $r_i^{(k)}=\sigma/2^k$ and the query count satisfies
\[
  C2^k\log(e/\delta)\;\le\;N_i^{(k)}=\left\lceil C2^k\log(e/\delta)\right\rceil\;\le\;(C+1)2^k\log(e/\delta),
\]
where $2^k\log(e/\delta)\ge1$. Using the lower bound and the horizon gives
\[
  nC\log(e/\delta) + \sum_{i=1}^n\sum_{k=1}^{K_i} C2^k\log(e/\delta) \;\le\; T,
\]
equivalently, $nC\log(e/\delta) + \sum_{i=1}^n (2^{K_i+1}-2)C\log(e/\delta) \le T$. By Jensen's inequality, $\sum_{i=1}^n 2^{K_i+1} \ge n\,2^{1+\frac1n\sum_i K_i}$. Dividing the previous inequality by $C\log(e/\delta)$ gives $\sum_{i=1}^n2^{K_i+1}\le T/(C\log(e/\delta))+n$, so $2^{1+\frac1n\sum_iK_i}\le T/(nC\log(e/\delta))+1$. Taking $\log_2$ and multiplying by $n$, the total number of estimator calls satisfies
\begin{equation}\label{eq:qucbko-callcount}
  M_{\mathrm{calls}} \;:=\; n+\sum_{i=1}^n K_i \;\le\; n\log_2\!\left(\frac{T}{nC\log(e/\delta)}+1\right) \;=\; n\bar K,
\end{equation}
with $\bar K$ as in \Cref{thm:qmab}.

Let $\mathcal E$ be the event that every estimator call succeeds: $\mathcal E := \bigcap_{(i,k)}\{|\hat\mu^{(k)}(i)-\mu(i)|\le r_i^{(k)}\}$. Each fresh call fails with conditional probability at most $\delta$ given its prior history. Summing over calls and using~\eqref{eq:qucbko-callcount} gives
\begin{equation}\label{eq:qucbko-good-event}
  \Pr(\mathcal E^c) \;\le\; \E[M_{\mathrm{calls}}]\delta \;\le\; n\bar K\delta.
\end{equation}

We now condition on $\mathcal E$. Suppose a suboptimal arm $i\ne i^\star$ is selected in some stage, and let $r_i^{\mathrm{pre}}$ be its radius before the halving update in that stage. The UCB rule gives $\hat\mu(i)+r_i^{\mathrm{pre}} \ge \hat\mu(i^\star)+r_{i^\star}^{\mathrm{pre}}$. On $\mathcal E$, $\mu(i^\star) \le \hat\mu(i^\star)+r_{i^\star}^{\mathrm{pre}}$ and $\hat\mu(i) \le \mu(i)+r_i^{\mathrm{pre}}$. Hence
\begin{equation}\label{eq:qucbko-gap-stage}
  \Delta_i \;:=\; \mu(i^\star)-\mu(i) \;\le\; 2r_i^{\mathrm{pre}}.
\end{equation}
Write $R(T;i)$ for the regret from queries to arm $i$. Let $L_i$ be the number of residual tail queries assigned to arm $i$; at most one $L_i$ is nonzero, and $L_i<N_i^{(K_i+1)}$. If $L_i=0$ and $K_i\ge1$, applying~\eqref{eq:qucbko-gap-stage} to the last completed stage gives $\Delta_i \le 4\sigma/2^{K_i}$. Thus
\begin{equation}\label{eq:qucbko-per-arm-positive}
  R(T;i) \;\le\; \sum_{k=0}^{K_i} N_i^{(k)}\Delta_i \;\le\; \sum_{k=0}^{K_i} (C+1)2^k\log(e/\delta)\cdot\frac{4\sigma}{2^{K_i}} \;\le\; 8(C+1)\sigma\log(e/\delta).
\end{equation}
If $L_i>0$, the current optimistic selection gives the stronger bound $\Delta_i\le2\sigma/2^{K_i}$. Since $L_i<N_i^{(K_i+1)}\le(C+1)2^{K_i+1}\log(e/\delta)$,
\[
  R(T;i)
  \le \Delta_i\!\left(\sum_{k=0}^{K_i}N_i^{(k)}+L_i\right)
  < 8(C+1)\sigma\log(e/\delta).
\]
Finally, if $K_i=L_i=0$, arm $i$ is played only during initialization. Since mean rewards lie in $[0,1]$, $\Delta_i\le1$, and hence
\begin{equation}\label{eq:qucbko-per-arm-zero}
  R(T;i) \;\le\; N_i^{(0)}\Delta_i \;\le\; (C+1)\log(e/\delta).
\end{equation}
Combining~\eqref{eq:qucbko-per-arm-positive}, the tail bound and~\eqref{eq:qucbko-per-arm-zero}, $R(T;i) \le 8(C+1)(\sigma+1)\log(e/\delta)$ for every $i\ne i^\star$. Summing over all suboptimal arms gives, on $\mathcal E$,
\[
  R(T) \;=\; \sum_{i\ne i^\star}R(T;i) \;\le\; 8(n-1)(C+1)(\sigma+1)\log(e/\delta).
\]
Together with~\eqref{eq:qucbko-good-event}, this proves the high-probability statement.

For the expected-regret bound, set $\delta=1/(2T)$. Since $\mu(x)\in[0,1]$ for every action, the regret on $\mathcal E^c$ is at most $T$. Therefore
\begin{align*}
  \E[R(T)]
  &\le 8(n-1)(C+1)(\sigma+1)\log(2eT) + T\Pr(\mathcal E^c) \\
  &\le 8(n-1)(C+1)(\sigma+1)\log(2eT)
      + \frac n2\log_2\!\left(\frac{T}{nC\log(2eT)}+1\right) \\
  &= O\!\left(n(\sigma+1)\log(eT)\right).
\end{align*}
The choice $\delta=1/(2T)$ is valid for every $T\ge1$.

The two special cases stated in \Cref{thm:qmab}, $\sigma=\Omega(1)$ and $\sigma=1/2$, follow by substitution. This proves~\Cref{thm:qmab}.
\end{proof}

\section{Algorithm and Proof of the QSLB Upper Bound}
\label{app:qslb-proof}

\begin{algorithm}[ht]
\caption{$\mathrm{QLinUCB}_{\mathrm{KO}}(\delta)$}
\label{alg:qlinucbko}
\begin{algorithmic}[1]
\Statex \textbf{Parameters:} failure probability $\delta$; fixed $C\ge\max\{1,C_{\mathrm{KO}}\}\max\{1,L/\sqrt\lambda\}$ and regularizer $\lambda>0$
\State $V_0\gets \lambda I_d$, $\hat\theta_0\gets 0\in\R^d$, and
\[
  M\gets \max\!\left\{1,\left\lceil d\log_2\!\left(\frac{L^2T^2}{d\lambda}+1\right)\right\rceil\right\},
  \qquad
  \ell\gets \log\!\left(\frac{eM}{\delta}\right).
\]
\For{each stage $s=1,2,\ldots$ while queries remain}
  \State $\mathcal C_{s-1}\gets
  \{\theta\in\R^d:\|\theta-\hat\theta_{s-1}\|_{V_{s-1}}
  \le \lambda^{1/2}S+\sqrt{d(s-1)}\}$
  \State $(x_s,\tilde\theta_s)\gets
  \arg\max_{(x,\theta)\in\mathcal A\times\mathcal C_{s-1}}x^\top\theta$
  \If{$x_s=0$}
    \State Assign all residual queries to action $0$ and halt
  \EndIf
  \State $\varepsilon_s\gets \|x_s\|_{V_{s-1}^{-1}}$
  \State $N_s\gets \left\lceil C(\sigma+1)\ell/\varepsilon_s\right\rceil$
  \Statex \hspace{\algorithmicindent}\algorithmicif\ $N_s$ exceeds the remaining budget, assign all remaining queries to action $x_s$ and halt
  \State Use $N_s$ queries assigned to action $x_s$ to run one call
  $\QMCKO(\OO_{x_s},\varepsilon_s,\delta/M)$ and obtain $y_s$
  estimating $x_s^\top\theta^\star$
  \State $V_s\gets V_{s-1}+\varepsilon_s^{-2}x_sx_s^\top$
  \State $X_s\gets (x_1,\ldots,x_s)^\top$, $Y_s\gets (y_1,\ldots,y_s)^\top$,
  $W_s\gets \mathrm{diag}(\varepsilon_1^{-2},\ldots,\varepsilon_s^{-2})$
  \State $\hat\theta_s\gets V_s^{-1}X_s^\top W_sY_s$
\EndFor
\end{algorithmic}
\end{algorithm}

\Cref{alg:qlinucbko} adapts the QLinUCB controller of \citet{Wan2022} to $\QMCKO$. We retain the weighted least-squares update and account explicitly for stages that do not fit within the horizon.
We use the slightly enlarged budget
\[
  N_s=\left\lceil \frac{C(\sigma+1)\ell}{\varepsilon_s}\right\rceil,
  \qquad
  \ell=\log\!\left(\frac{eM}{\delta}\right),
\]
so that the stage-count argument holds uniformly, including when $\sigma$ is small. This budget produces the factor $(\sigma+1)$ in~\Cref{thm:qslb}. 
The logarithm $\ell$ differs from $\log(M/\delta)$ only by an additive constant, which the asymptotic statement absorbs.

\begin{proof}[Proof of~\Cref{thm:qslb}]
Let
\[
  A:=C(\sigma+1)\ell.
\]
If $L=0$, every action is zero and regret vanishes. Otherwise, for $x_s\ne0$, we have $\varepsilon_s\le L/\sqrt\lambda$ since $V_{s-1}\succeq\lambda I_d$. Thus $A\ge1$ and $A/\varepsilon_s\ge C_{\mathrm{KO}}\max\{1,\sigma/\varepsilon_s\}\ell$ by the choice of $C$.
Since $A/\varepsilon_s\ge1$, the ceiling increases this quantity by at most a factor of two, so we write $N_s=\Theta(A/\varepsilon_s)$ throughout the regret calculation and use $N_s\ge A/\varepsilon_s$ in the stage-count argument.

We first bound the number of stages. 
By the matrix determinant lemma and the definition $\varepsilon_s=\|x_s\|_{V_{s-1}^{-1}}$,
\[
  \det(V_s)
  =
  \det\!\left(V_{s-1}+\varepsilon_s^{-2}x_sx_s^\top\right)
  =
  \det(V_{s-1})
  \left(1+\varepsilon_s^{-2}\|x_s\|_{V_{s-1}^{-1}}^2\right)
  =
  2\det(V_{s-1}).
\]
Thus, after $m'$ completed stages,
\[
  \det(V_{m'})=2^{m'}\lambda^d.
\]
On the other hand, since $\|x_s\|_2\le L$,
\[
  \Tr(V_{m'})
  =
  d\lambda+\sum_{s=1}^{m'}\varepsilon_s^{-2}\|x_s\|_2^2
  \le
  d\lambda+L^2\sum_{s=1}^{m'}\varepsilon_s^{-2}.
\]
By AM--GM applied to the eigenvalues of $V_{m'}$,
\[
  \frac{\Tr(V_{m'})}{d}
  \ge
  \det(V_{m'})^{1/d}
  =
  \lambda 2^{m'/d}.
\]
Therefore,
\[
  \sum_{s=1}^{m'}\varepsilon_s^{-2}
  \ge
  \frac{d\lambda}{L^2}\left(2^{m'/d}-1\right).
\]
The first $m'$ stages use at least
\[
  \sum_{s=1}^{m'}N_s
  \ge
  A\sum_{s=1}^{m'}\varepsilon_s^{-1}
  \ge
  A\left(\sum_{s=1}^{m'}\varepsilon_s^{-2}\right)^{1/2}
  \ge
  \frac{A}{L}\sqrt{d\lambda\left(2^{m'/d}-1\right)}
\]
queries. 
Thus, if the algorithm has completed $m'$ stages before termination, then this quantity is at most $T$, so
\[
  2^{m'/d}
  \le
  \frac{L^2T^2}{d\lambda A^2}+1
  \le
  \frac{L^2T^2}{d\lambda}+1,
\]
where the last inequality uses $A\ge 1$. 
Taking $\log_2$ of both sides, the number of completed stages is at most
\begin{equation}\label{eq:qslb-stage-count}
  m'\;\le\;M\;=\;\max\!\left\{1,\left\lceil d\log_2\!\left(\frac{L^2T^2}{d\lambda}+1\right)\right\rceil\right\}.
\end{equation}
The logarithm is to base $2$ because the determinant doubles at every stage. This matters for the union bound: the algorithm assigns failure probability $\delta/M$ to each call, so $M$ must be an integer upper bound on the number of stages.

For each stage $s$, the call
$\QMCKO(\OO_{x_s},\varepsilon_s,\delta/M)$ returns $y_s$ satisfying
\[
  |y_s-x_s^\top\theta^\star|\le \varepsilon_s
\]
with failure probability at most $\delta/M$ conditional on the history before the fresh call.
By~\eqref{eq:qslb-stage-count} and a union bound, with probability at least $1-\delta$ this accuracy event holds for every completed estimator call. 
Let $\mathcal E$ denote this event. Every completed estimator stage has $x_s\ne0$, since the algorithm halts otherwise, so $\varepsilon_s>0$ and the weights below are well defined.

We next show that on $\mathcal E$, $\theta^\star\in\mathcal C_s$ for every completed stage $s$.
Since
\[
  V_s=\lambda I_d+X_s^\top W_sX_s,
  \qquad
  \hat\theta_s=V_s^{-1}X_s^\top W_sY_s,
\]
we have
\[
  \theta^\star-\hat\theta_s
  =
  V_s^{-1}V_s\theta^\star
  -
  V_s^{-1}X_s^\top W_sY_s
  =
  \lambda V_s^{-1}\theta^\star
  +
  V_s^{-1}X_s^\top W_s(X_s\theta^\star-Y_s).
\]
Therefore,
\begin{equation}\label{eq:qslb-conf-start}
  \|\theta^\star-\hat\theta_s\|_{V_s}
  \le
  \lambda\|\theta^\star\|_{V_s^{-1}}
  +
  \|X_s^\top W_s(X_s\theta^\star-Y_s)\|_{V_s^{-1}}.
\end{equation}
The first term is bounded by
\[
  \lambda\|\theta^\star\|_{V_s^{-1}}
  \le
  \lambda^{1/2}\|\theta^\star\|_2
  \le
  \lambda^{1/2}S.
\]
For the second term, define
\[
  \Gamma_s:=W_s^{1/2}(X_s\theta^\star-Y_s).
\]
On $\mathcal E$, every coordinate of $\Gamma_s$ has magnitude at most $1$, so $\|\Gamma_s\|_2\le \sqrt{s}$. 
Moreover,
\[
  \|X_s^\top W_s(X_s\theta^\star-Y_s)\|_{V_s^{-1}}^2
  =
  \Gamma_s^\top W_s^{1/2}X_sV_s^{-1}X_s^\top W_s^{1/2}\Gamma_s.
\]
The middle matrix is positive semidefinite, and its operator norm is at most its trace:
\begin{align*}
  \left\|W_s^{1/2}X_sV_s^{-1}X_s^\top W_s^{1/2}\right\|_{\mathrm{op}}
  &\le
  \Tr\!\left(W_s^{1/2}X_sV_s^{-1}X_s^\top W_s^{1/2}\right) \\
  &=
  \Tr(V_s^{-1}X_s^\top W_sX_s) \\
  &=
  \Tr(I_d-\lambda V_s^{-1}) \\
  &\le d.
\end{align*}
Thus the second term in~\eqref{eq:qslb-conf-start} is at most $\sqrt{ds}$, and hence
\[
  \|\theta^\star-\hat\theta_s\|_{V_s}
  \le
  \lambda^{1/2}S+\sqrt{ds}.
\]
Therefore $\theta^\star\in\mathcal C_s$ for every completed stage $s$ on $\mathcal E$.

Also $\theta^\star\in\mathcal C_0$ by $\|\theta^\star\|_2\le S$. Now fix a stage $s$ with $x_s\ne0$. 
Because $\theta^\star\in\mathcal C_{s-1}$ and $(x_s,\tilde\theta_s)$ maximizes $x^\top\theta$ over $\mathcal A\times\mathcal C_{s-1}$,
\[
  (x^\star)^\top\theta^\star
  \le
  x_s^\top\tilde\theta_s.
\]
Therefore,
\begin{align*}
  (x^\star-x_s)^\top\theta^\star
  &\le
  x_s^\top(\tilde\theta_s-\theta^\star) \\
  &\le
  \|x_s\|_{V_{s-1}^{-1}}
  \|\tilde\theta_s-\theta^\star\|_{V_{s-1}} \\
  &\le
  \varepsilon_s
  \left(
    \|\tilde\theta_s-\hat\theta_{s-1}\|_{V_{s-1}}
    +
    \|\hat\theta_{s-1}-\theta^\star\|_{V_{s-1}}
  \right) \\
  &\le
  2\varepsilon_s
  \left(\lambda^{1/2}S+\sqrt{d(s-1)}\right).
\end{align*}
Multiplying by the stage length $N_s=\Theta(A/\varepsilon_s)$ cancels $\varepsilon_s$, so the regret incurred in stage $s$ is bounded by
\[
  R_s
  \le
  O\!\left(
    (\sigma+1)
    \left(\lambda^{1/2}S+\sqrt{d(s-1)}\right)
    \ell
  \right).
\]
If the algorithm halts because $x_s=0$, the joint maximization has value zero. Since $\theta^\star\in\mathcal C_{s-1}$ on $\mathcal E$, the pair $(x^\star,\theta^\star)$ is feasible, so $(x^\star)^\top\theta^\star\le0$. All means lie in $[0,1]$, so the optimal mean is zero and the remaining queries incur no regret.

After the last completed stage, let $q_{\rm tail}$ be the number of residual queries and let $x_{\rm tail}$ be the current optimistic action. For $x_{\rm tail}\ne0$, let $\Delta_{\rm tail}=(x^\star-x_{\rm tail})^\top\theta^\star$ and let $\varepsilon_{\rm tail},N_{\rm tail}$ be the proposed precision and budget. The same argument gives
\[
  \Delta_{\rm tail}
  \le 2\varepsilon_{\rm tail}
  \left(\lambda^{1/2}S+\sqrt{dm'}\right),
  \qquad
  q_{\rm tail}<N_{\rm tail}=O(A/\varepsilon_{\rm tail}).
\]
Thus the tail contributes at most one additional stage term. If $x_{\rm tail}=0$, the argument above shows that its tail regret is zero. Summing over at most $M$ completed stages and this possible tail, and using $\sum_{s=1}^{M+1}\sqrt{s-1}\le (M+1)^{3/2}$, gives
\begin{align*}
  R(T)
  &\le
  O\!\left(
    (\sigma+1)\ell
    \sum_{s=1}^{M+1}
    \left(\lambda^{1/2}S+\sqrt{d(s-1)}\right)
  \right) \\
  &=
  O\!\left(
    (\sigma+1)
    \left(\lambda^{1/2}S\,(M+1)+\sqrt d\,(M+1)^{3/2}\right)
    \ell
  \right).
\end{align*}
With $\iota=\log(1+L^2T^2/(d\lambda))$ as in \Cref{sec:qslb-upper}, the definition of $M$ gives $M\le1+d\iota/\log2$. Since $d\iota\ge\log(1+L^2T^2/\lambda)\ge\log(1+L^2/\lambda)>0$ by Bernoulli's inequality, $M+1=O(d\iota)$ uniformly in $d$. Substitution gives
\[
  R(T)
  =
  O\Bigl((\sigma+1)\,d^2\,\iota^{3/2}\log\frac{eM}{\delta}\Bigr).
\]
This proves the high-probability statement.

For the expected-regret bound, set $\delta=1/(2T)$. Then $\ell=\log(2eMT)=O(\log(eT))$ since $\log(1+x)\le x$ gives $M\le1+L^2T^2/(\lambda\log2)$, and the contribution on $\mathcal E$ is
\[
  O\!\left((\sigma+1)d^2\log^{5/2}(eT)\right).
\]
On $\mathcal E^c$, the per-round regret is bounded by
\[
  |(x_1-x_2)^\top\theta^\star|
  \le
  \|x_1-x_2\|_2\|\theta^\star\|_2
  \le
  2LS,
\]
so
\[
  \E[R(T)\mathbf 1_{\mathcal E^c}]
  \le
  2LST\Pr(\mathcal E^c)
  \le
  2LST\cdot \frac{1}{2T}
  =
  LS,
\]
which is absorbed by the good-event term. 
Therefore
\[
  \E[R(T)]
  =
  O\!\left((\sigma+1)d^2\log^{5/2}(eT)\right).
\]
This proves~\Cref{thm:qslb}.
\end{proof}

\section{Experimental Details}
\label{app:exp-details}

This appendix gives the protocol for \Cref{fig:regret}. The labels
KO and QMC$_2$ refer to the query budgets associated with $\QMCKO$
and $\QMCtwo$, respectively. They correspond to
$\mathrm{QUCB}_{\mathrm{KO}}$ versus $\mathrm{QUCB}_{2}$ in
\Cref{fig:regret-qmab} and $\mathrm{QLinUCB}_{\mathrm{KO}}$ versus
$\mathrm{QLinUCB}_{2}$ in \Cref{fig:regret-qslb}, using the common
controllers described below. \Cref{tab:experimental-parameters}
collects the parameters.

\begin{table}[ht]
\centering
\small
\caption{Parameters of the experiments in \Cref{fig:regret}.}
\label{tab:experimental-parameters}
\begin{tabular}{@{}lll@{}}
\toprule
Setting & Quantity & Value \\
\midrule
Both & Standard deviation bound, confidence
    & $\sigma=0.5$, $\delta=10^{-4}$ \\
Both & Budget coefficients
    & $c_{\mathrm{KO}}=c_2=1$ \\
Both & Horizons
    & $T\in\{10^5,10^6,\ldots,10^{10}\}$ \\
Both & Trials and seeds
    & $100$ trials; trial $j$ uses seed $123+1000003j$ \\
Both & Output model
    & $\widehat\mu_s=\mu(x_s)+\varepsilon_sU_s$,
      $U_s\sim\operatorname{Unif}[-1,1)$ \\
Both & Bootstrap
    & $2000$ paired resamples, seed $20261006$ \\
QMAB & Arm means
    & $0.5-\Delta$ and $0.5$,
      $\Delta\in\{10^{-4},3\times10^{-4},10^{-3}\}$ \\
QMAB & Initial radii
    & $r_i=\sigma$ \\
QSLB & Actions and dimensions
    & $K=50$, $d\in\{2,3,4\}$ \\
QSLB & Suboptimality gaps
    & $\Delta_a=10^{-4}\cdot100^{(a-1)/48}$, $a=1,\ldots,49$ \\
QSLB & Regularization and norm bounds
    & $\lambda=L=S=1$ \\
QSLB & Per-call confidence parameter
    & $\delta/M(T)$ \\
\bottomrule
\end{tabular}
\end{table}

\subsection{Shared Settings and Normalized Budgets}

We use $\sigma=0.5$, $\delta=10^{-4}$, and
$T\in\{10^5,10^6,\ldots,10^{10}\}$. There are $100$ paired trials
for each instance and horizon. The mean rewards are compatible
with Bernoulli distributions and the variance bound
$\sigma^2=1/4$. The simulations generate prescribed mean estimates
from these means; they do not sample reward distributions or
quantum measurement laws.

Let $u=\sigma/\varepsilon$ and
\[
    g(u)=\log^{3/2}(e+u)\log\log(e^e+u),
\]
where $\log$ denotes the natural logarithm. The normalized budgets
for QMAB are
\begin{align}
    B_{\mathrm{KO}}(\varepsilon,\delta)
    &=\max\left\{1,
      \left\lceil c_{\mathrm{KO}}\max\{1,u\}
      \log\frac{e}{\delta}\right\rceil\right\},
      \label{eq:exp-ko-budget}\\
    B_2(\varepsilon,\delta)
    &=\max\left\{1,
      \left\lceil c_2\max\{1,u\}g(u)
      \log\frac{e}{\delta}\right\rceil\right\}.
      \label{eq:exp-qmc2-budget}
\end{align}
We set $c_{\mathrm{KO}}=c_2=1$. These coefficients define a
comparison scale; they are not certified values of the sufficient
constants in the estimator theorems. Consequently, $T$ is a
normalized query horizon. Each charged unit
is assigned to the selected action according to the query-based
regret convention of \Cref{sec:prelim}.

Ignoring ceilings,
$B_2/B_{\mathrm{KO}}=(c_2/c_{\mathrm{KO}})g(u)$; the same relation
holds for the QSLB budgets below. Over completed calls in the
primary QMAB and QSLB runs at $T=10^{10}$, the requested precisions
satisfy $u\in[0.5,2^{28}]$, so $g(u)$ lies between approximately
$1.28$ and $253.6$. At precision $u$, the KO budget is therefore
smaller only when $c_{\mathrm{KO}}/c_2<g(u)$.

\subsection{Prescribed Outputs and Trial Pairing}

For a call requesting accuracy $\varepsilon_s$ on action $x_s$,
the primary output model is
\[
    \widehat\mu_s=\mu(x_s)+\varepsilon_s U_s,
    \qquad U_s\sim\operatorname{Unif}[-1,1).
\]
This specifies a bounded-error surrogate in real arithmetic. It is
not the conditional output distribution of either quantum estimator.
The implementation generates $U_s$ on a $53$-bit uniform grid using
keyed pseudorandom values. Estimator failures are not drawn, and
$\delta$ enters through the prescribed budgets and confidence
allocation. The sample mean regret therefore averages over the
synthetic outputs and tie breaking.

Trial $j\in\{0,\ldots,99\}$ uses seed $123+1000003j$.
Random values are keyed by the master seed, trial, instance,
logical call or stage, and selected action. The primary key omits
the method, so matched calls receive the same $U_s$. Tie breaking
also uses a shared key. The two versions consequently have
identical controller states on their common completed-call prefix,
although the different budgets can produce different numbers of
completed calls and different tail actions at the same horizon.
The runner checks this prefix agreement.

Two additional output models are evaluated using the same
parameters: zero error, $U_s=0$, and independent uniform errors,
whose keys include the method. Both retain lower KO sample mean regret at
$T=10^{10}$ for every listed instance. Short-horizon ordering can
differ: for the zero-error QMAB instance with $\Delta=10^{-4}$ and
$T=10^5$, the KO and QMC$_2$ sample mean regrets are approximately $4.182$ and
$3.530$. Thus, the protocol does not imply pointwise regret
dominance for every output model and horizon.

\subsection{QMAB Instances and Controller}

\Cref{fig:regret-qmab} uses two arms with means $\mu(1)=0.5-\Delta$ and
$\mu(2)=0.5$, where
$\Delta\in\{10^{-4},3\times10^{-4},10^{-3}\}$.
Each unit assigned to arm $1$ incurs regret $\Delta$.
Both versions initialize each radius at $r_i=\sigma$ and obtain
one estimate per arm at accuracy $\sigma$ and confidence parameter
$\delta$. They then select an arm maximizing
$\widehat\mu(i)+r_i$, request accuracy $r_i/2$, and replace that
arm's estimate and radius after a completed call. Equal optimistic
scores are resolved uniformly among maximizers. The controller
state consists of these estimates and radii; each call receives
a fresh prescribed output.

If the complete two-arm initialization cannot fit, all queries
are assigned to arm $1$ and no initialization output is used.
No such fallback occurs at the displayed horizons. Since the
QMAB controller uses a fixed per-call $\delta$, its trajectory is
generated once up to $10^{10}$ and evaluated at the six horizons.
Direct per-horizon replays check the call counts, tail counts,
and regret.

\subsection{QSLB Instances and Controller}

\Cref{fig:regret-qslb} keeps the number of actions and their ordered gap
spectrum fixed across dimensions $d\in\{2,3,4\}$.
Let $K=50$, $x_0=e_1$, and $\theta^\star=e_1/2$.
For $a=1,\ldots,49$, define
\[
    \Delta_a=
    10^{-4}\left(\frac{10^{-2}}{10^{-4}}\right)^{(a-1)/48},
    \qquad
    x_a=\begin{bmatrix}
        1-2\Delta_a\\
        \sqrt{1-(1-2\Delta_a)^2}\,v_a
    \end{bmatrix},
\]
where $v_a\in\mathbb R^{d-1}$ has unit norm.
Hence $\|x_a\|_2=1$, $\mu(x_a)=0.5-\Delta_a$, and $x_0$
is optimal. To specify the geometry, let
$\omega=\pi(3-\sqrt5)$ and use
\[
    v_a=\begin{cases}
        (-1)^a, & d=2,\\
        (\cos(a\omega),\sin(a\omega))^\top, & d=3,\\
        (\sqrt{1-z_a^2}\cos(a\omega),
         \sqrt{1-z_a^2}\sin(a\omega),z_a)^\top, & d=4,
    \end{cases}
    \qquad z_a=1-\frac{2a-1}{49}.
\]
These are finite action sets with $50$ distinct actions in every
dimension. The dimension sweep therefore changes the geometry
while retaining the same cardinality and gaps. The implementation
stores binary64 approximations of these coordinates and records
the action-norm and realized-mean residuals.

Both controllers use $\lambda=L=S=1$, initialize
$V_0=\lambda I_d$ and $b_0=0$, and set
\[
    M(T)=\max\left\{1,
        \left\lceil d\log_2\left(
        1+\frac{L^2T^2}{d\lambda}\right)\right\rceil\right\},
    \qquad \ell_T=\log\frac{eM(T)}{\delta}.
\]
The integer $M(T)$ is determined by rational comparisons with
powers of two. Every call receives $\delta_s=\delta/M(T)$.
At stage $s$, both versions use the confidence radius of
\Cref{alg:qlinucbko},
\begin{equation}
    \beta_s=\sqrt{\lambda}\,S+\sqrt{d(s-1)},
    \label{eq:experimental-confidence-radius}
\end{equation}
and evaluate all $50$ optimistic scores to choose
\[
    x_s\in\arg\max_{x\in\mathcal A}
    \left\{x^\top\widehat\theta_{s-1}
           +\beta_s\|x\|_{V_{s-1}^{-1}}\right\},
    \qquad
    \varepsilon_s=\|x_s\|_{V_{s-1}^{-1}}.
\]
The analytic unit-action geometry gives an initial tie across
all actions. Subsequent ties are resolved among numerically
equal maximum scores; a near-tie diagnostic does not change
the selected action.

The charged stage budgets are
\begin{align*}
    B_{\mathrm{KO},s}^{\mathrm{lin}}
    &=\max\left\{1,
        \left\lceil c_{\mathrm{KO}}
        \frac{(\sigma+1)\ell_T}{\varepsilon_s}
        \right\rceil\right\},\\
    B_{2,s}^{\mathrm{lin}}
    &=\max\left\{1,
        \left\lceil c_2
        \frac{(\sigma+1)\ell_T}{\varepsilon_s}
        g\left(\frac{\sigma}{\varepsilon_s}\right)
        \right\rceil\right\}.
\end{align*}
Every completed stage adds a weighted observation:
\[
    V_s=V_{s-1}+\varepsilon_s^{-2}x_sx_s^\top,
    \quad
    b_s=b_{s-1}+\varepsilon_s^{-2}x_s\widehat\mu_s,
    \quad
    \widehat\theta_s=V_s^{-1}b_s.
\]
Repeated actions contribute at every completed stage.
The implementation maintains the inverse through the general
Sherman--Morrison update and symmetrizes it after each update.
It records positive definiteness, the determinant-doubling
residual, and the requested-weight residual.
QLinUCB is run separately at each horizon because $M(T)$ and
the confidence allocation depend on $T$; the six plotted points
need not lie on one common trajectory.

\subsection{Regret Within Calls and Horizon Truncation}

Let $q_0=0$, $q_s=\sum_{\tau=1}^s B_\tau$ and
$\Delta(x)=\mu(x^\star)-\mu(x)$. A call assigned to $x_s$
incurs regret at every charged unit. For $0\le m\le B_s$,
\[
    R(q_{s-1}+m)=R(q_{s-1})+m\Delta(x_s).
\]
Thus, regret is piecewise linear within a fixed trajectory,
even though the controller receives an output only at the
end of a call. The simulator stores call lengths and gaps
and computes this contribution without allocating a
per-query array.

Before each call, the full integer budget is compared with
the remaining horizon. If it cannot fit, all remaining units
are assigned to the current optimistic action, the resulting
tail regret is added, and no partial output updates the
controller. With $S_T$ completed calls, this gives
\[
    R(T)=\sum_{s=1}^{S_T}B_s\Delta(x_s)
           +(T-q_{S_T})\Delta(x_{\mathrm{tail}}).
\]
The runner checks that completed-call lengths plus the tail
equal $T$. Trial tables retain the completed-call and tail
contributions separately.

\subsection{Aggregation and Bootstrap Bands}

At each instance and horizon, the plotted marker is the
sample mean of the $100$ trial regrets.
For each of $2000$ bootstrap resamples, we draw $100$ trial
indices with replacement and use the same index list for the
KO and QMC$_2$ observations. We recompute the two means and their
paired difference. The $2.5$th and $97.5$th percentiles give
the displayed pointwise $95\%$ percentile bootstrap intervals.
Resampling is reproducible from bootstrap seed $20261006$,
keyed by the output model, instance parameter, and horizon.

In \Cref{fig:regret}, color identifies the instance parameter
($\Delta$ or $d$), and solid and dashed curves identify the KO
and QMC$_2$ budgets. Lines connect the six evaluated horizon points
for visual guidance. All axes are logarithmic. Bootstrap means and
quantiles are computed on the original regret scale; the logarithmic
axes are applied only for display. The shading estimates the
uncertainty of the sample mean under the prescribed output model.
It is not a standard-deviation band, a bound on individual
trajectories, or a simultaneous confidence band across horizons.
Standard deviations, paired differences, completed-call
counts, and tail counts are also retained in the summary tables.

\end{document}